\PassOptionsToPackage{table}{xcolor}
\documentclass{article}
\usepackage{iclr2027_conference,times}

\usepackage{amsmath,amsfonts,bm}

\def\eqref#1{equation~\ref{#1}}

\def\1{\bm{1}}

\DeclareMathAlphabet{\mathsfit}{\encodingdefault}{\sfdefault}{m}{sl}
\SetMathAlphabet{\mathsfit}{bold}{\encodingdefault}{\sfdefault}{bx}{n}

\newcommand{\E}{\mathbb{E}}

\DeclareMathOperator*{\argmin}{arg\,min}

\usepackage{amsmath,amssymb,mathtools}
\usepackage{booktabs}
\usepackage{array}
\usepackage{capt-of}
\usepackage{graphicx}
\usepackage{algorithm}
\usepackage[noend]{algpseudocode}
\usepackage{microtype}
\usepackage{xspace}
\usepackage{placeins}
\usepackage{etoolbox}
\AtBeginEnvironment{table}{%
  \setlength{\abovecaptionskip}{0pt}%
  \setlength{\belowcaptionskip}{5pt}}
\usepackage[hyperfootnotes=false]{hyperref}
\usepackage{url}
\hypersetup{hidelinks,hypertexnames=false,
  pdftitle={DynaCAST: Intervention-Grounded State for Long-Horizon Language Agents},
  pdfauthor={Haoyu Wang, Guangyuan Dong, Liang He, Shijia Xu, Hao Tang}}
\definecolor{modelrow}{RGB}{241,244,247}
\definecolor{oursrow}{RGB}{234,244,237}
\newcolumntype{L}[1]{>{\raggedright\arraybackslash}p{#1}}
\newcolumntype{C}[1]{>{\centering\arraybackslash}m{#1}}
\newcolumntype{T}[1]{>{\raggedright\arraybackslash}p{#1}}
\newcolumntype{A}{>{\raggedright\arraybackslash}p{2.8cm}}
\newcolumntype{B}{>{\centering\arraybackslash}m{1.55cm}}

\newcommand{\method}{\textsc{DynaCAST}\xspace}
\newcommand{\cast}{\textsc{CAST}\xspace}
\newcommand{\doop}{\operatorname{do}}
\newcommand{\Wass}{\mathcal{W}}
\newcommand{\rev}[1]{#1}
\iclrfinalcopy
\makeatletter
\renewcommand{\@maketitle}{%
  \begingroup\centering
  {\LARGE\bfseries \@title\par}
  \vspace{5pt}
  \@author\par
  \endgroup}
\makeatother
\title{DynaCAST: Intervention-Grounded State\\
for Long-Horizon Language Agents}
\author{%
  {\large\bfseries Haoyu Wang$^{1}$ \quad Guangyuan Dong$^{2}$ \quad Liang He$^{3}$ \quad
  Shijia Xu$^{4}$ \quad Hao Tang$^{1\dagger}$}\\[5pt]
  \small
  $^{1}$Peking University \quad $^{2}$NExT Research Centre, National University of Singapore\\
  $^{3}$Tongji University \quad $^{4}$Chongqing University}

\begin{document}
\let\itshape\upshape
\addtocontents{toc}{\protect\setcounter{tocdepth}{-1}}
\maketitle
\begingroup
\renewcommand{\thefootnote}{\fnsymbol{footnote}}
\footnotetext[2]{Hao Tang is the corresponding author. \quad Haoyu Wang (\href{mailto:w3439852525@gmail.com}{\texttt{w3439852525@gmail.com}}).}
\endgroup

\begin{abstract}
Long-horizon language agents need compact persistent state that preserves
distinctions in past experience relevant to future decisions.
Existing memory objectives emphasize retention or prediction without specifying
which state differences should matter when goals, world conditions, or plans
change.
Learning such a criterion also requires comparing open-ended language actions
across histories and keeping component-specific targets \rev{attributable to} a
global recursive metric.
We introduce \method, which grounds persistent goal, world, and plan registers
in controlled futures generated by executable goal, physical-world, and route
interventions in resettable environments.
We make these futures comparable through canonical action classes and frozen
argument-binding distributions, and derive global and component Bellman targets
from shared transport couplings and a common maximizing control, \rev{providing exact
additive attribution of the global Bellman target} while establishing contraction and covered-value
preservation for the exact operator.
Experiments across eight benchmarks with nine matched baseline/control comparisons across four model
families---Qwen2.5-7B, Llama-3.1-8B, Gemma-2-9B-IT, and
Mistral-7B-Instruct---isolate
$1.6$--$3.1$-point macro-averaged task-score gains from matched finite-horizon
Bellman bootstrapping over direct Monte Carlo metrics in both state architectures, with
intervention and register ablations identifying the contributions of executable
controls and modular state, and exact checks on 24 enumerated delivery SCMs
validating operator implementation.
\end{abstract}
\centerline{The code is available at \url{https://github.com/whyyyyy123/DynaCAST}.}

\section{Introduction}

A transcript records what an agent did; a control state must retain what still
matters for what it will do. Compressing a history of user constraints, world facts,
rejected plans, and tool failures requires deciding what to discard. Outcome-level and belief-centric objectives sharpen credit
assignment \citep{shao2024deepseekmathpushinglimitsmathematical,
feng2025groupingrouppolicyoptimizationllm,
tang2026rewardingbeliefsactionsconsistencyguided}. Recurrent and retrieval
memories extend access to past events \citep{bulatov2022rmt,packer2023memgpt}.
MemGuard uses stored verifier signals to resolve conflicts
\citep{wang-etal-2026-memguard}, and MemSIF separates stable facts from those
assembled on demand \citep{luo2026memsifstructuredinteractionsdualtrack}.
Which distinctions between histories can change a future decision?

Two obstacles separate that requirement from a trainable objective. First,
retention, reconstruction, and observational prediction never define
interchangeability under controlled changes to the task, the physical world, or
the chosen route; architectural labels such as ``goal'' and ``world'' carry no
behavioral semantics on their own
\citep{scholkopf2021causalrep,locatello2019disentanglement}. Second, the
natural formal criterion---bisimulation---assumes the compared states share an
action space, whereas language agents emit open-ended tool arguments, and
independently optimized component distances need not agree with any single
global recursive target.

Each obstacle fixes a design requirement. State equivalence must be defined by
executable controlled futures: goal changes, physical-world mutations, and
alternative routes with the same terminal effect are executed in resettable
environments, while internal register swaps remain representation tests rather
than samples from a physical kernel. Recursive comparison must in turn operate
on a closed canonical control space and attribute one global Bellman witness
across state components. Satisfying both joins causal interchange interventions
\citep{geiger2022iit,geiger2025causalabstractiontheoreticalfoundation} to
bisimulation metrics \citep{Ferns_2011} in recurrent language-agent control.

\begin{figure}[t]
\centering
\hspace*{0.02\textwidth}\includegraphics[width=0.98\textwidth]{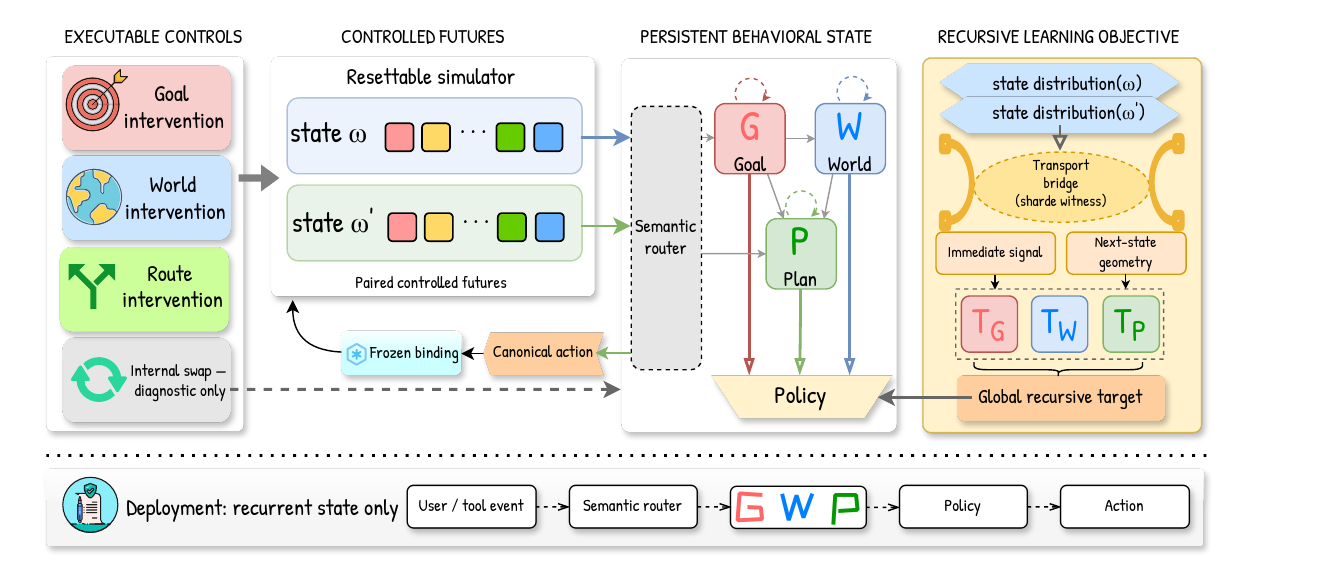}
\caption{\textbf{DynaCAST overview.} Executable goal, world, and route controls
produce paired controlled futures from resettable simulator states. A semantic
router updates persistent goal ($G$), world ($W$), and plan ($P$) registers;
a shared transport witness links immediate-signal and next-state geometry to
\rev{additive} component targets. Internal register swaps are used only as a
diagnostic. Deployment retains the recurrent state and policy, without simulator
resets or transport.}
\label{main:fig:method}
\end{figure}

We make three contributions. \textbf{(1)} We formulate behavioral state as an
intervention-indexed equivalence over histories and realize it with executable
goal, physical-world, and route kernels (Section~\ref{sec:method}); persistent
$G/W/P$ registers parameterize this equivalence, and their names do not supply
its semantics. \textbf{(2)} We close open-ended language actions with canonical
controls and frozen within-class bindings, then learn an action-conditioned
recursive pseudometric in which a single optimal-transport witness defines the
global target and its component attribution at once, \rev{so register targets sum
exactly to the global target (their joint realizability is bounded separately in
Appendix~\ref{sec:theory})}; on the covered process the operator is
contractive and preserves covered value (Section~\ref{sec:theory-main}).
\textbf{(3)} We evaluate \method against nine matched baseline/control comparisons using Qwen2.5-7B,
Llama-3.1-8B, Gemma-2-9B-IT, and Mistral-7B-Instruct across eight embodied,
web, scientific, application, retail, and tool-use benchmarks, and check the implemented operator
against exact kernels on 24 enumerated delivery SCMs; a matched objective
factorial, identity-only and no-transport controls, complete register-subset
ablations, and mechanism and deployment studies \rev{estimate the contribution of
each claimed source under matched controls} (Section~\ref{sec:eval}).

The ingredients we combine exist individually and answer different questions:
structured memory decides where information is stored, DeepMDP and world models
learn predictive latent dynamics, bisimulation and DBC decide which factual
transitions should be close, and causal-state methods predict future tests
\citep{zhang2020dbc,gelada2019deepmdp,singh2004psr,zhang2019causalstate}.
\method instead makes executable intervention programs the index set of a
recursive history metric, closes open tool arguments with a frozen binding law,
and derives every register target from the same future coupling; no ingredient
in isolation specifies this learning object. The experiments separate its
parts: \rev{$1.9$- and $1.6$-point} matched finite-horizon bootstrap effects in the two state architectures,
a \rev{$1.8$-point} effect of adding executable controls to an otherwise identical
recursive learner, and a $1.7$-point gain over an equal-budget predictor, with
selective component responses and calibrated behavior under the deployed
policy.

\section{Problem and Method}
\label{sec:method}

Figure~\ref{main:fig:method} separates three easily conflated things: the
training-time intervention process, the persistent policy-visible state, and
the deployment path. The object being learned is the metric over histories
under executable intervention--action controls; the register layout is that
metric's recurrent parameterization, not its semantic definition.
\rev{Section~2.1 defines the controls and registers, Section~2.2 builds the
global and component targets (Equations~\ref{main:eq:operator}--\ref{main:eq:component-target}),
and Section~\ref{sec:theory-main} states what is guaranteed.}

\subsection{Executable interventions and recurrent registers}

We model a benchmark by latent physical/database state $X_t$, task $Y_t$,
executable route directive $R_t$, action $a_t$, observation $o_t$, typed effect
$E_t$, and exogenous noise. Because a reset intervention must preserve
unmanipulated latent coordinates, the exact training-time state is
\begin{equation}
\omega_t=(h_t,X_t,Y_t,R_t)\in\Omega_k,
\qquad h_t=(x_{\le t}^{\rm usr},a_{<t},o_{\le t}).
\label{main:eq:state}
\end{equation}
The deployed agent observes only $h_t$; simulator snapshots expose $\omega_t$
solely for reset, pairing, and target construction, and no hidden-state
posterior is estimated. Three intervention families are admitted:
$j_G=\doop(Y=y')$, $j_X=\doop(X^S=x'^S)$, and $j_R=\doop(R=r')$ over two
prevalidated routes with the same terminal effect. An internal $W$ or $P$ swap
is a representation test, never a draw from the physical kernel.

Open-ended tool arguments would otherwise prevent two histories from sharing an
action set, leaving the recursive comparison undefined. We therefore form a
control $u=(j,c)$ from an intervention $j$ and a canonical action class $c$,
and let a development-frozen binding distribution $\kappa_c(b\mid h)$ map $c$
to concrete arguments $b$. Each $u$ then induces exactly one signal
distribution $\mu_u^\rho(\cdot\mid\omega)$ and one next-state kernel
$K_u(\cdot\mid\omega)$; cohorts $\mathcal C_k$ retain only pairs whose
covered control set $\mathcal U_k$ is common and nonempty.

The observable recurrent state holds four hidden tokens per register. A
semantic router assigns mixed user/environment events to goal-bearing $r_G$,
world-bearing $r_W$, and structural $r_S$ channels, and masked updates enforce
\begin{align}
G_{t+1}&=F_G(G_t,a_t,r_G,r_S), &
W_{t+1}&=F_W(W_t,r_W,r_S,a_t),\\
P_{t+1}&=F_P(P_t,G_{t+1},W_{t+1},r_S,a_t).
\label{main:eq:updates}
\end{align}
The plan register therefore reads the already-updated $G_{t+1}$ and $W_{t+1}$,
whereas $G$ and $W$ are updated only from their own routed channels and the
action. Adapters validate entity support, SCM agreement, executability, and
donor independence before a cross-trajectory splice is accepted, and the
unrestricted-parent control receives identical routed inputs, isolating modular
dynamics from router supervision.
Full construction rules appear in Appendix~\ref{app:method-details}, with
the frozen training and evaluation contract in Appendix~\ref{app:protocol};
Appendix Table~\ref{tab:notation} collects the notation and
Algorithm~\ref{alg:training} gives the complete training loop.

\subsection{Action-conditioned recursive metric}

Let $\rho=(r,E)\in[0,1]^m$ be the normalized immediate signal and
$c_\rho(x,x')=\sum_mw_m|x_m-x'_m|$, where the fixed signal weights sum to
one. For a cohort with common controls,
\begin{equation}
(\mathcal B_kd)(\omega,\omega')=
\max_{u\in\mathcal U_k}\left[(1-\gamma)\Wass_{c_\rho}
(\mu_u^\rho,\mu_u^{\rho\prime})+
\gamma\Wass_d(K_u,K'_u)\right].
\label{main:eq:operator}
\end{equation}
All measures are conditioned on their displayed state and control. The
practical target pushes $M$ paired simulator continuations through an EMA
encoder; Sinkhorn iterations compute shared entropic signal and next-state
couplings, and the target evaluates the unregularized ground costs under those
couplings rather than the regularized or debiased Sinkhorn objective. Each
component distance reads only its own register, $D_\phi=\sum_g\beta_gd_\phi^g$
for $g\in\{G,W,P\}$.

Transporting each component independently would in general select different
couplings and conflict with the global maximum. We instead fix component costs
$c_g$ partitioning the global cost, $c_\rho=\sum_g\beta_gc_g$, with their
coordinate-level construction in Appendix~\ref{app:method-details}. For
every candidate control, a single global entropic coupling
$\Lambda_{u,\varepsilon}^\star$ of the two empirical signal measures gives
\begin{equation}
\widehat\Delta_g^{\varepsilon,M}
=\mathbb E_{\Lambda_{u,\varepsilon}^\star}c_g,\qquad
\widehat\Delta_\rho^{\varepsilon,M}
=\sum_g\beta_g\widehat\Delta_g^{\varepsilon,M}.
\label{main:eq:signal-witness}
\end{equation}
Here $\widehat\Delta_\rho^{\varepsilon,M}$ is the unregularized ground cost
under the computed coupling, not the exact Wasserstein term $\Delta_\rho$ in
Equation~\ref{main:eq:operator}; their discrepancy is part of estimation error.
The globally maximizing $u^\star$ and the same entropic next-state coupling
$\Gamma_\varepsilon^\star$ used by the practical global target define
\begin{equation}
T_g=(1-\gamma)\widehat\Delta_g^{\varepsilon,M}+\gamma
\mathbb E_{(\tilde\omega,\tilde\omega')\sim\Gamma_\varepsilon^\star}
d_{\bar\phi}^g(q_{\bar\phi}^g(h(\tilde\omega)),
q_{\bar\phi}^g(h(\tilde\omega'))).
\label{main:eq:component-target}
\end{equation}
Consequently $\sum_g\beta_gT_g=\widehat{\mathcal
B}^{\varepsilon,M}_kD_{\bar\phi}$ holds exactly for every sampled witness---%
Sinkhorn supplies the shared coupling and the target is its unregularized
ground cost. \rev{This identity is additive attribution; it does not make each $T_g$ a
pseudometric, and Appendix~\ref{sec:theory} bounds and corrects the resulting
realizability gap.

\textbf{Running example.} In the delivery task of Appendix~\ref{sec:theory},
two histories share the same textual prefix but differ in a hidden door lock.
Executable controls change the destination, toggle the lock in the simulator, or
select one of two valid routes; the controlled futures then differ after
\emph{inspect} or \emph{unlock}, so the recursive metric separates the two
histories although their observations agree, and Equation~\ref{main:eq:component-target}
splits this separation across $G/W/P$ through the frozen assignment of
success, feasibility, and route-response signals. An internal $W$ swap leaves
the simulator unchanged and only tests whether the policy reads $W$.}

Boundary invariance preserves only declared
non-descendant registers. During representation training, Core minimizes the
following sum after normalizing every term to one development loss unit:
\begin{equation}
\mathcal L_{\rm core}=\mathcal L_{\rm rec}+\mathcal L_{\rm allow}
+\mathcal L_{\rm cons}+\mathcal L_{\rm semantic},\qquad
\mathcal L_{\rm semantic}=\tfrac12(\mathcal L_{\rm typed}+\mathcal L_{\rm inv}).
\label{main:eq:loss}
\end{equation}
$\mathcal L_{\rm cons}$ aligns direct encodings, recurrent tokens, and
policy-visible register geometry, so the learned geometry is the one the policy
consumes. The primary nonrecursive control regresses the same scalar distance
to a matched finite-horizon Monte Carlo target. In the H1 factorial, the
recursive cell uses the same horizon, normalized discount weights, terminal-zero
boundary, and per-step control re-selection; the direct cell removes only the
EMA next-distance bootstrap:
\begin{equation}
\widehat T_{\rm MC}^{(H)}=\max_{\mathbf u\in\widehat{\mathcal U}_{k,H}}
\sum_{\ell=1}^{H}\chi_\ell
\mathbb E_{\Lambda_{u_\ell,\ell,\varepsilon}^{\star}}
[c_\rho(\rho,\rho')],\qquad
\chi_\ell=\frac{(1-\gamma)\gamma^{\ell-1}}{1-\gamma^H}.
\label{main:eq:mc}
\end{equation}
Here $\mathbf u=(u_1,\ldots,u_H)$ and $\widehat{\mathcal U}_{k,H}$
reselects an admissible covered control after each paired successor. For the
recursive H1 cell, the terminal-zero $H$-step Bellman unrolling is divided by
$1-\gamma^H$ before regression, so its discounted mass matches the direct
target above. This matched truncated target defines the confirmatory H1
factorial, whereas the full deployment metric retains the untruncated Bellman
operator.
A secondary prediction control decodes per-step signals and terminal effects
from the same continuations. Full losses and normalization are in
Appendix~\ref{app:method-details}.

\paragraph{Training and secondary extensions.}
Stage~1 trains factual state; Stage~2 freezes the reference policy and learns
the counterfactual metric; Stage~3 freezes the registers and optimizes the
policy. Two extensions sit outside Core: a route extension trains
differentiable route/terminal heads on stop-gradient rollout distributions,
admitting gradients into $P/F_P$, and optional sensitivity weighting reruns the
frozen policy after register restoration under shared exogenous noise. Both are
excluded from the confirmatory $2\times2$ cells.

\section{Guarantees on the Covered Process}
\label{sec:theory-main}

The statements below fix a cohort, a finite $\mathcal U_k$, and bounded
signals, encoder, and kernels; they therefore characterize the covered process
rather than the benchmark process as a whole. Proofs and the policy-conditioned
operator appear in Appendix~\ref{sec:theory}, and coverage and policy-shift
analyses (Section~\ref{sec:deploy}) measure behavior beyond coverage.

\paragraph{Covered fixed point and value (Appendix Theorems~1--2).}
$\mathcal B_k$ is a $\gamma$-contraction on bounded pseudometrics and has a
unique fixed point $d_k^*$. For normalized scalarized return
$V=(1-\gamma)\mathbb E[\sum_{t\ge0}\gamma^t w^\top\rho_t]$,
\begin{equation}
|V_{k,\rm agent}^*(\omega)-V_{k,\rm agent}^*(\omega')|
\le d_k^*(\omega,\omega').
\label{main:eq:value}
\end{equation}
The agent value restricts controls to the identity intervention and covered
environment actions, so adding intervention controls makes $d_k^*$ a
conservative refinement: it can separate histories that identity-only
bisimulation merges, never the reverse.

\paragraph{Learned-distance diagnostics (Appendix Theorems~3--4).}
Let $\mathcal T$ denote either the action-conditioned operator or its
fixed-policy counterpart, $d_{\mathcal T}$ its fixed point, and
$\widehat{\mathcal T}$ the held-out empirical operator. For
$\widetilde d_\phi=D_\phi(q_\phi(h),q_\phi(h'))$,
\begin{equation}
\|\widetilde d_\phi-d_{\mathcal T}\|_\infty\le
\frac{\epsilon_{\rm res}+\epsilon_{\rm est}+\epsilon_{\rm miss}}{1-\gamma}.
\label{main:eq:residual}
\end{equation}
The three terms are operator residual, continuation-estimation error, and
missed-control error; for a deployment witness rule frozen before evaluation, a
finite-horizon occupancy version bounds time-zero error by
$\sum_{t=0}^{H-1}\gamma^t\epsilon_t^{\rm occ}$. Push-forward is exact for the
learned pull-back metric at the population Wasserstein level, so finite-sample
and entropic-coupling errors enter $\epsilon_{\rm est}$ while encoder aliasing
remains visible as operator residual. Because the witness is shared,
$e_D=\sum_g\beta_ge_g$ and $|e_D|\le\sum_g\beta_g|e_g|$: typed attribution
refines the global Bellman target without defining a competing one\rev{; joint
realizability of the typed targets is quantified separately (Proposition~2$'$):
across the 24 exact SCMs and benchmark training batches, on average at most
$0.08\%$ of $G$ and $0.03\%$ of $W$ triples (at most $0.12\%$ on any benchmark)
and $0.9$--$1.3\%$ of $P$ triples violate the triangle inequality (Appendix~\ref{app:rebuttal-realizability})}.

\section{Evaluation}
\label{sec:eval}

\subsection{Protocol and comparisons}

The core benchmarks are ALFWorld, WebShop, $\tau^2$-Retail, and ComplexMCP;
AppWorld, ScienceWorld, WebArena-Lite, and ToolSandbox test transfer across
interaction types. The main comparison includes Base/SFT, GRPO, GiGPO, ReBel,
factorized state without interventions, matched Monte Carlo metric and
future-prediction controls, RMT, and MemGPT; generic-latent and matched-splice
controls remain in the complete appendix comparison. Every entry in the main table is rerun within benchmark under the
same backbone, task split, policy budget, and paired evaluation; released
numbers appear only in a separate protocol-qualified scale audit. Every
\method configuration uses GRPO for Stage~3, so GiGPO enters solely as a
standalone baseline. Exact sizes, metrics, adapters, and baseline contracts are
in Appendices~\ref{app:experimental-design} and~\ref{app:protocol}.

Confirmation is organized around three named, falsifiable claims fixed before
the runs. \textbf{H1 (bootstrap effect)} asks whether Bellman recursion
improves on the matched finite-horizon Monte Carlo metric by more than one
point in \emph{both} the single-state and the $G/W/P$ architecture.
\textbf{H2 (modular-interface effect)} asks whether the complete $G/W/P$
interface---register boundaries, typed readouts, and masked update
parents---improves selectivity over a capacity-matched DAS subspace by more
than four points under \emph{both} objectives. \textbf{H3 (covered deployment
audit)} is conjunctive and operational: coverage, action-bound violations, and
policy-conditioned calibration must each clear a prespecified threshold. H1 and
H2 are intersection--union tests, \rev{so a claim is confirmed only if every
simple effect clears its margin}.

Each score is normalized within benchmark, averaged over tasks, then
macro-averaged with equal benchmark weight. Training seed and task are crossed
rather than nested, and the confirmatory interval uses a paired multiway
cluster bootstrap over both factors with environment replicates resampled
within each seed--task cell; ComplexMCP retains all 47 scenario-level paired
differences. After the protocol freeze, a three-seed validity
gate---requiring improved physical-do consistency, plan response, distance
correlation, and long-horizon retention over both matched controls---makes a
stop/go decision only, and passing it triggers five-seed confirmation. H1 and
H2 are tested at one-sided $\alpha=.05$ in the fixed sequence
H1$\rightarrow$H2$\rightarrow$H3; H3 is decided on the prespecified
equal-weight core-four aggregate and requires 95\% lower bounds above 90\% and
80\% for class and binding coverage, an action-bound violation upper bound
below 5\%, policy ECE below ten, and under three points of calibration
degradation. Benchmark rows are heterogeneity diagnostics, not gates.

\subsection{Main results across backbones}

\begin{table}[t]
\caption{Eight-benchmark results for four fixed backbones. Each block uses
paired tasks and the same policy budget. The Full-budget predictor receives
\method-Full's $3.49\times$ compute envelope. Baseline citations appear in the
first block; bold marks the best score within each backbone and benchmark.}
\label{main:tab:results}
\centering
\footnotesize
\setlength{\tabcolsep}{1.5pt}
\renewcommand{\arraystretch}{0.92}
\resizebox{\textwidth}{!}{%
\begin{tabular}{@{}L{5.00cm}*{8}{C{1.45cm}}@{}}
\toprule
& \multicolumn{4}{c}{\textbf{Core benchmarks}}
& \multicolumn{4}{c}{\textbf{Extended benchmarks}} \\
\cmidrule(lr){2-5}\cmidrule(lr){6-9}
\multicolumn{1}{c}{\textbf{Method}} & \multicolumn{1}{c}{\textbf{ALF}} & \multicolumn{1}{c}{\textbf{WebShop}} & \multicolumn{1}{c}{\textbf{$\tau^2$}} & \multicolumn{1}{c}{\textbf{CMCP}} & \multicolumn{1}{c}{\textbf{AppWorld}} & \multicolumn{1}{c}{\textbf{SciWorld}} & \multicolumn{1}{c}{\textbf{WA-Lite}} & \multicolumn{1}{c}{\textbf{ToolSB}} \\
\midrule
\rowcolor{modelrow}\multicolumn{9}{c}{\textbf{\textit{Qwen2.5}}} \\
Base/SFT & 65.7 & 49.3 & 28.6 & 20.0 & 24.8 & 61.3 & 18.7 & 36.6 \\
GRPO~\citep{shao2024deepseekmathpushinglimitsmathematical} & 73.4 & 56.1 & 33.2 & 29.7 & 30.1 & 65.8 & 23.6 & 42.7 \\
GiGPO (w/o std.)~\citep{feng2025groupingrouppolicyoptimizationllm} & 85.4 & 68.0 & 33.1 & 36.7 & 29.5 & 71.6 & 30.1 & 48.9 \\
ReBel~\citep{tang2026rewardingbeliefsactionsconsistencyguided} & 92.8 & 74.7 & 43.1 & 36.2 & 33.1 & 72.8 & 29.4 & 54.5 \\
\addlinespace[0.35mm]
Factorized (no intervention) & 87.6 & 69.2 & 38.9 & 44.8 & 35.0 & 73.6 & 28.8 & 49.7 \\
CF prediction (matched) & 93.7 & 75.9 & 41.8 & 54.3 & 37.5 & 76.3 & 31.7 & 54.0 \\
CF prediction (Full budget) & 94.7 & 75.1 & 43.3 & 55.9 & 38.6 & 76.5 & 32.0 & 54.7 \\
\addlinespace[0.35mm]
RMT~\citep{bulatov2022rmt} & 89.4 & 72.2 & 39.2 & 47.9 & 39.3 & \textbf{78.2} & 29.7 & 50.6 \\
MemGPT~\citep{packer2023memgpt} & 91.0 & \textbf{77.2} & 39.8 & 50.2 & 36.5 & 75.1 & \textbf{34.1} & 51.8 \\
\addlinespace[0.35mm]
\rowcolor{oursrow}
\textbf{\method-Full} & \textbf{95.0} & 76.8 & \textbf{44.5} & \textbf{59.1} & \textbf{41.0} & 76.2 & 34.0 & \textbf{57.8} \\
\midrule
\rowcolor{modelrow}\multicolumn{9}{c}{\textbf{\textit{Llama-3.1-8B}}} \\
Base/SFT & 63.4 & 51.6 & 27.9 & 17.8 & 23.5 & 60.8 & 18.3 & 35.8 \\
GRPO & 74.1 & 59.8 & 33.8 & 27.1 & 29.6 & 65.4 & 22.8 & 42.1 \\
GiGPO (w/o std.) & 83.9 & 67.1 & 34.5 & 35.2 & 29.0 & 70.9 & 29.2 & 48.0 \\
ReBel & 91.7 & 73.8 & 42.6 & 34.4 & 32.5 & 72.5 & 30.1 & 53.1 \\
\addlinespace[0.35mm]
Factorized (no intervention) & 86.9 & 69.9 & 39.7 & 42.9 & 34.0 & 73.1 & 30.5 & 49.2 \\
CF prediction (matched) & 92.6 & 75.6 & 43.4 & 48.1 & 37.0 & 75.5 & 32.7 & 54.1 \\
CF prediction (Full budget) & 93.9 & 74.6 & 45.9 & 50.4 & 37.0 & 75.6 & 32.9 & 54.0 \\
\addlinespace[0.35mm]
RMT & 89.8 & 72.9 & 39.4 & 44.9 & 39.0 & \textbf{77.8} & 30.0 & 51.0 \\
MemGPT & 90.8 & \textbf{76.7} & 40.9 & 46.8 & 36.1 & 74.8 & 34.3 & 52.0 \\
\addlinespace[0.35mm]
\rowcolor{oursrow}
\textbf{\method-Full} & \textbf{93.9} & 76.4 & \textbf{46.9} & \textbf{53.4} & \textbf{40.1} & 75.7 & \textbf{35.2} & \textbf{57.2} \\
\midrule
\rowcolor{modelrow}\multicolumn{9}{c}{\textbf{\textit{Gemma-2-9B-IT}}} \\
Base/SFT & 67.4 & 48.8 & 32.6 & 17.9 & 21.8 & 66.7 & 16.2 & 32.9 \\
GRPO & 75.9 & 55.6 & 37.8 & 26.4 & 27.1 & 70.5 & 20.4 & 39.1 \\
GiGPO (w/o std.) & 85.1 & 63.7 & 39.1 & 33.5 & 26.7 & 75.8 & 26.1 & 44.3 \\
ReBel & 92.5 & 70.8 & 46.8 & 33.9 & 30.2 & 77.2 & 27.0 & 49.5 \\
\addlinespace[0.35mm]
Factorized (no intervention) & 88.0 & 66.4 & 43.0 & 40.8 & 31.8 & 77.9 & 25.7 & 45.2 \\
CF prediction (matched) & 93.0 & 71.9 & 46.7 & 47.8 & 34.0 & 79.3 & 28.4 & 49.9 \\
CF prediction (Full budget) & 94.2 & 72.1 & 47.5 & 50.8 & 34.9 & 78.8 & 28.8 & 49.8 \\
\addlinespace[0.35mm]
RMT & 90.2 & 68.6 & 43.8 & 43.1 & 36.1 & 80.3 & 26.7 & 46.5 \\
MemGPT & 91.7 & 73.1 & 44.6 & 44.7 & 33.4 & 77.6 & \textbf{31.0} & 48.4 \\
\addlinespace[0.35mm]
\rowcolor{oursrow}
\textbf{\method-Full} & \textbf{94.6} & \textbf{73.9} & \textbf{49.2} & \textbf{52.8} & \textbf{37.4} & \textbf{80.8} & 30.4 & \textbf{52.3} \\
\midrule
\rowcolor{modelrow}\multicolumn{9}{c}{\textbf{\textit{Mistral-7B-Instruct}}} \\
Base/SFT & 58.7 & 54.8 & 24.3 & 19.2 & 24.6 & 60.5 & 21.7 & 37.2 \\
GRPO & 68.9 & 62.1 & 29.4 & 28.7 & 31.6 & 66.2 & 27.8 & 44.6 \\
GiGPO (w/o std.) & 78.1 & 69.6 & 30.7 & 35.8 & 32.4 & 72.9 & 34.2 & 51.0 \\
ReBel & 86.8 & 75.3 & 38.1 & 37.2 & 36.8 & 75.0 & 35.1 & 56.2 \\
\addlinespace[0.35mm]
Factorized (no intervention) & 81.7 & 72.0 & 35.6 & 45.1 & 37.2 & 75.6 & 34.4 & 53.6 \\
CF prediction (matched) & 88.3 & 76.8 & 39.6 & 52.2 & 40.4 & 79.1 & 37.5 & 58.5 \\
CF prediction (Full budget) & 90.1 & 76.0 & 42.0 & 54.8 & 41.0 & 78.4 & 38.0 & 58.5 \\
\addlinespace[0.35mm]
RMT & 84.2 & 73.6 & 34.9 & 47.0 & 40.8 & 80.7 & 35.2 & 54.1 \\
MemGPT & 87.0 & 76.4 & 37.3 & 49.3 & 38.9 & 77.8 & \textbf{40.8} & 57.2 \\
\addlinespace[0.35mm]
\rowcolor{oursrow}
\textbf{\method-Full} & \textbf{90.8} & \textbf{78.4} & \textbf{43.1} & \textbf{57.6} & \textbf{44.0} & \textbf{82.3} & 40.2 & \textbf{63.1} \\
\bottomrule
\end{tabular}}
\end{table}

Because AppWorld reports task-weighted TGC over the prespecified Test-N/Test-C
union and ToolSandbox reports milestone similarity rather than exact success,
scores are compared within benchmark before equal-benchmark aggregation, and
Appendix Table~\ref{tab:public-scale-audit} audits the primary blocks against released
scale anchors. The headline comparison is a within-backbone,
protocol-matched comparison rather than a cross-protocol leaderboard claim:
\method-Full is compared against the
future-prediction control expanded to the same $3.49\times$ envelope: $1.7$
points on Qwen2.5 (95\% CI $[0.9,2.6]$), still $1.5$ without ComplexMCP, and
$1.8$, $1.8$, and $2.6$ points on Llama, Gemma, and Mistral, respectively.
The matched factorial preserves positive portfolio-level bootstrap effects
under every backbone (Appendix Table~\ref{tab:backbone-replication}). Full leads
five to seven of eight columns per backbone, while the cross-family profile is
distinctly nonuniform: Qwen is strongest on ALFWorld, Mistral has the highest
DynaCAST score on both WebShop and ScienceWorld, and Gemma is second on
ScienceWorld.
Within the matched factorial $G/W/P$ recursion
trails the Monte Carlo metric on WebShop. Appendix
Figure~\ref{fig:benchmark-heterogeneity} and
Table~\ref{tab:backbone-replication} report benchmark-level uncertainty,
factorial heterogeneity, and paired intervals across backbones; H1 is
evaluated only on the matched cells, never on Full.

\subsection{Identifying recursion, interventions, and factorization}

\begin{table}[t]
\caption{Selected core-four ablations, each changing one factor at a time.
Rows 1--3 and 6 form the matched $2\times2$ objective factorial (H1); row 4
removes executable interventions from the otherwise identical recursive
learner; row 5 replaces the shared transport witness with a product coupling;
the last three rows summarize register composition and the Core-to-Full
extension. All three metrics are higher-is-better. Complete configurations and
uncertainty appear in Appendix
Tables~\ref{tab:per-benchmark-decomposition}--\ref{tab:objective-replacements}.}
\label{main:tab:identification}
\label{tab:primary-tests}
\centering
\small
\renewcommand{\arraystretch}{1.12}
\begin{tabular*}{0.86\textwidth}{@{\extracolsep{\fill}}lrrr}
\toprule
State/objective & Task & Phys.-do & Select. \\
\midrule
\rowcolor{modelrow}\multicolumn{4}{c}{\textbf{\textit{Objective and intervention contrasts}}} \\
Single + MC metric & 64.7 & 82.2 & 73.2 \\
Single + recursive & 66.2 & 85.0 & 75.0 \\
$G/W/P$ + MC metric & 66.7 & 84.0 & 79.7 \\
$G/W/P$ + recursive, identity only & 66.6 & 74.1 & 73.5 \\
$G/W/P$ + recursive, product coupling & 67.1 & 83.9 & 78.8 \\
$G/W/P$ + global recursive & 68.0 & 85.8 & 82.0 \\
\midrule
\rowcolor{modelrow}\multicolumn{4}{c}{\textbf{\textit{Register composition and extensions}}} \\
Best two-register Core ($G+W$) & 67.3 & -- & -- \\
$G/W/P$ Core & 68.0 & 87.4 & 85.1 \\
$G/W/P$ Full & \textbf{68.9} & \textbf{89.1} & \textbf{87.3} \\
\bottomrule
\end{tabular*}
\end{table}

Table~\ref{main:tab:identification} separates the three mechanisms the method
claims. \emph{Recursion.} Against the matched Monte Carlo metric---same scalar
distance, ground cost, candidate controls, worst-control maximum, and
continuation budget---Bellman bootstrapping raises the core-four task score by
$1.5$ points for a single state and $1.3$ for $G/W/P$, i.e.\ all-eight
effects of \rev{$1.90$ and $1.63$} points. \emph{Executable interventions.} Holding
architecture and recursive loss fixed and varying only whether controls are
executable, the core-four macro moves from $66.6$ to $68.0$ and the all-eight
macro by \rev{$1.8$ points (95\% CI $[1.0,2.7]$)}. \emph{Shared witness.} Replacing the product coupling
with the shared OT witness adds \rev{$0.9$ (95\% CI $[0.12,1.55]$)} task, $1.9$ physical-do, and $3.2$
selectivity points---\rev{a behavioral diagnostic of the shared-witness attribution in}
Equation~\ref{main:eq:component-target}. The modular interface improves selectivity by $6.5$ points under the MC metric
and $7.0$ under recursion against a DAS control exchanging the same activation
dimension as one four-token register; since attribution and invariance losses
enter only after the $2\times2$ comparison, H1 gives $G/W/P$ no typed
supervision the single state lacks. Across all seven nonempty register subsets,
$G+W+P$ exceeds the best two-register macro ($G+W$) by $0.7$ points\rev{ (95\% CI
$[0.12,1.29]$), with the plan gain concentrated in the longest-horizon quartile
and in route-failure recovery within validated plan support
(Appendix~\ref{app:rebuttal-plan})}, while
$G+P$ is stronger on WebShop, so the ranking is not uniform.

\rev{Bellman bootstrapping improves on the matched MC metric in both architectures
(all-eight $1.90$ $[1.45,2.34]$ single; $1.63$ $[1.17,2.07]$ $G/W/P$). H1
clears its one-point margin in both architectures (one-sided lower bounds $1.53$
and $1.25$; joint $p=0.0035$), and the three replication backbones give
$2.0$--$3.1$-point effects whose two-sided 95\% intervals lie entirely above one
point in both architectures (Appendix Table~\ref{tab:backbone-replication}). H2 clears its
four-point margin under both objectives (selectivity lower bounds $5.0$ MC, $5.4$
recursive), and H3 passes as a conjunction: class/binding-mass lower bounds are
$91.2/85.8$ against $90/80$, and the action-violation, policy-ECE, and
ECE-increase upper bounds are $4.0/8.1/1.9$ against $5/10/3$. The all-eight
factorial interaction is $-0.28$ points (95\% CI $[-0.69,0.13]$), with no
detectable architecture difference.} Held-out residual and expanded-search diagnostics quantify
covered-process approximation and candidate-search saturation; the exact finite
SCM audit supplies the theorem-linked check when the control set is enumerable.
Appendix
Tables~\ref{tab:per-benchmark-decomposition}--\ref{tab:objective-replacements}
give all per-benchmark configurations, register subsets, and replacements.

\subsection{Intervention semantics and long-horizon gains}

\begin{figure}[t]
\centering
\includegraphics[width=\textwidth]{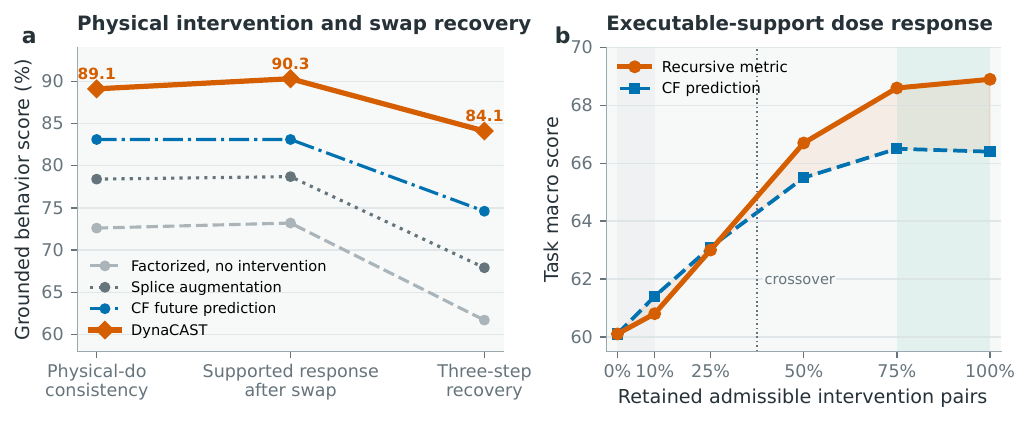}
\caption{Executable-intervention mechanism evidence on the core four, comparing
\method-Full with the matched future-prediction control.
\textbf{Left:} physical-do consistency, supported response after an internal
swap ($100-$unsupported effects), and three-step recovery; Full leads the
matched predictor on all three.
\textbf{Right:} task score as the retained admissible intervention-pair
coverage increases, with factual data and optimization updates held fixed at
every point; prediction leads at $10$--$25\%$ support and the recursive metric
overtakes it between $25\%$ and $50\%$.}
\label{fig:mechanism}
\end{figure}

Figure~\ref{fig:mechanism} asks whether the task gains follow executable
intervention semantics rather than donor copying, by contrasting two
manipulations a copying account would not distinguish: a physical $j_X$ changes
simulator state and regenerates observations, whereas a belief-only $W$ swap
leaves the environment untouched and should be corrected once new evidence
arrives. Full reaches $89.1$ physical-do consistency, $9.7$ unsupported
effects, and $84.1$ three-step recovery against $83.1$/$16.9$/$74.6$ for
matched future prediction---same continuations and budget, different learning
object. The coverage sweep is a second matched test with factual data and
optimization fixed: prediction leads while only $10$--$25\%$ of admissible
pairs are retained, the recursive metric overtakes between $25\%$ and $50\%$,
and saturates beyond $75\%$. Goal
selectivity is scored against the new goal's executable terminal set and
preserves only declared non-descendants, so correct goal-directed changes to
$X$ are not violations; route response uses differentiable route heads in
training and closed-loop rollouts only at evaluation. Appendix
Tables~\ref{tab:physical-belief} and~\ref{tab:aliasing},
Figure~\ref{fig:coverage}, and Appendix~\ref{app:experimental-design} give the
physical/belief and aliasing comparisons, both coverage curves, and every
denominator.

\begin{figure}[t]
\centering
\includegraphics[width=\textwidth]{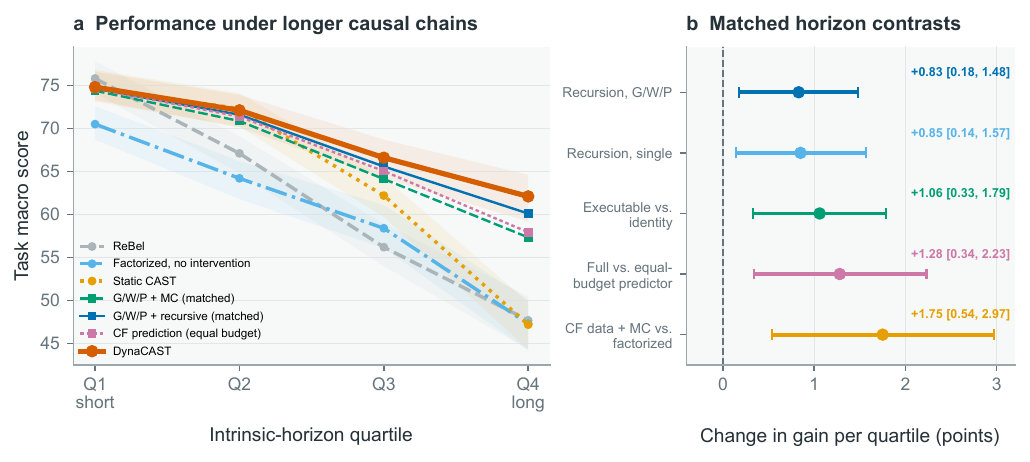}
\caption{Long-horizon evidence. \textbf{Left:} performance across
method-independent intrinsic-horizon quartiles, with crossed task--seed
bootstrap 95\% intervals \rev{(bands for the four original rows; thin lines add the matched
MC, matched-recursive, and equal-budget predictor controls)}. \textbf{Right:} \rev{matched method-by-horizon
contrasts, reported as the change in gain per quartile (linear contrast) with
paired 95\% intervals}. Quartiles are frozen from method-independent oracle/reference
traces before evaluation.}
\label{fig:horizon-scaling}
\end{figure}

Figure~\ref{fig:horizon-scaling} tests how the gain varies with intrinsic
horizon. \method does not lead everywhere: ReBel leads Q1 by $1.0$
point and Static \cast leads Q2 by $0.2$, while \method leads Q3 and Q4 with a
Q4 advantage of $14.4$ points over ReBel and $14.8$ over the factorized
non-intervention control\rev{ (interaction $+3.2$ per quartile, 95\% CI $[2.0,4.4]$). The
matched controls locate this gain: executable counterfactual data with the
matched MC objective supplies about two thirds of the Q4 gap, and recursion a
further $2.8$ points. The bootstrap effect itself grows by $+0.83$ points per
quartile ($[0.18,1.48]$) for $G/W/P$ and $+0.85$ ($[0.14,1.57]$) for a single
state, and Full's lead over the equal-budget predictor grows by $+1.28$
($[0.34,2.23]$; Appendix~\ref{app:rebuttal-horizon}).} Because the four equally weighted quartiles reconstruct each
method's core-four macro, this refines the main estimand rather than replacing
it with a favorable subset. Aliasing strata and plan-pair support appear in
Appendix~\ref{app:experimental-design}.

\subsection{Final-policy coverage and calibration}
\label{sec:deploy}

Appendix Figure~\ref{fig:deployment-diagnostics} separates four evaluation
operations, each isolating one source of change. Post-hoc metric refitting
improves ECE from $10.8$ to $8.6$ while class and binding mass stay at
$84.6$/$77.8$, precisely because neither the policy nor the control library
changes; development-only expansion raises coverage to $90.7$/$84.9$ without
moving policy TV. Alternating metric--policy refresh reaches $93.1$/$87.6$
coverage and lowers class/binding TV to $0.066$/$0.089$ under the same
counterfactual budget, at a policy-distance ECE of $6.9$ versus $6.1$ under the
frozen reference policy---an increase of $0.8$ points (one-sided upper bound
$1.9$), inside the three-point H3 allowance. This alternating checkpoint
supplies the \method-Full scores in Table~\ref{main:tab:results}.

Action-conditioned upper-bound violations and policy-conditioned ECE measure
different objects, so coverage, calibration, and residual diagnostics are
reported separately. Appendix Table~\ref{tab:h3-action-bound} gives the
alternating-policy checkpoint, benchmark rows, and resampling unit behind the
H3 audit; Table~\ref{tab:h3-expansion} extends it to the expansion benchmarks
and all-eight aggregate, while Tables~\ref{tab:operator-residual}
and~\ref{tab:configuration-residual} report residual median, tail, and maximum.

\FloatBarrier
\subsection{Matched controls and exact finite validation}

The primary nonrecursive comparison used by H1 is
Equation~\ref{main:eq:mc}. Both H1 cells use a four-step truncated target with
the same normalized discount weights, terminal-zero boundary, and per-step
covered-control re-selection. The direct cell therefore removes only the EMA
next-distance and Bellman bootstrap from the recursive learner; the secondary future-decoding control
(Appendix Equation~\ref{eq:future-prediction}) predicts signals, canonical
actions, typed events, termination, and EMA states from the same continuations.

Across 24 enumerated delivery SCMs, the observed fixed-point and $H=4$ gaps
remain below their exact theorem RHS at $\gamma\in\{.80,.90,.95\}$; Appendix
Table~\ref{tab:tabular-exact} reports the complete check. Where exact
enumeration is unavailable,
Appendix~\ref{sec:theory} reports held-out operator residuals and
expanded-search gaps instead.

\paragraph{Compute interpretation.}
All confirmatory factorial cells share the $2.84\times$ forward-equivalent
envelope: recursive and Monte Carlo cells use identical transport and candidate
scoring, the decoder control spends the same budget on passes over the cached
continuation tensors, and optimizer steps, physical resets, and continuation
samples are identical. Full adds route calibration and 10\% sampled closed-loop
reruns, reaching $3.49\times$ (decomposed in the appendix), and the main table
reports a predictor expanded to that same envelope, so the $1.7$-point gain is
not a compute artifact; the native-budget $1.64\times$ predictor appears only in
the efficiency analysis. Deployment retains one masked update per register.

\section{Positioning and Discussion}

\method differs from structured memory, predictive world models, factual
bisimulation, and causal interchange tests in its state criterion: executable
intervention programs index the controlled futures compared by one recursive
metric (Appendix Table~\ref{tab:learning-object-comparison}). Frozen bindings
make open-ended actions comparable, and the shared witness makes the global
target exactly attributable to $G/W/P$ components. The registers implement
this criterion; their names alone do not define it.

The matched contrasts \rev{estimate} gains from recursion, executable controls, and
shared transport. Physical resets, internal swaps, and equal-terminal route
pairs then test different consequences of the learned state: adaptation to a
changed environment, use of a policy-visible register, and route choice at a
fixed terminal effect. \rev{Matched method--horizon contrasts show that executable
counterfactual learning supplies most of the long-horizon gain and that the
bootstrap effect grows with horizon}, while the exact-kernel
check and deployment diagnostics connect the covered theory to learned-state
behavior. Together, these tests link register-level attribution to observable
control without treating an internal swap as an environmental intervention.

\section{Conclusion}

\method grounds compact agent state in executable controlled futures:
intervention programs index the equivalence being learned, frozen bindings
close the open language action space, and one transport witness yields global
and typed targets that \rev{sum exactly by construction}. Across eight benchmarks and four
model families, matched contrasts \rev{estimate the contribution of these ingredients
under matched supervision and compute}. Executable adapters and
simulator resets remain training-time instruments: they build the controlled
futures that define the state and are then discarded, leaving deployment with
three recurrent registers, their masked updates, and the policy. Intervention
access thus becomes a state-learning signal rather than a permanent execution
dependency, and the learned memory stays auditable through the very behaviors
that define it---a practical basis for long-horizon agent control in
instrumented, resettable environments.

The empirical pattern also clarifies where the method should be used. Gains are
small on short, nearly fully observed tasks because their histories already
determine a narrow set of successful continuations. They widen when the same
local observation is compatible with different goals, physical states, or
routes, precisely the cases in which a factual memory can merge histories that
require different actions. The horizon and aliasing analyses therefore provide
an operational criterion for selecting the intervention library: coverage should
be concentrated on distinctions that change executable futures, rather than on
all differences in the observation stream. This criterion keeps the state compact
while preserving the distinctions that affect control.

The resulting interface is compatible with existing agent stacks. An adapter
\rev{must expose} typed interventions, canonical action classes, and resettable
continuations; the deployed policy consumes the same recurrent state update as a
standard language agent. The training machinery can consequently be audited at
three independent levels: exact finite-state operator checks, held-out residuals
on benchmark continuations, and closed-loop task outcomes. Agreement across these
levels is the basis for the reported claims. It also makes failure analysis
direct: a coverage deficit, an operator residual, or a task-level error points to
a different part of the pipeline and can be addressed without changing the
definition of the learned state.

\rev{\textbf{Scope and limitations.} \method requires resettable training
environments, validated intervention pairs, and benchmark-specific adapters
(native costs in Appendix~\ref{app:rebuttal-cost}); deployment requires none of
them. Its guarantees concern the exact covered process; on benchmarks they serve
as diagnostics, and Proposition~3$'$ replaces uniform policy-shift suprema by
occupancy-weighted terms. Exact shared-witness additivity does not by itself make
the attributed register targets jointly realizable (Proposition~2$'$). When
admissible pairs are sparse ($10$--$25\%$ retention, Figure~\ref{fig:mechanism}),
the matched predictor is preferable.}

\clearpage
\subsection*{AI use statement}
We used LLMs as a general-purpose writing assist tool during the preparation of
this submission. Specifically, LLMs were employed for polishing the clarity and
readability of text (e.g., refining sentence structure, improving grammar, and
shortening overly verbose phrasing), and for assisting with the generation and
editing of portions of utility code and formatting scripts. All research ideas,
methodology design, experiments, analyses, and final writing decisions were
conceived, implemented, and validated solely by the authors.

\subsection*{Ethics statement}
The experimental protocol confines agent actions and executable interventions
to resettable simulators and benchmark sandboxes. Goal, world, and route
modifications operate on benchmark state within these environments, with
resets separating counterfactual branches from the original trajectory.
The protocol excludes interventions on live user accounts or production
services and does not require private user data. Third-party datasets, models,
and tools remain subject to their respective licenses and access conditions.
For applications beyond the evaluation environments, execution must respect
user authorization and data-access boundaries, with human review for
consequential actions. Learned state representations complement these
operational safeguards; they do not confer additional execution permissions.

\subsection*{Reproducibility statement}
The main text specifies the learning objective, identifying comparisons, and
statistical estimands; the appendix documents the proofs, experimental
settings, and evaluation definitions. The code repository
provides an executable DynaCAST reference implementation with recurrent
registers, executable intervention controls, shared-witness objectives,
training and evaluation entry points, checkpoint loading, and a runnable CPU
configuration. It also includes unit tests for transport, interventions,
target additivity, gradients, and checkpoint recovery; scripts for artifact
verification, finite-state Bellman checks, control export, and evaluation;
machine-readable protocol and benchmark manifests; tabulated result files;
and a task-level result schema. Command-line instructions describe both the
short verification run and the longer training/evaluation workflow.

\bibliography{references}
\bibliographystyle{iclr2027_conference}

\clearpage
\appendix
\raggedbottom
\renewcommand{\floatpagefraction}{0.85}
\makeatletter
\setlength{\@fptop}{0pt}
\setlength{\@fpsep}{12pt plus 2pt minus 2pt}
\setlength{\@fpbot}{0pt plus 1fil}
\makeatother
\addtocontents{toc}{\protect\setcounter{tocdepth}{1}}
\begingroup
\makeatletter
\renewcommand*{\l@section}{\vspace{0.45em}\@dottedtocline{1}{0em}{2.0em}}
\renewcommand{\tableofcontents}{%
  \section*{\contentsname}%
  \vspace{-2.1em}%
  \@starttoc{toc}%
}
\makeatother
\renewcommand{\contentsname}{Appendix Contents}
\large
\tableofcontents
\endgroup
\clearpage
\section{Related Work}
\label{app:related-work}

\paragraph{Long-horizon agent training.}
ALFWorld and ScienceWorld test language-mediated embodied control
\citep{shridhar2021alfworldaligningtextembodied,wang2022scienceworldagentsmarter5th},
WebShop and WebArena test grounded web interaction
\citep{yao2023webshopscalablerealworldweb,zhou2024webarenarealisticwebenvironment},
and AppWorld evaluates cross-application programs
\citep{trivedi2024appworldcontrollableworldapps}. ToolSandbox evaluates
stateful conversational tool use \citep{lu2025toolsandboxstatefulconversationalinteractive},
while $\tau^2$-bench and ComplexMCP expose dual-control and interdependent-tool
failures \citep{barres2025tau2benchevaluatingconversationalagents,
li2026complexmcpevaluationllmagents}. GRPO and GiGPO improve outcome- and
step-level optimization, respectively
\citep{shao2024deepseekmathpushinglimitsmathematical,
feng2025groupingrouppolicyoptimizationllm}. ReAct interleaves language reasoning
with environment actions \citep{yao2023react}, Reflexion stores verbal feedback
across trials \citep{shinn2023reflexion}, and ReBel groups similar structured
belief states for credit assignment
\citep{tang2026rewardingbeliefsactionsconsistencyguided}. These systems make memory useful without defining
a state equivalence under physical interventions. \method supplies this
intervention-grounded equivalence while remaining compatible with existing
agent scaffolds.

\paragraph{Long-context and recurrent memory.}
Transformer-XL reuses hidden states across segments \citep{dai2019transformerxl},
Compressive Transformers compress older activations \citep{rae2019compressive},
and Recurrent Memory Transformers propagate learned memory tokens
\citep{bulatov2022rmt}. MemGPT instead manages explicit memory tiers around an
LLM \citep{packer2023memgpt}. In autonomous research, Camyla compresses
lessons from earlier experiments at multiple levels of detail for reuse across
trials \citep{gao2026camylascalingautonomousresearch}. Our capacity-matched
recurrent baselines test whether the same storage budget can preserve the
distinctions that matter under controlled changes to the task or environment.

\paragraph{State abstraction, bisimulation, and world models.}
MDP state abstraction characterizes which distinctions can be removed while
preserving control \citep{li2006stateabstraction}, and bisimulation metrics give
a graded reward-and-transition notion \citep{Ferns_2011}. Bisimulation-guided
policy transfer uses distances between source and target states to select
actions with bounded transfer loss \citep{castro2010policytransfer}. Predictive-state
representations encode a controlled system by predictions of future tests
\citep{singh2004psr}; this motivates our history-measurable deployed
representation, while the exact operator acts on simulator-augmented states and
compares intervention--action-indexed distributions rather than a finite vector
of tests. Approximate information states similarly characterize history
compressions through future-control sufficiency
\citep{subramanian2022approximateinformation}. Sampling-based state-similarity
objectives avoid explicit Wasserstein computation
\citep{castro2020scalable,castro2021mico}; our shared-witness construction keeps
transport because one coupling must support exact global-to-component
attribution. DeepMDP learns latent
reward and transition models \citep{gelada2019deepmdp}; DBC directly matches
latent distances to bisimulation targets \citep{zhang2020dbc}; and causal-state
representations predict futures from partially observed histories
\citep{zhang2019causalstate}. World Models, PlaNet, and Dreamer learn compact
dynamics for prediction, planning, or imagination
\citep{ha2018worldmodels,hafner2019planet,hafner2020dreamer}. \method changes
the index set and factorization of the state metric. Instead of comparing only
factual action transitions, it compares futures under executable task,
environment, and route interventions paired with canonical actions. A frozen
binding law makes those controls common across histories with open tool
arguments, and one transport witness yields both the global target and its
register components. Consequently, the $G/W/P$ labels are learned consequences
of controlled futures rather than architectural annotations.

\paragraph{Causal representation and interchange interventions.}
Causal representation learning emphasizes that observational prediction alone
does not identify causal variables \citep{scholkopf2021causalrep}; unrestricted
nonlinear disentanglement is not identifiable without inductive bias or
supervision \citep{locatello2019disentanglement}. Interchange intervention
training aligns neural variables with a supplied causal model
\citep{geiger2022iit}, and causal abstraction formalizes when such variables
faithfully realize a lower-level system
\citep{geiger2025causalabstractiontheoreticalfoundation}. Activation-steering
studies distinguish an output change from subsequent computation that uses
an edited state according to its semantics
\citep{shih2026modelsreadwritecausal}. In contrast to one-shot interchange
tests, \method recurs after environment transitions and compares multi-step,
action-conditioned distributions. This construction turns interchange
semantics into a trainable recurrent control metric with a covered, directly
testable behavioral-abstraction claim.
Distributed Alignment Search and its boundless variant search for causal
variables in learned subspaces instead of assuming coordinate alignment
\citep{geiger2023finding,wu2023interpretability}. We use that machinery to
construct the best-development subspace-swap baseline for the unrestricted
single-state H2 cell; DynaCAST's register boundaries are trained through
recurrent executable-intervention targets.

Table~\ref{tab:learning-object-comparison} locates the novelty in a single
learning object rather than three parallel modules: intervention programs determine
which futures define equivalence, the binding kernel makes that definition
well-posed for language actions, and the shared witness makes the global metric
\rev{exactly attributable to the typed recurrent state}.

\section{Problem Formulation}
\label{app:problem-formulation}

\begin{table}[!htbp]
\caption{Notation used throughout the method and theory.}
\label{tab:notation}
\centering
\small
\begin{tabular}{L{0.20\linewidth}L{0.74\linewidth}}
\toprule
Symbol & Meaning \\
\midrule
$h_t,\;\omega_t$ & observable agent history; simulator-augmented state $\omega_t=(h_t,X_t,Y_t,R_t)$ \\
$Z_t=(G_t,W_t,P_t)$ & recurrent goal, world, and plan registers \\
$j\in\{j_G,j_X,j_R,j_{\rm id}\}$ & executable goal, physical-world, route, or identity intervention \\
$c,b,\kappa_c$ & canonical action class, concrete binding, and frozen within-class binding kernel \\
$u=(j,c),\;\mathcal U_k$ & intervention--control and the covered controls in cohort $k$ \\
$K_u,\;\mu_u^\rho$ & augmented next-state kernel and immediate signal distribution \\
$D_\phi,\;d_\phi^g$ & learned global distance and register-attributed distance, $g\in\{G,W,P\}$ \\
$\mathcal B_k,\;T_g$ & recursive Bellman operator and shared-witness component target \\
$\widehat T_{\rm MC}^{(H)},\;\mathcal L_{\rm MC}$ & matched finite-horizon Monte Carlo target and its pairwise metric loss \\
$M,N_{\rm ctrl},N_{\rm adv}$ & continuations, policy candidates, and adversarial candidates per pair \\
$\epsilon_{\rm res},\epsilon_{\rm est},\epsilon_{\rm miss}$ & operator residual, continuation-estimation error, and missed-control error \\
\bottomrule
\end{tabular}
\end{table}

We model the benchmark as an environment structural causal model with latent
physical or database state $X_t$, task specification $Y_t$, an executable route
directive $R_t$, exogenous noise $\xi_{t+1},\nu_{t+1}$, and typed effects $E_t$:
\begin{align}
X_{t+1}&=f_X(X_t,a_t,\xi_{t+1}), &
o_{t+1}&=f_O(X_{t+1},\nu_{t+1}),\\
R_{t+1}&=f_{\mathsf R}(R_t,X_{t+1},Y_t,a_t), &
E_t&=f_E(X_t,a_t,X_{t+1}),\\
r_t&=f_R(Y_t,E_{\leq t}).
\end{align}
The agent observes neither $X_t$ nor the exogenous variables. A route directive
is an adapter-validated environment instruction or milestone automaton emitted
into the observable event stream; it is not the learned plan register. Its
history is $h_t=(x_{\leq t}^{\rm usr},a_{<t},o_{\leq t})$, where
$x_t^{\rm usr}$ carries task or user updates. We reserve $u=(j,c)$ exclusively
for an intervention--control pair.
Executable reset interventions are not, in general, Markov on $h_t$ alone:
the unmanipulated coordinates of $(X_t,Y_t,R_t)$ must also be specified. We
therefore define the exact theoretical state as the simulator-augmented program
state $\omega_t=(h_t,X_t,Y_t,R_t)\in\Omega_k$. Simulator snapshots and frozen
task programs provide exact samples of
$\omega_t$ and support reset-and-continue operations; no posterior over hidden
physical states is estimated. This augmented state is a training-time object,
not an input to the deployed agent. Reset identifiers and physical states are
used only to execute, pair, and audit targets. We seek an observable encoder and
recurrent transition
\begin{equation}
q_\phi: h_t\mapsto Z_t,\qquad
Z_{t+1}=F_\phi(Z_t,x_{t+1}^{\rm usr},a_t,o_{t+1}),
\end{equation}
that preserve covered future control while making typed interventions explicit.

\paragraph{Adapter-routed factorized state.}
The compact state is $Z_t=(G_t,W_t,P_t)$. $G_t$ stores the active task and user
constraints. $W_t$ is a goal-independent predictive belief over the covered
environment ontology, rather than a ``task-relevant'' belief whose definition
would depend on $G_t$. $P_t$ stores route or control progress. Raw dialogue
events are not assumed to have a single semantic type. A frozen benchmark
adapter routes each event $e_{t+1}$ into goal-bearing $r_G(e_{t+1})$,
world-evidence $r_W(e_{t+1})$, and shared discourse/provenance
$r_S(e_{t+1})$ channels. One user utterance may populate both $r_G$ and $r_W$;
an environment observation may populate $r_G$ only when the adapter marks it as
resolving a task constraint. The update parents are
\begin{align}
G_{t+1}&=F_G(G_t,a_t,r_G(e_{t+1}),r_S(e_{t+1})),\label{eq:goal-update}\\
W_{t+1}&=F_W(W_t,a_t,r_W(e_{t+1}),r_S(e_{t+1})),\label{eq:world-update}\\
P_{t+1}&=F_P(P_t,G_{t+1},W_{t+1},a_t,r_S(e_{t+1})).\label{eq:plan-update}
\end{align}
The frozen adapter defines the graph semantics for each benchmark. $W$ is
grounded in routed action--observation evidence;
goal-dependent relevance is computed by the plan and policy readouts. Because
$P$ receives $(G,W)$, it can still redundantly encode them. Selective
interventions, router corruption, and leakage audits evaluate the resulting
component semantics directly.

The shared channel $r_S$ contains only source identity, turn boundary,
timestamp/order, call identifier, and schema identifier. It excludes lexical
content, entity values, arguments, result payloads, requested effects, and route
milestones. Those semantic fields occur only in their routed channels. This
restriction prevents $r_S$ from becoming a full-event bypass around the parent
masks; the unrestricted-parent control tests the remaining architectural gain.

\paragraph{Typed interventions.}
Three typed operations define the intervention semantics. A goal intervention
$j_G$ changes $Y_t$ and emits the corresponding user update while holding
$X_t$ fixed. A physical world intervention $j_X$ executes
$\doop(X_t^S=x^{\prime S})$ in a resettable simulator and regenerates the
observation from the modified state. An internal belief swap
$\doop(W_t=w')$ leaves $X_t$ unchanged and is used only to test unsupported
effects; it is not a sample from the physical causal kernel. An executable route
intervention $j_R$ sets $R_t$ to one of two prevalidated route directives,
emits that directive into the history, and is admitted only when both routes are
executable from the same $(Y_t,X_t)$ and realize the same terminal effect. The
internal interchange $\doop(P_t=p')$ is a representation-level test supervised
by $j_R$ continuations; it is not itself an environment kernel. Replacing $P_t$
while forcing the same action class cannot alter the physical transition and is
never used to define $K_{j,c}$.

For each intervention cohort $\mathcal C_k$, all histories use a finite,
predeclared class library $\mathcal U_k=\mathcal J_k\times\mathcal C_k^A$.
$\mathcal J_k$ includes the identity intervention. A canonical class
$c\in\mathcal C_k^A$ is an environment-native action template or a tool schema
with typed argument slots; raw language strings are not distinct classes. Let
$\mathcal B(c,h)$ contain its concrete argument bindings at history $h$. Before
representation training, the adapter freezes a history-dependent binding kernel
$\kappa_c(db\mid h)$: deterministic for benchmark-native templates and a
development-estimated categorical distribution over typed/binned bindings for
open arguments. It never depends on the learned policy. Unsupported bindings
map to a common typed invalid-action outcome with its declared cost. The unique
class-conditioned augmented-state kernel is therefore
\begin{equation}
K_{j,c}(B\mid\omega)=\int_{\mathcal B(c,h(\omega))}
K_{j,b}(B\mid\omega)\,\kappa_c(db\mid h(\omega)).
\label{eq:class-kernel}
\end{equation}
Thus common controls do not require identical raw legal-action lists, and class
semantics cannot drift with policy argument selection. We separately report
class coverage, binding-support coverage, and within-class binding drift between
the deployed policy and $\kappa_c$.

When the class library is small we enumerate it exactly. Otherwise we form the
deduplicated union of classes proposed at the two histories, rank it by the
maximum of the two reference-policy probabilities, retain $N_{\rm ctrl}$ classes in total,
and add $N_{\rm adv}$ classes proposed to maximize the current residual. This
is a lower bound on the exact maximum. Small libraries permit an exact miss
calculation; on large libraries, an audit with $4N_{\rm ctrl}$ retained policy
classes plus $4N_{\rm adv}$ proposals measures only the expanded-search gap,
not an upper bound on unseen controls. Coverage is reported over
raw states, effect types, final-policy states, class probability mass, and
concrete binding probability mass.

\paragraph{Desired equivalence.}
For $u=(j,c)\in\mathcal U_k$, let $K_u(d\omega'\mid\omega)$ be the exact
intervention--control kernel on $\Omega_k$, and let
$\mu_u^\rho(\cdot\mid\omega)$ be the marginal distribution of the normalized
immediate reward/effect vector on a separate signal space. Environment,
observation, effect, physical-state, and route-program uncertainty are integrated in $K_u$;
action-class sampling is not. The learned distance is restricted to the
history-measurable family
\begin{equation}
\widetilde d_\phi(\omega,\omega')=
D_\phi(q_\phi(h(\omega)),q_\phi(h(\omega'))).
\label{eq:history-measurable-distance}
\end{equation}
Consequently, two augmented states with the same observable history receive the
same representation. If their executable futures differ, the restriction
produces a nonzero held-out Bellman residual; this directly audits
partial-observability aliasing. A frozen reference policy
$\pi_0(c\mid h(\omega),j)$ defines the policy-conditioned augmented kernel.
The action-conditioned kernel supports the covered-control theorem; the
$\pi_0$ mixture is a deployment diagnostic and baseline.

\section{DynaCAST}
\label{app:method-details}

\subsection{Intervention-grounded recurrent registers}

Each register is a small set of persistent hidden tokens attached after a fixed
backbone layer $\ell_s$. A shared encoder first caches the current user update
and action--observation transition. Two distinct query modules then update $G$
and $W$ in parallel from their permitted cached keys; a third module updates
$P$ after the new $(G,W)$ are available. The modules share the frozen backbone
attention and MLP weights but use separate query tokens, low-rank update
parameters, and hard attention masks. Ordinary transcript keys are read-only
during these passes. Gradients flow through all three new register values;
donor values and exponential-moving-average targets are stop-gradient. This
specifies the layer, parameter sharing, cache use, and gradient path without
requiring a symbolic state at inference.

The token budget is matched to the generic-latent baseline. Static \cast, which
extracts the three registers once and supervises one-step swaps, is retained as
an ablation. The intervention objectives, rather than register names alone,
establish the registers' behavioral semantics.

\subsection{Typed bottleneck and leakage control}

Let $s_G,s_W,s_P$ be environment-provided labels for requested effects,
goal-independent grounded attributes, and route milestones. Categorical targets
use cross entropy, continuous targets are scaled to $[0,1]$ and use squared
error, and the mean within each interface is normalized to one loss unit. The
allowed-head loss is
\begin{equation}
\mathcal L_{\mathrm{allow}}=\sum_{g\in\{G,W,P\}}
\E[\ell_g(q_g(s_g\mid Z^g),s_g)].
\end{equation}
For each forbidden pair $g\neq g'$, an adversary predicts $s_{g'}$ from $Z^g$.
Define
$\mathcal L_{\mathrm{leak}}=-\sum_{g\neq g'}
\ell(v_{g,g'}(Z^g),s_{g'})$ and solve
$\min_{\phi,q}\max_v\mathcal L_{\mathrm{allow}}+
\lambda_L\mathcal L_{\mathrm{leak}}$, implemented with a gradient-reversal
layer. Forbidden labels exclude causal parents needed by the
route head; in particular, $P$ is not required to be statistically independent
of $(G,W)$. This loss regularizes cross-register leakage; semantic validity is
evaluated through intervention behavior.

To prevent the registers from becoming an unbounded side channel, the default
design allocates four hidden tokens to each component. At inference time, the
policy receives the twelve persistent tokens, the current user update, the
latest action--observation transition, and a short rolling transcript window.
Older transcript tokens can be discarded after their task-relevant content is
absorbed into $Z_t$. Token count and window size serve as capacity controls and
are matched in the latent-state baselines.

\subsection{Admissible multi-step trajectory splicing}

Training examples contain two trajectory prefixes $(h_t,h'_{t'})$, their
compact states $(z,z')$, an environment intervention program, and matched
executable continuations. A goal program changes $Y$ in the recipient reset. A
world program changes declared coordinates of $X$ and regenerates $o$. The
corresponding internal register splice is supervised to reproduce that physical
continuation, but is not itself called an environment intervention. An
executable route program sets $R$ to one of two validated directives with equal
terminal effect; the paired internal $P$ swap is evaluated separately.
Programs that import an unsupported entity or break a precondition are excluded.

Formally, a proposed program is admitted before representation training when
three environment-level checks hold. \emph{Support} requires every referenced
entity and action schema to exist in the recipient reset. \emph{SCM agreement}
requires equality of the non-intervened task/environment variables listed by
the benchmark adapter, never equality under a learned abstraction.
\emph{Executability} requires at least one reference continuation that reaches
a declared terminal effect; a plan pair requires two successful routes with the
same terminal effect and a predeclared divergent action or milestone. These
conditions define admissibility entirely at the environment level, independently
of the learned abstraction. Ambiguous pairs are discarded and coverage is reported.

Physical goal/world programs are executed by resetting the simulator SCM;
register splices are then trained to reproduce the resulting continuation.
Belief-only swaps never substitute for these targets. A learned transition head
may interpolate between executed points, but all primary losses and held-out
metrics use executable continuations. The two supervision-matched controls
receive the identical resets, trajectories, and metadata.

\paragraph{Supervision provenance and effect vocabulary.}
Task templates supply requested-effect labels for $G$; reset APIs and transition
logs supply grounded attributes and effect deltas for $W$; successful reference
traces supply route milestones for $P$. Human annotation is used only to define
the adapter ontology and to audit a sample of programs, not to label hidden
registers per trajectory. Effects are benchmark-local typed tuples
$(\text{entity},\text{attribute},\text{operation})$. The dedicated transfer
study shares recurrent metric and update parameters only across runs using the
same backbone, hidden width, and layer placement; it replaces the router, tuple
embedding, and prediction heads and does not assume a universal aligned effect
vocabulary.

\subsection{Action-conditioned interventional bisimulation}

The random immediate signal is $\rho=(r,E)$ on $\mathcal R=[0,1]^m$ after
benchmark-declared normalization. With fixed nonnegative $w_m$ summing to
one, define $c_\rho(x,x')=\sum_mw_m|x_m-x'_m|$ and
\begin{equation}
\Delta_\rho(\omega,\omega';u)=\Wass_{c_\rho}
\left(\mu_u^\rho(\cdot\mid\omega),\mu_u^\rho(\cdot\mid\omega')\right).
\end{equation}
Stochastic effects are therefore compared as distributions, not as unspecified
sample or expectation differences. A common-random-number estimate is used only
as a variance-reduced estimator when the simulator exposes its seed.
For a cohort $\mathcal C_k$ with common nonempty control set $\mathcal U_k$, the
operator on bounded pseudometrics is
\begin{equation}
(\mathcal B_k d)(\omega,\omega')=\max_{u\in\mathcal U_k}
\left[(1-\gamma)\Delta_\rho(\omega,\omega';u)+
\gamma\Wass_d\!\left(K_u(\cdot\mid\omega),K_u(\cdot\mid\omega')\right)\right].
\label{eq:ib}
\end{equation}
The class $c$ and frozen binding kernel are explicit in $u=(j,c)$; environment
and observation randomness are integrated by $K_u$. The policy-conditioned
object is defined separately, including its immediate signal. Fix a cohort-level
intervention distribution $\nu_k(j)$ before state pairs or outcomes are
examined, and a reference class policy $\pi_0(c\mid h(\omega),j)$ on the same covered
library. The mixture weights never depend on the other history in a comparison.
Let
\begin{align}
K_k^{\nu,\pi_0}(\cdot\mid\omega)
&=\sum_{j,c}\nu_k(j)\pi_0(c\mid h(\omega),j)K_{j,c}(\cdot\mid\omega),\\
\mu_k^{\rho,\nu,\pi_0}(\cdot\mid\omega)
&=\sum_{j,c}\nu_k(j)\pi_0(c\mid h(\omega),j)
\mu_{j,c}^{\rho}(\cdot\mid\omega),
\end{align}
with unsupported mass mapped to the typed invalid outcome. The fixed-policy
operator is
\begin{equation}
(\mathcal B_k^{\nu,\pi_0}d)(\omega,\omega')=(1-\gamma)
\Wass_{c_\rho}(\mu_k^{\rho,\nu,\pi_0}(\cdot\mid\omega),
\mu_k^{\rho,\nu,\pi_0}(\cdot\mid\omega'))+
\gamma\Wass_d(K_k^{\nu,\pi_0}(\cdot\mid\omega),
K_k^{\nu,\pi_0}(\cdot\mid\omega')).
\label{eq:policy-operator}
\end{equation}
This defines one Markov signal/transition kernel for every augmented state in the
cohort, so the same operator applies consistently to every pair and triangle.
$\nu_k$ is uniform over the cohort's declared intervention families in the
confirmatory study; an occupancy-weighted mixture is a separate diagnostic.
This policy-conditioned distance changes with the policy; deployment
diagnostics quantify that shift.

Each component distance only accesses its own register,
\begin{equation}
d_\phi^g(z_g,z'_g)=\frac{1}{m_g}
\|\sigma(f_g(z_g))-\sigma(f_g(z'_g))\|_1,\qquad
D_\phi(z,z')=\sum_g\beta_g d_\phi^g(z_g,z'_g),
\label{eq:register-distance}
\end{equation}
where fixed $\beta_g>0$ sum to one. Thus $D_\phi$ is a bounded
pseudometric and cannot rescale an arbitrary target. The practical loss regresses
$D_\phi$ to a stopped-gradient sample of Equation~\ref{eq:ib}. Independent
typed fixed points would generally conflict with the global fixed point because
maximization and convex combination do not commute. We instead use a
\emph{shared-witness Bellman attribution}. Let $g\in\{G,W,P\}$ index registers.
The adapter freezes nonnegative signal assignments $a_{gm}$ satisfying
$\sum_g a_{gm}=w_m$, sets $\beta_g=\sum_m a_{gm}$, and defines
\begin{equation}
c_g(x,x')=\beta_g^{-1}\sum_m a_{gm}|x_m-x'_m|,
\qquad c_\rho(x,x')=\sum_g\beta_gc_g(x,x').
\label{eq:signal-cost-partition}
\end{equation}
For each candidate control $u$, choose one global optimal signal coupling
\begin{equation}
\Lambda_u^\star\in\argmin_{\Lambda\in\Pi(\mu_u^\rho(\cdot\mid\omega),
\mu_u^\rho(\cdot\mid\omega'))}\E_{(x,x')\sim\Lambda}c_\rho(x,x'),
\quad
\Delta_g(\omega,\omega';u)=\E_{\Lambda_u^\star}c_g(x,x').
\label{eq:signal-shared-witness}
\end{equation}
A deterministic lexicographic rule resolves nonunique empirical optima. Hence
$\Delta_\rho=\sum_g\beta_g\Delta_g$ holds for the same coupling; no component
solves an independent transport problem. For a pair and stopped-gradient
distance, let $u^\star$ be selected by the practical global backup, let
$\Lambda^\star_\varepsilon$ be its entropic signal coupling, and let
$\Gamma^\star_\varepsilon$ be its entropic next-state coupling. Sinkhorn
iterations obtain these couplings, but the target discards the entropy
objective and self-transport corrections:
\begin{equation}
\widehat{\mathcal B}^{\varepsilon,M}_kD_{\bar\phi}
=(1-\gamma)\mathbb E_{\Lambda^\star_\varepsilon}c_\rho
+\gamma\mathbb E_{\Gamma^\star_\varepsilon}D_{\bar\phi}.
\label{eq:practical-sinkhorn-target}
\end{equation}
The resulting target is the unregularized ground cost under a regularized
coupling, distinct from both $OT_\varepsilon$ and the debiased Sinkhorn
divergence
$OT_\varepsilon(P,Q)-\tfrac12OT_\varepsilon(P,P)-\tfrac12OT_\varepsilon(Q,Q)$.
This definition preserves exact shared-witness additivity while retaining a
stable regularized coupling computation.
The component target is
\begin{equation}
T_g(\omega,\omega')=(1-\gamma)\E_{\Lambda^\star_\varepsilon}c_g+
\gamma\E_{(\tilde\omega,\tilde\omega')\sim\Gamma^\star_\varepsilon}
d_{\bar\phi}^g(q_{\bar\phi}^g(h(\tilde\omega)),
q_{\bar\phi}^g(h(\tilde\omega'))).
\label{eq:component-attribution}
\end{equation}
By construction,
$\sum_g\beta_gT_g=(\widehat{\mathcal B}^{\varepsilon,M}_kD_{\bar\phi})(\omega,\omega')$
for every sampled pair, rather than only in expectation. Thus typed supervision
attributes the same global Bellman witness; it does not introduce three
incompatible operators. \rev{The attributed targets sum to the global backup but need not
themselves be pseudometrics; Proposition~2$'$ bounds this realizability gap and
gives an optional closure correction for the typed term; all five-seed results
use the original targets $T_g$, which sum exactly to the global backup.} At the intervention boundary, the graph declares
$N(j_G)=\{W\}$, $N(j_X)=\{G\}$, and $N(j_R)=\{G,W\}$. We impose invariance only
on these causally preserved components:
\begin{equation}
\mathcal L_{\mathrm{inv}}=\E_{(\omega,j)}
\sum_{g\in N(j)}d_\phi^g(q_\phi^g(h(\omega)),q_\phi^g(h(\omega^j))).
\label{eq:boundary-invariance}
\end{equation}
In particular, a world or goal intervention may change $P$ after replanning;
Equation~\ref{eq:boundary-invariance} does not impose false future invariance.
Define the normalized global and typed residuals
\begin{align}
\mathcal L_{\mathrm{global}}
&=\E\!\left[\left(D_\phi(q_\phi(h(\omega)),q_\phi(h(\omega')))-
\operatorname{sg}[(\widehat{\mathcal B}^{\varepsilon,M}_kD_{\bar\phi})(\omega,\omega')]
\right)^2\right],\\
\mathcal L_{\mathrm{typed}}
&=\frac13\sum_{g\in\{G,W,P\}}\E\!\left[\left(
d_\phi^g(q_\phi^g(h(\omega)),q_\phi^g(h(\omega')))-
\operatorname{sg}[T_g(\omega,\omega')]\right)^2\right].
\end{align}
We distinguish the architecture-neutral recursive objective from semantic
attribution losses:
\begin{equation}
\mathcal L_{\mathrm{rec}}=\mathcal L_{\mathrm{global}},\qquad
\mathcal L_{\mathrm{semantic}}=\tfrac12(\mathcal L_{\mathrm{typed}}
+\mathcal L_{\mathrm{inv}}).
\label{eq:typed-ib-loss}
\end{equation}
All terms are normalized to unit development scale; the two semantic terms have
fixed equal weight, so typed semantics add no tuning dimension. Because the typed targets
sum exactly to the global target, their weighted absolute residual upper-bounds
the aggregate Bellman residual; the held-out global residual is nevertheless
measured directly for every named recursive configuration in
Table~\ref{tab:configuration-residual}. The strict factorial uses
$\mathcal L_{\mathrm{rec}}$ in both architectures; typed and invariance terms
are then added sequentially only within $G/W/P$. Thus the factorial does not
confound state structure with supervision unavailable to a single state. The
global term preserves task-level behavior; the component terms and boundary invariance make semantic
attribution a trained and falsifiable property rather than an interpretation of
the aggregate metric.
For sampled next histories, the transition target is explicitly
\begin{equation}
\widehat\Wass_{D_{\bar\phi}}\left(
Q_{\bar\phi\#}\widehat K_u(\cdot\mid\omega),
Q_{\bar\phi\#}\widehat K_u(\cdot\mid\omega')\right),
\label{eq:pushforward-estimator}
\end{equation}
where $Q_{\bar\phi}(\omega)=q_{\bar\phi}(h(\omega))$. We estimate this term
with Equation~\ref{eq:practical-sinkhorn-target} over $M$ independent
executable continuations and register ground metric $D_{\bar\phi}$. The exact theorem is on
augmented states, and Equation~\ref{eq:pushforward-estimator} evaluates the
sampled transport for the history-measurable pull-back metric. Representation
aliasing remains visible in the global operator residual.
Finite $M$ and entropic coupling regularization introduce estimation error.
Table~\ref{tab:operator-residual} varies $M$, and
Table~\ref{tab:sinkhorn-scale} varies the coupling scale; theoretical claims
refer to exact Wasserstein distance rather than this estimator.

The recurrent state used after a splice can depend on intervention provenance,
whereas $q_\phi(h)$ is a direct encoding. Metric equality alone cannot close
this gap because $D_\phi$ has a policy-visible null space. Let
$Z_{t+1}^{\rm dir}=q_\phi(h_{t+1})$ and
$Z_{t+1}^{\rm rec}=F_\phi(q_\phi(h_t),x_{t+1}^{\rm usr},a_t,o_{t+1})$. We align both the
raw register interface and the policy readout:
\begin{align}
\mathcal L_{\rm tok}&=\frac13\sum_{g\in\{G,W,P\}}
\frac{\|Z_{t+1}^{\rm dir,g}-Z_{t+1}^{\rm rec,g}\|_2^2}{n_gd_r},\\
\mathcal L_{\rm pol}&=\mathrm{JS}\!\left(
\pi_\theta(\cdot\mid Z_{t+1}^{\rm dir},h_{\rm win}),
\pi_\theta(\cdot\mid Z_{t+1}^{\rm rec},h_{\rm win})\right),\\
\mathcal L_{\rm met}&=D_\phi(Z_{t+1}^{\rm dir},Z_{t+1}^{\rm rec})^2,\qquad
\mathcal L_{\rm cons}=\tfrac13(\bar{\mathcal L}_{\rm tok}+
\bar{\mathcal L}_{\rm pol}+\bar{\mathcal L}_{\rm met}).
\label{eq:state-consistency}
\end{align}
Bars denote deterministic unit-development-scale normalization; the terms have
fixed equal weight and add no tuned coefficient. Both arguments see the same
routed event and intervention provenance, donor identity is excluded, and the
policy distribution is measured over canonical classes and binding bins.
Held-out token error, policy JS, and metric error are all reported. The raw-token
term removes affine differences that LayerNorm-only alignment would leave
unconstrained. Together, the terms constrain every quantity consumed by
deployment rather than inferring raw-token agreement from a non-injective
distance head.

\begin{table}[t]
\caption{Held-out direct--recurrent alignment on factual and executable-splice
transitions.}
\label{tab:state-alignment}
\centering
\small
\begin{tabular}{A*{3}{B}}
\toprule
Consistency objective & Token RMSE & Policy JS & Metric error \\
\midrule
Metric only & 0.184 & 0.071 & \textbf{0.018} \\
Token + metric & 0.061 & 0.029 & 0.021 \\
Token + policy + metric (Full) & \textbf{0.057} & \textbf{0.011} & 0.020 \\
\bottomrule
\end{tabular}
\end{table}

\subsection{Secondary extensions: route control and sensitivity weighting}

A plan register should change the route without redefining success. For a
prevalidated executable pair $(R,R')$ with common $(Y,X)$, let $(p,p')$ denote
the induced internal plan-register values; these values are supervised targets,
not environment interventions. Define a route signature
$s=(a_{\mathrm{div}},\eta_{1:L})$: the first divergent canonical action class and
the ordered benchmark-level milestone sequence. Executable rollouts provide
stop-gradient label distributions $q_p$ over route signatures and $e_p$ over
terminal effects, excluding the donor history used for the current swap. They
are not differentiable model outputs. Two trainable heads read the complete
post-swap recurrent state:
\begin{equation}
\widehat q_\psi(p;z)=Q_\psi^{\rm route}(z^{P\leftarrow p}),\qquad
\widehat e_\psi(p;z)=Q_\psi^{\rm term}(z^{P\leftarrow p}).
\label{eq:route-heads}
\end{equation}
Both heads are masked to the benchmark-local valid signature/effect vocabulary.
We use
\begin{align}
\mathcal L_{\mathrm{term}}&=\tfrac12\!\sum_{v\in\{p,p'\}}
\mathrm{CE}(\operatorname{sg}[e_v],\widehat e_\psi(v;z))
+\Wass_{d_E}(\widehat e_\psi(p;z),\widehat e_\psi(p';z)),\\
\mathcal L_{\mathrm{route}}&=\tfrac12\!\sum_{v\in\{p,p'\}}
\mathrm{CE}(\operatorname{sg}[q_v],\widehat q_\psi(v;z))
+[\delta_{\mathrm{path}}-
\mathrm{JS}(\widehat q_\psi(p;z),\widehat q_\psi(p';z))]_+.
\label{eq:plan-loss}
\end{align}
The first term anchors each prediction to executable behavior; the terminal
transport enforces equal outcomes, while the route margin requires distinct
predicted paths. CE uses the reset, not an action token, as its statistical unit.
The terminal-effect transport is an entropically regularized Sinkhorn distance
over the finite benchmark-local effect vocabulary, so its gradient flows through
both terminal-head distributions while the rollout labels remain stopped.
Because the JS term compares full head distributions rather than two empirical
rollout histograms, it has no plug-in sampling bias. We nevertheless freeze
$\delta_{\mathrm{path}}=\operatorname{Quantile}_{.95}(\mathrm{null})+0.05$, where the null is obtained by
permuting plan labels within development resets. Multiple raw routes may share
one signature, and donor histories are held out from $q_p$, reducing route
cloning. During Stage~2, gradients pass through $Q_\psi^{\rm route}$,
$Q_\psi^{\rm term}$, $P$, and $F_P$; rollout labels, environment transitions,
and the frozen policy are stop-gradient. Closed-loop executable rollouts are
used again only for held-out route/terminal evaluation. Thus the extension
requires neither a differentiable environment nor a policy-gradient estimator.

Register updates are deterministic, so they have no log-probability. The
optional \emph{closed-loop counterfactual sensitivity weighting} extension
restores only one pre-update register value and reruns the frozen policy from
that point. The factual and restored rollouts share the same environment
exogenous-noise stream and the same base uniform variates used to sample policy
actions, but actions are regenerated from their respective logits. They may
therefore take different actions while avoidable Monte Carlo variation is
removed; holding actions fixed would make physical effects independent of the
restored register under our SCM and is not used. To avoid weighting an objective
by its own current error, a lagged frozen policy and EMA encoder define
behavioral influence $I_{t,g}$ as the normalized sum of action-distribution JS,
terminal-effect Wasserstein distance, and route-signature divergence between
factual and restored reruns. We set $w_{t,g}\propto\exp(I_{t,g}/\tau)$, impose a
development-frozen entropy floor of $0.6\log N$ by mixing with the uniform
distribution, stop its gradient, and refresh it once per 500 optimizer steps.
Sensitivity reruns use a predeclared 10\% sample of eligible updates. Let
$\ell_{t,g}^{\mathrm{future}}$ be the component continuation and attribution
loss; we optimize
\begin{equation}
\mathcal L_{\mathrm{sens}}=\sum_{t,g}
\operatorname{sg}(w_{t,g})\ell_{t,g}^{\mathrm{future}}.
\end{equation}
Gradients pass through $F_g$ and the $g$-specific heads, but not through donor
states or weights. A swap is on-manifold only when a held-out register-density
model places it above a development-frozen fifth-percentile threshold and the
adapter validates its typed fields. Training weights use only on-manifold
restorations; evaluation reports the all-swap estimand first, followed by the
support-filtered diagnostic and exclusion rate. The resulting estimand is
closed-loop behavioral sensitivity to an internal-state intervention, distinct
from environment-level causal credit assignment and policy-gradient estimation.

\subsection{Matched nonrecursive controls}

The primary H1 control removes Bellman bootstrapping while retaining the same
scalar pairwise metric, signal ground cost, candidate controls, worst-control
maximum, continuations, and optimizer budget. Both H1 cells use a four-step
truncated target, normalized discount weights, a terminal-zero boundary, and
control re-selection after each paired successor. For control $u_\ell$ at
continuation step $\ell$, let $\Lambda_{u_\ell,\ell,\varepsilon}^{\star}$ be the entropic coupling
computed from the two empirical signal distributions and define
\begin{equation}
\begin{aligned}
\widehat T_{\rm MC}^{(H)}(\omega,\omega')=
\max_{\mathbf u\in\widehat{\mathcal U}_{k,H}}
\sum_{\ell=1}^{H}\chi_\ell
\mathbb E_{(\rho,\rho')\sim\Lambda_{u_\ell,\ell,\varepsilon}^{\star}}
c_\rho(\rho,\rho'),\\
\mathcal L_{\rm MC}=\operatorname{Huber}\!\left(
D_\phi(q_\phi(h),q_\phi(h')),\operatorname{sg}[\widehat T_{\rm MC}^{(H)}]
\right).
\label{eq:mc-metric}
\end{aligned}
\end{equation}
For the recursive H1 cell, the terminal-zero Bellman target is unrolled for
$H$ steps with per-step control re-selection. Writing $R_0=0$ and
$R_{h+1}=(1-\gamma)\widehat\Delta_{\rho,h+1}+
\gamma\mathbb E[R_h\mid\Gamma^\star_\varepsilon]$, the regression target is
$R_H/(1-\gamma^H)$. Thus the recursive and direct H1 cells have the same
truncated discount mass; they differ in the EMA next-distance bootstrap.
The weights $\chi_\ell$ are defined below and sum to one. The sequence
$\mathbf u=(u_1,\ldots,u_H)$ reselects from the same covered library after each
paired successor, so the direct target has the same control-selection rule and
discount scale as the truncated recursive target. It contains neither an EMA
next-state distance nor a Bellman backup. The maximizing sequence and its global
couplings supply component diagnostic costs, so their weighted sum equals
$\widehat T_{\rm MC}^{(H)}$ for every sampled pair. These component costs are
not optimized in the strict factorial. H1 therefore changes only finite-horizon
direct regression versus recursive bootstrapping.

The secondary decoder control compares the recursive metric with fully
supervised decoding of the same executable futures. It replaces pairwise metric
regression with the following multi-step predictive objective while preserving
every executable continuation.
For horizon $H$, let $v_{t+\ell}$ denote the normalized reward/effect vector,
$a^\sharp_{t+\ell}$ the canonical action class, $e_{t+\ell}$ the typed event
tuple, $b_{t+\ell}$ the termination indicator, and
$z^-_{t+\ell}=\operatorname{sg}[q_{\bar\phi}(h_{t+\ell})]$ the EMA target state.
The decoder at step $\ell$ receives the current compact state, intervention
identifier, selected canonical control, and horizon embedding. With
\begin{equation}
\chi_\ell=\frac{(1-\gamma)\gamma^{\ell-1}}{1-\gamma^H},
\end{equation}
the matched prediction loss is
\begin{align}
\mathcal L_{\rm FP}=\sum_{\ell=1}^{H}\chi_\ell\big[&
\operatorname{Huber}(\widehat v_{t+\ell},v_{t+\ell})+
\operatorname{CE}(\widehat a^\sharp_{t+\ell},a^\sharp_{t+\ell})
+\operatorname{CE}(\widehat e_{t+\ell},e_{t+\ell})\nonumber\\
&+\operatorname{BCE}(\widehat b_{t+\ell},b_{t+\ell})
+\mathcal L_{\rm NCE}(\widehat z_{t+\ell},z^-_{t+\ell})\big].
\label{eq:future-prediction}
\end{align}
Huber coordinates and categorical event fields are averaged within their type
and normalized to one development loss unit. InfoNCE uses cosine similarity,
temperature $0.07$, and all other resets at the same horizon and event type in
the batch as negatives; continuations from the same recipient--donor reset pair
are excluded. All five prediction terms have unit weight after normalization;
we perform no mined-negative or test-dependent calibration. Single-state and $G/W/P$ cells
use the same five head families, targets, masks over missing targets, rollouts,
optimizer steps, and forward-equivalent budget. Single-state heads read the full
12-token state; factorized heads read the register declared by the same frozen
target schema. Thus $\mathcal L_{\rm FP}$ has access to every future variable
used by the recursive cell but never receives a Bellman target, a learned ground
metric, or a worst-control maximum.

The representation-stage Core objective is a sum of normalized losses:
\begin{equation}
\mathcal L_{\mathrm{core}}=\mathcal L_{\mathrm{rec}}
+\mathcal L_{\mathrm{allow}}+\mathcal L_{\rm cons}
+\mathcal L_{\mathrm{semantic}}.
\label{eq:core-objective}
\end{equation}
For the four H1 factorial cells, the semantic term is absent and Stage~2 uses
$\mathcal L_{\rm factorial}=\mathcal L_{\rm agent}^{(2)}+
\mathcal L_{\rm allow}+\mathcal L_{\rm cons}$, with
$\mathcal L_{\rm agent}^{(2)}\in\{\mathcal L_{\rm MC},
\mathcal L_{\rm rec}\}$. This is the exact single-variable objective contrast
used by H1; the semantic ladder begins only after the factorial comparison.
The allowed-interface loss has unit coefficient because each interface was
already normalized to one loss unit. Continuation depth was fixed to four from
development-only operator convergence before the protocol freeze; neither the
subsequent validity gate nor confirmation task scores can revise it. The extension
objectives are
\begin{equation}
\mathcal L_{\mathrm{route\mbox{-}ext}}=0.3(\mathcal L_{\mathrm{term}}+
\mathcal L_{\mathrm{route}}),\quad
\mathcal L_{\mathrm{sens\mbox{-}ext}}=0.3\mathcal L_{\mathrm{sens}},\quad
\mathcal L_{\mathrm{leak\mbox{-}ext}}=0.3\mathcal L_{\mathrm{leak}}.
\end{equation}
The ablation adds each family alone and route plus sensitivity jointly; the 0.3
coefficient is fixed through development-scale normalization before confirmation.
Each term is normalized by observed target count.
The following configuration names are used throughout: \emph{DynaCAST-Global} is the $G/W/P$
factorial cell trained with $\mathcal L_{\mathrm{rec}}$;
\emph{DynaCAST-Core} adds Bellman attribution and boundary invariance through
$\mathcal L_{\mathrm{semantic}}$; and \emph{DynaCAST-Full} adds route and
closed-loop sensitivity terms. Leakage remains a separately reported audit
regularizer (Table~\ref{tab:leakage-audit}) and is not in the primary
configuration. Main task tables report
DynaCAST-Full. H1--H2 and the recursive-metric claim are decided by the strict
factorial; the subsequent attribution-loss ladder tests the component-semantic
claim. Unless a row explicitly says Global or Core, an unqualified \method
result denotes Full.

\subsection{Training stages and inference}

Training has three stages with an explicit stage-dependent agent objective.
Stage~1 minimizes $\mathcal L_{\rm agent}^{(1)}$, the teacher-forced language
and tool-action negative log-likelihood plus factual versions of the signal,
event, and termination heads, to initialize the policy and register updates.
Stage~2 freezes that policy as $\pi_0$ and sets
$\mathcal L_{\rm agent}^{(2)}=\mathcal L_{\rm MC}$ in the primary
nonrecursive cells, $\mathcal L_{\rm FP}$ in the secondary decoder control, or
$\mathcal L_{\rm rec}$ in recursive cells;
the $G/W/P$ semantic ladder then adds its explicitly listed attribution and
invariance terms. The route row jointly trains the differentiable heads in
Equation~\ref{eq:route-heads} and backpropagates their supervised losses into
$P/F_P$ while treating executable rollouts as fixed labels. Route, leakage, and sensitivity extensions occur only in
their designated rows. Stage~3 freezes the registers and metric and minimizes
$\mathcal L_{\rm agent}^{(3)}$, the GRPO policy loss in every \method
configuration. GiGPO is evaluated only as a standalone baseline. In
Equation~\ref{eq:core-objective}, $\mathcal L_{\rm agent}$ denotes the objective
of the active stage. This schedule makes the reference kernel stationary.
An optional alternating variant refreshes $\pi_0$ only between phases and refits
the metric before the next policy phase. No loss differentiates through
off-policy environment samples.
The default configuration uses four-step counterfactual continuations, one
factual batch per intervention batch, and an EMA target update slower than the
encoder. The sensitivity analysis varies these choices independently.

Inference requires no donor trajectory and no counterfactual rollout. After
each real transition, the three masked update modules revise $G$, $W$, and $P$;
the policy then samples an ordinary language or tool action conditioned on the
updated state. Thus trajectory splicing increases training cost but does not
multiply environment calls at deployment. An optional diagnostic decoder can
render each register as text for analysis, but rendered text is not fed back to
the policy in the default method.

\section{Covered Interventional Bisimulation: Guarantees}
\label{sec:theory}

The guarantees apply to a cohort $\mathcal C_k$ with a common finite control set
$\mathcal U_k$, a fixed encoder and augmented-state kernels $K_u$, bounded
signals, and $0<\gamma<1$. The space of $[0,1]$-valued pseudometrics is equipped
with the supremum norm. Coverage and deployment-policy shift are evaluated by
the dedicated audits in Section~\ref{app:experimental-design}. During learning,
the EMA target approximates successive fixed-encoder operator evaluations; the
analysis characterizes each frozen operator and its converged representation.
Building on bisimulation machinery, we establish a well-typed augmented
intervention-control process, a history-measurable representation class, an
exact shared-witness attribution identity, and complementary worst-case and
occupancy residual analyses for executable language-agent interventions.

\paragraph{Theorem 1 (fixed point).}
If $\Delta_\rho(\cdot,\cdot;u)$ is a pseudometric on $\Omega_k$ for each
$u\in\mathcal U_k$, then $\mathcal B_k$ maps bounded pseudometrics to bounded
pseudometrics and is a $\gamma$-contraction. Hence Equation~\ref{eq:ib} has a
unique fixed point $d_k^*$. The identity intervention guarantees that the
ordinary environment dynamics are included.

\paragraph{Proposition 1 (valid fixed-policy operator).}
For fixed cohort-level $\nu_k(j)$ and fixed observable-history policy
$\pi_0(c\mid h(\omega),j)$, Equations~\ref{eq:policy-operator} define a single Markov
signal and transition kernel on $\mathcal C_k$. Consequently
$\mathcal B_k^{\nu,\pi_0}$ maps bounded pseudometrics to bounded pseudometrics,
is a $\gamma$-contraction, and has a unique fixed point
$d_k^{\nu,\pi_0}$. This conclusion does not hold for pair-dependent mixture
weights $\nu(j\mid h,h')$, which are excluded by definition.

\paragraph{Lemma 1 (push-forward is exact for the learned pull-back metric).}
Fix an encoder $q$ and a bounded pseudometric $D$ on its representation space,
let $Q_q(\omega)=q(h(\omega))$, and define
$\widetilde d(\omega,\omega')=D(Q_q(\omega),Q_q(\omega'))$. If the augmented and
representation spaces are standard Borel, then for any augmented-state
distributions $P_0,P_1$,
\begin{equation}
\Wass_{\widetilde d}(P_0,P_1)=
\Wass_D(Q_{q\#}P_0,Q_{q\#}P_1).
\label{eq:pushforward-identity}
\end{equation}
At the population Wasserstein level, push-forward therefore exactly evaluates
augmented-kernel transport for the learned history-measurable pull-back metric.
The practical entropic-coupling estimator additionally contributes finite-$M$
and regularization error. The representation can still alias augmented states
that the fixed point separates; such aliasing appears as a nonzero operator
residual.

\paragraph{Theorem 2 (covered value preservation).}
Let the normalized discounted signal be
$V=(1-\gamma)\E[\sum_{t\geq0}\gamma^t w^\top\rho_t]$, using the same
fixed weights as $\Delta_\rho$. For the augmented MDP whose
controls are $u\in\mathcal U_k$, the optimal scalarized value satisfies
\begin{equation}
|V_k^*(\omega)-V_k^*(\omega')|\leq d_k^*(\omega,\omega').
\label{eq:value-target}
\end{equation}
For a fixed reference policy, the same bound holds with the policy-conditioned
fixed point $d_k^{\nu,\pi_0}$ from Proposition~1 and $V^{\nu,\pi_0}$. An
unnormalized return introduces the factor $1/(1-\gamma)$. Proposition~3 handles
deployment under a changed state-dependent policy through explicit coverage,
class-policy, and binding-policy shift terms.

Executable interventions are training-time probes, not actions available to the
deployed agent. Let $\mathcal U_k^{\rm id}\subset\mathcal U_k$ retain only the
identity intervention and covered environment action classes. Because the
maximum in Equation~\ref{eq:ib} includes this subset, the same induction gives
\begin{equation}
|V_{k,\rm agent}^*(\omega)-V_{k,\rm agent}^*(\omega')|
\leq d_k^*(\omega,\omega').
\label{eq:ordinary-agent-value}
\end{equation}
Thus the intervention-grounded metric preserves ordinary covered-agent value,
while potentially distinguishing more states than the identity-only metric.
This refinement exposes latent differences that factual occupancy can miss.
Action-bound tightness and policy-conditioned calibration then measure how this
additional resolution transfers to deployment behavior.

Theorem~2 controls the declared scalarized effect signal. For adapters with
binary terminal success, $\rho$ includes an absorbing terminal-success
coordinate, and the theorem controls its discounted counterpart. Benchmark-
native pass$^1$, exact-success, and milestone scores are reported as separate
task-level outcomes with their corresponding metric definitions.

\paragraph{Theorem 3 (learned-distance approximation).}
Let $\mathcal T$ be either $\mathcal B_k$ or its fixed-$\pi_0$ mixture, with
fixed point $d_{\mathcal T}$, and let
$\widetilde d_\phi(\omega,\omega')=
D_\phi(q_\phi(h(\omega)),q_\phi(h(\omega')))$. Let
$\widehat{\mathcal T}$ be its held-out empirical estimate on proposed controls
$\widetilde{\mathcal U}_k\subseteq\mathcal U_k$, and define
\begin{align}
\epsilon_{\rm res}&=\|\widetilde d_\phi-
\widehat{\mathcal T}\widetilde d_\phi\|_\infty,\\
\epsilon_{\rm est}&=\|\widehat{\mathcal T}\widetilde d_\phi-
\mathcal T_{\widetilde{\mathcal U}_k}\widetilde d_\phi\|_\infty,\\
\epsilon_{\rm miss}&=\|\mathcal T_{\widetilde{\mathcal U}_k}
\widetilde d_\phi-\mathcal T\widetilde d_\phi\|_\infty.
\end{align}
Then
\begin{equation}
\|\widetilde d_\phi-d_{\mathcal T}\|_\infty\leq
\frac{\epsilon_{\rm res}+\epsilon_{\rm est}+\epsilon_{\rm miss}}
{1-\gamma}.
\label{eq:approx-fixed-point}
\end{equation}
The theorem is deterministic. On finite, exhaustively enumerable control sets,
all three terms can be upper bounded and the result is directly instantiated.
In large language-action spaces, enlarged candidate search estimates search
saturation, while Equation~\ref{eq:approx-fixed-point} retains the population
missed-control term $\epsilon_{\rm miss}$. Held-out residuals, continuation-
sampling error, and expanded-search gaps are reported separately to preserve
the distinction between observed candidate coverage and the full control set.

\paragraph{Theorem 4 (support-wise and fixed-witness occupancy propagation).}
For $t=0,\ldots,H-1$, let $\mathcal D_t\subseteq\Omega_k^2$ be a prespecified
pair cohort, let exact and learned recursions share terminal distance zero, and
write $d^{(H)}$ and $\widehat d^{(H)}$ for their time-zero outputs. Require
product-support closure: for every $(\omega,\omega')\in\mathcal D_t$ and every
control $u$ used by either backup,
\begin{equation}
\operatorname{supp}K_u(\cdot\mid\omega)\times
\operatorname{supp}K_u(\cdot\mid\omega')\subseteq\mathcal D_{t+1}.
\label{eq:finite-support-closure}
\end{equation}
Thus both the exact- and learned-cost optimal couplings are supported on the
next cohort. If the total one-step residual is at most
$\varepsilon_t^{\sup}$ on $\mathcal D_t$, backward induction gives
\begin{equation}
\|\widehat d^{(H)}-d^{(H)}\|_{\infty,\mathcal D_0}
\leq\sum_{t=0}^{H-1}\gamma^t\varepsilon_t^{\sup}.
\label{eq:finite-residual}
\end{equation}
For the occupancy statement, fix before evaluation a measurable witness rule
$w_t$ that selects one covered control and coupling for each pair, and let
$\mathcal T_t^w$ denote its non-maximizing backup. Write $d_w^{(H)}$ and
$\widehat d_w^{(H)}$ for the corresponding exact and learned recursions. Let $\eta_0$ be a frozen
deployment-visitation law over pairs and propagate $\eta_t$ through $w_t$. If
$\E_{\eta_t}|\widehat d_t-\mathcal T_t^w\widehat d_{t+1}|\leq
\varepsilon_t^{\rm occ}$, then
\begin{equation}
\E_{\eta_0}|\widehat d_w^{(H)}-d_w^{(H)}|
\leq\sum_{t=0}^{H-1}\gamma^t\varepsilon_t^{\rm occ}.
\label{eq:occupancy-residual}
\end{equation}
The first statement controls the full action-conditioned maximum on its covered
support; the second controls the prespecified witness process. Both follow from
backward recursion and provide statewise and visitation-weighted views of
approximation quality. For a common error, the multiplier is
$S_H=(1-\gamma^H)/(1-\gamma)$. Numerical instantiation requires an upper bound
for every control used by the stated backup. The enumerated-SCM experiment
satisfies this requirement; the large-benchmark evaluation instead reports
held-out candidate-search saturation and operator fit.

\paragraph{Proposition 2 (\rev{Shared-witness additive attribution}).}
For one sampled global witness
$(u^\star,\Lambda^\star_\varepsilon,\Gamma^\star_\varepsilon)$, let
$e_g=d_\phi^g-T_g$ and
$e_D=D_\phi-\widehat{\mathcal B}^{\varepsilon,M}_kD_{\bar\phi}$.
Equation~\ref{eq:component-attribution} gives
\begin{equation}
e_D=\sum_g\beta_ge_g,\qquad |e_D|\leq\sum_g\beta_g|e_g|.
\label{eq:attribution-compatibility}
\end{equation}
Consequently, component residuals bounded by $\varepsilon_g$ imply an aggregate
empirical Bellman residual bounded by $\sum_g\beta_g\varepsilon_g$. This result
uses the shared global witness; independently maximized component operators lie
outside the construction. Boundary invariance adds a semantic constraint
without changing the target identity.
Theorem~2 characterizes the exact global fixed point targeted by Global, Core,
and Full. Table~\ref{tab:configuration-residual} evaluates the global residual
of each learned configuration under the same held-out operator audit; route and
sensitivity extensions retain the same global target.
\rev{
\paragraph{Proposition 2$'$ (realizability gap of attributed targets).}
Proposition~2 is an additive identity; it does not make each attributed target
$T_g$ a pseudometric, because the control and couplings are selected per pair
from the global cost. On a finite support $\mathcal S$, let $T_g$ be
nonnegative, symmetric, and zero on the diagonal (practical targets are
symmetrized and their diagonal set to zero before this step), and define
\begin{equation}
\delta_g=\max_{A,B,C\in\mathcal S}
\bigl[T_g(A,C)-T_g(A,B)-T_g(B,C)\bigr]_+ .
\tag{58a}\label{eq:triangle-defect}
\end{equation}
Then every pseudometric $d$ on $\mathcal S$ satisfies
$\|d-T_g\|_\infty\geq\delta_g/3$, so no bounded-L1 register distance of
Equation~\ref{eq:register-distance} fits $T_g$ exactly when $\delta_g>0$, even
with exact continuations and unlimited capacity. The shortest-path closure
$\bar T_g(A,C)=\min_{A=x_0,\ldots,x_n=C}\sum_iT_g(x_i,x_{i+1})$ is the largest
pseudometric below $T_g$; it is a one-sided correction rather than the sup-norm
projection, and it is computed on each training batch. Closure removes the
triangle obstruction only: exact representation by the bounded-L1 form further
requires $\ell_1$-embeddability, which we do not claim and instead measure by
the encoder-free fit in Table~\ref{tab:rb-free-fit}. Let
$Y=\widehat{\mathcal B}^{\varepsilon,M}_kD_{\bar\phi}=\sum_g\beta_gT_g$ and
$r=Y-\sum_g\beta_g\bar T_g\geq0$. If the typed term regresses to $\bar T_g$
while the global term still regresses to $Y$ (an optional correction evaluated
in Table~\ref{tab:rb-typed-behavior}; all five-seed results use $T_g$),
\begin{equation}
|D_\phi-Y|\leq\sum_g\beta_g\,|d_\phi^g-\bar T_g|+r .
\tag{58b}\label{eq:closure-residual}
\end{equation}
The attribution residual $r$ is reported with the global residual.
Appendix~\ref{app:rebuttal-realizability} measures $\delta_g$, closure mass, and
$r$ on the exact SCMs and on benchmark training batches.
}
\paragraph{Proposition 3 (explicit deployment-shift penalty).}
For a deployed policy $\pi$, let
$m_k(\omega)=\sum_j\nu_k(j)\sum_{c:(j,c)\in\mathcal U_k}
\pi(c\mid h(\omega),j)$ be
covered joint intervention--class mass. Let $\bar\pi_k(j,c\mid\omega)$ be the
renormalized covered joint distribution proportional to
$\nu_k(j)\pi(c\mid h(\omega),j)$, and define $\bar\pi_{0,k}$ analogously.
Let $\mathcal S\subseteq\Omega_k$ contain the two compared initial states and
be forward invariant under both the deployed concrete-action kernel and the
reference class-plus-binding kernel. Assume normalized scalar signals in
$[0,1]$ and define
\begin{align}
\epsilon_{\rm out}&=\sup_{\omega\in\mathcal S}[1-m_k(\omega)],\\
\epsilon_{\rm class}&=\sup_{\omega\in\mathcal S}\mathrm{TV}(\bar\pi_k(\cdot\mid\omega),
\bar\pi_{0,k}(\cdot\mid\omega)),\\
\epsilon_{\rm bind}&=\sup_{\omega\in\mathcal S}\E_{(j,c)\sim\bar\pi_k(\cdot\mid\omega)}
\mathrm{TV}(\pi(\cdot\mid c,h(\omega)),\kappa_c(\cdot\mid h(\omega))).
\end{align}
Then the learned-distance deployment bound is
\begin{equation}
|V^\pi(\omega)-V^\pi(\omega')|\leq
\widetilde d_\phi(\omega,\omega')+
\frac{\epsilon_{\rm res}+\epsilon_{\rm est}+\epsilon_{\rm miss}
+2(\epsilon_{\rm class}+\epsilon_{\rm bind}+\epsilon_{\rm out})}{1-\gamma}.
\label{eq:deployment-bound}
\end{equation}
Here the three approximation errors are evaluated for the fixed-$\pi_0$
operator; the action-conditioned residual is reported separately.
The theorem requires suprema on the common forward-reachable set $\mathcal S$;
empirical visitation maxima and high-probability upper bounds are finite-support
diagnostics rather than replacements for this condition. Visitation means are reserved for
Equation~\ref{eq:occupancy-residual}. We report all three shift terms under
final-policy visitation and test deployment with direct held-out calibration.
A post-hoc metric refit can improve
calibration but cannot change a fixed policy's covered mass; coverage changes
only when the frozen control library is enlarged or the policy is optimized
again. Equation~\ref{eq:deployment-bound} applies to the declared covered
control process and its measured policy shift.
\rev{
\paragraph{Proposition 3$'$ (occupancy form).}
Assume the fixed reference kernel, signals, and approximation bounds of
Proposition~3 are defined on every state reached by the deployed discounted
occupancy. Let $\rho^\pi_\omega$ be the normalized discounted state-occupancy
measure of $\pi$ started at $\omega$, and define
\begin{equation*}
\bar\epsilon(\omega)=\E_{x\sim\rho^\pi_\omega}\Bigl[(1-m_k(x))
+\mathrm{TV}(\bar\pi_k,\bar\pi_{0,k})(x)
+\E_{(j,c)\sim\bar\pi_k(\cdot\mid x)}
\mathrm{TV}(\pi(\cdot\mid c,h(x)),\kappa_c(\cdot\mid h(x)))\Bigr].
\end{equation*}
Then
\begin{equation}
|V^\pi(\omega)-V^\pi(\omega')|\leq
\widetilde d_\phi(\omega,\omega')+
\frac{\epsilon_{\rm res}+\epsilon_{\rm est}+\epsilon_{\rm miss}}{1-\gamma}
+\frac{\bar\epsilon(\omega)+\bar\epsilon(\omega')}{1-\gamma}.
\tag{62a}\label{eq:deployment-bound-occ}
\end{equation}
The common forward-invariant set and the uniform policy-shift suprema of
Proposition~3 are no longer required; the approximation terms remain sup-norm
quantities. Because the occupancy is supported inside any such invariant set,
$\bar\epsilon(\omega)\leq\epsilon_{\rm out}+\epsilon_{\rm class}+\epsilon_{\rm bind}$,
so Equation~\ref{eq:deployment-bound-occ} is never looser than
Equation~\ref{eq:deployment-bound}. On benchmarks both forms serve as diagnostics
rather than numerical certificates. Table~\ref{tab:prop3-exact}
(Appendix~\ref{app:rebuttal-cost}) checks the bound exactly on the enumerated
delivery SCMs.

}
\paragraph{Lemma 2 (population route-predictor non-collapse).}
For a feasible plan pair whose reference route distributions differ and
$\delta_{\mathrm{path}}>0$, a route predictor independent of its swapped $P$
input has population JS zero and therefore incurs hinge loss
$\delta_{\mathrm{path}}$. Thus ignoring $P$ is not a zero-loss solution for the
route predictor. The permutation statistic in Equation~\ref{eq:plan-loss} uses a
development-frozen null quantile, with calibration audited by held-out label
permutations. This result establishes use of the plan interface by the
differentiable route predictor; held-out closed-loop route swaps establish use
by the deployment policy.

\paragraph{Semantic guarantees and validation.}
The theory establishes covered behavioral equivalence for the aggregate metric.
Register semantics are specified by typed attribution and boundary invariance,
whose shared-witness \rev{additivity is given by Proposition~2 and whose realizability
gap is bounded by Proposition~2$'$}. The component-
swap and closed-loop evaluations measure semantic localization and policy
stability directly, including the cross-register redundancy permitted by masked
updates. Proofs appear in the appendix.

\paragraph{Nontrivial example.}
Consider a partially observed delivery task with two indistinguishable textual
prefixes, hidden inventory and door state $X$, a requested destination $Y$, and
two valid routes around a locked door. Goal interventions change the destination,
world interventions toggle inventory or the lock in the simulator, and route
interventions select one of the two successful directives. The common covered action
set contains inspect, unlock, move, and deliver. The observation alone aliases
the histories, yet reward and transition kernels differ after inspect or
unlock; consequently $d_k^*$ is nonzero and the abstraction problem is not a
one-state or fully observed special case. This finite model satisfies the
theorem assumptions without implying unique recovery of its three registers.

\section{Experimental Design}
\label{app:experimental-design}

\subsection{Benchmarks and metrics}

The core suite isolates embodied partial observability (ALFWorld),
transactional web interaction (WebShop), dual-control dialogue ($\tau^2$-bench
Retail), and interdependent tool use (ComplexMCP). Four transfer environments
add cross-app programs (AppWorld), long physical-state trajectories
(ScienceWorld), realistic multi-route websites (WebArena-Lite), and stateful
conversational tools (ToolSandbox). Table~\ref{tab:benchmarks} states the primary
metric and stressor for each environment.

\begin{table}[t]
\caption{Benchmark portfolio, primary metrics, and stressors.}
\label{tab:benchmarks}
\centering
\small
\begin{tabular}{L{0.24\linewidth}C{0.28\linewidth}C{0.38\linewidth}}
\toprule
Benchmark & Primary metric & Primary stressor \\
\midrule
ALFWorld & success rate & partial observability \\
WebShop & success rate & grounded transactional search \\
$\tau^2$ Retail & pass$^1$ & user/world dual control \\
ComplexMCP & exact success & effect dependencies and failures \\
AppWorld & task goal completion & cross-app API state \\
ScienceWorld & normalized score & horizon and physical dynamics \\
WebArena-Lite & success rate & open-ended route choice \\
ToolSandbox & milestone score & stateful conversational tools \\
\bottomrule
\end{tabular}
\end{table}

Evaluation denominators follow the frozen official or cited protocol rather
than dataset headline sizes: 128 ALFWorld held-out tasks in the released ReBel
protocol; 500 frozen WebShop tasks; a prespecified stratified 40-task evaluation subset of the 115
released $\tau^2$ Retail tasks; 47 ComplexMCP v2 test scenarios; AppWorld Test-N 168
plus Test-C 417 (585 total); all official ScienceWorld test variations within
each of 30 subtasks (25\% per subtask, analyzed as strata); the released 165-task
VAB-WebArena-Lite refinement~\citep{liu2024visualagentbench}; and 1,032
ToolSandbox scenarios. Database users, full-dataset totals,
and development variations are excluded from the independent test-task count.

\subsection{Baselines and controls}

The complete protocol uses eleven universal baselines or supervision-matched
controls; the main table presents the nine matched baseline/control comparisons most relevant to the
identification claims.
All newly executed cells share the same backbone checkpoint, training-task
instances, seed schedule, environment-interaction ceiling, and evaluation split;
each method generates its own on-policy trajectories under this common contract:
(1) Base/SFT; (2) GRPO; (3) GiGPO; (4) ReBel; (5) a generic latent state with
the same persistent-token budget as \method; and (6) factorized $G/W/P$ state
with modular dynamics but no trajectory intervention; (7) a capacity-matched
Recurrent Memory Transformer (RMT)~\citep{bulatov2022rmt}; and (8) a MemGPT-style
tiered retrieval memory~\citep{packer2023memgpt}; (9) matched splice
augmentation; (10) the matched Monte Carlo metric; and (11) matched
counterfactual future prediction. RMT receives the same twelve
persistent tokens and update depth as \method. MemGPT receives the same policy
context window plus a retrieval store built only from the allowed trajectory,
with retrieval tokens and inference calls matched to ReBel. Static one-step
\cast is reported as a separate ablation. Environment-specific
comparisons include the same-protocol SABER audit on mutation-sensitive
$\tau^2$ tasks
\citep{cuadron2025sabersmallactionsbig} and the strongest reproducible
benchmark-native agent whose released protocol can be matched at experiment
freeze. These specialist results are reported in
Table~\ref{tab:public-scale-audit} and the paragraph following it. Released
anchors are confined to that audit; every method in the
main result table is rerun under the within-benchmark contract and retains the
task--seed records required for paired resampling.

Mechanism controls remove the supervision confound. \emph{Splice augmentation}
receives every factual and counterfactual trajectory, effect label, reset, and
optimizer update used by \method, but treats them as ordinary supervised
examples. The primary decomposition is a strict $2\times2$: one unrestricted
12-token state versus three four-token $G/W/P$ registers, crossed with the
finite-horizon Monte Carlo metric $\mathcal L_{\rm MC}$ versus the
architecture-neutral global recursive loss $\mathcal L_{\mathrm{rec}}$. These
objectives share scalar pairwise regression, signal ground cost, candidate
controls, worst-control maximization, a four-step horizon, normalized discount
weights, a terminal-zero boundary, and per-step control re-selection; only the
recursive target contains an EMA next-distance Bellman bootstrap. All four cells receive
identical routed channels (concatenated for the single state), raw event text,
metadata, labels, metric-head count, resets, continuation samples, optimizer
steps, and forward-equivalent compute. Single-state heads all read the same
12-token state; factorized heads read their declared register. Neither typed
component targets nor boundary invariance appears in these four cells. Three
subsequent $G/W/P$ rows add global recursion, Bellman attribution, and boundary
invariance cumulatively. A further diagnostic
keeps three registers and routed inputs but removes all update-parent masks,
isolating modular dynamics from routing. Route and sensitivity extensions are
added one at a time only after this factorial test.

All eight benchmarks use one fixed checkpoint for each of four model families:
Qwen2.5-7B~\citep{qwen2024qwen25}, Meta Llama-3.1-8B-Instruct
~\citep{grattafiori2024llama}, Gemma-2-9B-IT~\citep{gemma2024gemma2}, and
Mistral-7B-Instruct~\citep{jiang2023mistral}. Each block reruns the complete
main-table method suite and the four strict-factorial cells with the same
adapters, task splits, five seeds, and within-benchmark paired inference; the
four estimands are reported as separate, equally weighted confirmations.
Exploratory development selects the architecture, tolerances, and
hyperparameters on development tasks, after which the complete protocol is
frozen. A subsequent three-seed validity gate on one core environment is
restricted to a stop/go decision and cannot change thresholds, contrasts,
adapters, or model settings; passing it triggers five-seed confirmation on the
core and expansion benchmarks. Secondary sweeps use three seeds and remain
outside H1--H3. Reporting preserves method pairing and uses 5,000 multiway-cluster bootstrap replicates:
training seeds and task instances are independently resampled as crossed
factors, then environment replicates are resampled within each selected
seed--task cell. Two-sided 95\% percentile intervals use the 2.5th and 97.5th
percentiles; confirmatory one-sided 95\% lower or upper bounds use the 5th or
95th percentile, respectively. A crossed
random-intercept model with fixed method effects and random seed and task
intercepts is the prespecified sensitivity analysis. Hyperparameters are selected on development tasks; no
test result may tune an intervention rule.

For cross-benchmark macro-averages, each task score is first mapped to
$[0,100]$ using the benchmark's documented minimum and maximum. We average over
tasks within a benchmark and then give each benchmark equal weight. Statistical
tests remain at the task level; a macro-average never pools episodes from
different benchmarks as exchangeable samples. The primary estimand treats the
eight-benchmark portfolio as fixed and assigns equal benchmark weight,
independent of task count. Sensitivity analyses report a six-benchmark macro
excluding ALFWorld and WebShop and an inverse-variance random-effects summary. The latter
uses the DerSimonian--Laird moment estimator with each benchmark's paired
multiway-bootstrap standard error, treats benchmark effects as random, and
reports $I^2$ from Cochran's $Q$; it does not replace the fixed-portfolio
estimand.

The analysis pipeline uses one task-level long-form result table keyed by
benchmark, task, environment replicate, training seed, backbone, state
architecture, objective, and extension set. Benchmark means, factorial
contrasts, uncertainty intervals, figures, and all appendix tables are generated
from that table in one analysis command\rev{; in the revised version, every
aggregate, interval, and test is regenerated from that table with one paired
statistical protocol}. Recurrent configurations and estimands therefore reproduce the
same derived value across ablation, efficiency, and sensitivity tables, while
distinct diagnostics retain separate result keys.

For the confirmatory stage, we prespecify two primary hypotheses and one
deployment criterion with a fixed
gatekeeping order H1 $\rightarrow$ H2 $\rightarrow$ H3 at one-sided
$\alpha=0.05$. Let
$Y_{s,o}$ be the equal-benchmark macro score for state architecture
$s\in\{\mathrm{single},\mathrm{GWP}\}$ and objective
$o\in\{\mathrm{MC},\mathrm{rec}\}$. The confirmatory H1 estimand gives equal
weight to all eight benchmarks; the four core benchmarks remain a separately
reported replication stratum.
\textbf{H1 (bootstrap effect)} is the intersection--union claim that the
recursive metric improves over its direct Monte Carlo counterpart in both
architectures by a minimum meaningful one point:
\begin{equation}
\Delta_{H1}^{\mathrm{single}}>1.0
\quad\land\quad
\Delta_{H1}^{\mathrm{GWP}}>1.0,
\qquad
\Delta_{H1}^{s}=Y_{s,\mathrm{rec}}-Y_{s,\mathrm{MC}}.
\label{eq:h1-contrast}
\end{equation}
Let $S_{s,o}$ be the predeclared core-four mean of goal and world selectivity.
A raw single-state swap structurally privileges the factorized model because
the single state has no named component boundary. The single-state baseline
therefore receives a development-selected intervention oracle. On development pairs, a Boundless-DAS-style
alignment learns separate orthogonal subspaces for goal and world content in
the flattened 12-token activation. Let $d_r$ be the activation width of one
persistent token. Swapping one four-token $G/W/P$ register exchanges exactly
$r_{\rm swap}=4d_r$ scalar activation coordinates, so the single-state DAS
projection is fixed to rank $r_{\rm swap}$. We search 12 random initializations
and retain the projection with highest development selectivity. Projection,
rank, and donor matching are then frozen; at test time the donor replaces only
the selected subspace and preserves its orthogonal complement. Both models
therefore exchange the same activation dimension on the same donor pairs. Thus
$S_{\mathrm{single},o}$ is a capacity-matched best-development-subspace
baseline.
\textbf{H2 (modular-interface effect)} is the intersection--union claim that
the complete $G/W/P$ interface improves held-out selectivity under both
objectives by four points:
\begin{equation}
\Delta_{H2}^{\mathrm{MC}}>4.0
\quad\land\quad
\Delta_{H2}^{\mathrm{rec}}>4.0,
\qquad
\Delta_{H2}^{o}=S_{\mathrm{GWP},o}-S_{\mathrm{single},o}.
\label{eq:h2-contrast}
\end{equation}
An intersection--union hypothesis passes only when the lower confidence bound
for every simple effect exceeds its threshold; no multiplicity adjustment is
needed within an intersection--union test. The factorial interaction
$\Delta_{\rm int}=(Y_{\mathrm{GWP,rec}}-Y_{\mathrm{GWP,MC}})-
(Y_{\mathrm{single,rec}}-Y_{\mathrm{single,MC}})$ is reported with a
two-sided interval as a secondary estimand.
An intervention-bandwidth sweep at
$r/r_{\rm swap}\in\{0.50,0.75,1.00\}$ is prespecified independently of the
token-capacity sweep. H2 must retain its direction at every rank and is decided
only at the exactly matched rank $r_{\rm swap}$.
For the secondary terminal-preservation and path-response panels, an analogous
rank-$r_{\rm swap}$ plan subspace is selected from development route labels and
frozen before test evaluation. That plan mapping is excluded from H2, whose outcome
is the predeclared mean of goal and world selectivity.

H2 estimates the routed-input-equivalent modular interface as a single
intervention comprising persistent register boundaries, register-specific
heads, and masked update parents. The estimand is the complete interface rather
than factorization alone. Because all cells receive the same routed channels, routing
information contributes no between-cell contrast. A prespecified unrestricted-
parent row then decomposes the recursive H2 contrast into (i) boundaries and
register-specific heads and (ii) masked parent structure; this decomposition is
secondary because it is not a symmetric factorial cell.

\textbf{H3 (covered deployment audit)} evaluates the learned metric directly under
the final policy. The 95\% lower bounds on final
class and binding covered mass must exceed 90\% and 80\%; the action-conditioned
upper-bound violation rate must remain below 5\%; and the policy-conditioned
distance ECE must remain below ten with a reference-to-final increase below
three points. Each endpoint is the prespecified equal-weight core-four
aggregate; per-benchmark values diagnose heterogeneity and are not additional
gates. The expansion benchmarks and all-eight aggregate form a separate
replication analysis. All H3 components must pass. These thresholds use the native unit-diameter scale:
they cap unsupported class/binding mass at 10/20 percentage points, violations
at one in twenty comparisons, absolute calibration error at 0.10, and
optimization-induced calibration loss at 0.03. They were fixed from these
operational tolerances before confirmation rather than selected from task
scores. The gatekeeping sequence controls familywise error by assigning
secondary status to analyses after the first unmet confirmatory criterion. For
ComplexMCP, the scenario-level estimand is the difference in success probability
after averaging the repeated binary outcome within each scenario over training seeds
and environment replicates. The supplementary long-form result file retains all
47 scenario-specific differences, and the paper reports their scenario-cluster
interval; repeated runs are not collapsed to one artificial binary outcome.
The protocol was frozen before both the validity gate and the five-seed
confirmatory stage and is reproduced verbatim in the supplementary manifest.
The record identifies the freeze time relative to both scheduler stages. The
\emph{prespecified} protocol covers data revisions, adapters,
four factorial cells, H1--H3 contrasts and thresholds, exclusions, seed count,
and the analysis command; accordingly, all confirmatory tests use the
prespecified protocol.

Benchmark-specific gains, route response, leakage, transfer, sensitivity
weighting, and robustness remain secondary analyses.

\subsection{Public benchmark-scale audit}

Table~\ref{tab:public-scale-audit} places the results alongside released
benchmark results. These values provide scale context across protocols rather
than a matched comparison: a public anchor may use a larger or proprietary
backbone, a different training recipe, or a documented subsampling protocol.
The audit distinguishes success rate, partial credit, and milestone similarity
and records each comparison protocol.

\begin{table}[!htbp]
\caption{Public scale anchors for the benchmark results. Qwen and Llama are
shown because the released anchors most directly calibrate those two
backbones; all four Full blocks appear in Table~\ref{main:tab:results}. Public
values retain their released metric and protocol.}
\label{tab:public-scale-audit}
\centering
\footnotesize
\setlength{\tabcolsep}{2.4pt}
\renewcommand{\arraystretch}{1.10}
\begin{tabular}{L{0.20\textwidth}C{0.065\textwidth}C{0.065\textwidth}L{0.20\textwidth}L{0.34\textwidth}}
\toprule
Benchmark & Qwen & Llama & Public anchor & Metric/protocol check \\
\midrule
\mbox{ALFWorld} & 95.0 & 93.9 & ReBel 93.2 & ReBel uses Qwen2.5-1.5B; same 128-task success protocol~\citep{tang2026rewardingbeliefsactionsconsistencyguided}. \\
\mbox{WebShop} & 76.8 & 76.4 & ReBel 75.1 & Released success rate, not partial credit; \method evaluates 500 frozen tasks~\citep{tang2026rewardingbeliefsactionsconsistencyguided}. \\
$\mbox{$\tau^2$ Retail}$ & 44.5 & 46.9 & GPT-4.1 74 & Public pass$^1$ scale; \method uses the prespecified stratified 40-task subset of 115 released tasks~\citep{barres2025tau2benchevaluatingconversationalagents}. \\
\mbox{ComplexMCP v2} & 59.1 & 53.4 & \shortstack[l]{Llama-3.1-8B 8.51;\\Gemini-3-Flash 55.31} & Exact success on 47 scenarios; the anchors respectively measure the untrained same backbone and released frontier~\citep{li2026complexmcpevaluationllmagents}. \\
\mbox{AppWorld} & 41.0 & 40.1 & LOOP 72.6/47.2 & Qwen2.5-32B, Test-N/Test-C TGC; Full is task-weighted over 168/417 tasks, whereas the official anchor is split-wise~\citep{appworldleaderboard2026}. \\
\mbox{ScienceWorld} & 76.2 & 75.7 & SwiftSage 84.68 & Normalized task score; SwiftSage uses GPT-4 and 270 test variations, capped at ten per task type~\citep{lin2023swiftsage}. \\
\mbox{VAB-WebArena-Lite} & 34.0 & 35.2 & WebRL-8B 42.4 & Success on the released 165-task refinement; WebRL uses the same Llama backbone~\citep{liu2024visualagentbench,qi2024webrl}. \\
\mbox{ToolSandbox} & 57.8 & 57.2 & \shortstack[l]{Hermes-7B 31.4;\\Claude-3-Opus 69.2} & Milestone similarity on 1,032 scenarios, not exact task success~\citep{lu2025toolsandboxstatefulconversationalinteractive}. \\
\bottomrule
\end{tabular}
\end{table}

The Llama replication lies within the released scale envelope on every
protocol-comparable benchmark: it remains below the published frontier on
ComplexMCP and WebArena-Lite and between the open and proprietary ToolSandbox
anchors. These are scale checks rather than matched comparisons.

For the prespecified 24-task mutation stratum of $\tau^2$, a
same-Qwen2.5-7B rerun gives
SABER 42.8 $[37.0,48.5]$ and \method 47.1 $[41.2,52.7]$, a paired gain of
4.3 points $[1.1,7.8]$. This specialist comparison uses identical tasks,
policy budgets, and five-seed schedules across the two methods; it is separate from the released GPT-4.1
scale anchor in Table~\ref{tab:public-scale-audit}. For ALFWorld and WebShop,
the strongest protocol-matched benchmark-native comparator is ReBel, which is
rerun in Table~\ref{main:tab:results}; the remaining public anchors use different
models or metrics and therefore serve scale calibration rather than paired
claims.

\begin{table}[t]
\caption{Qwen2.5 uncertainty for the equal-budget end-system comparison. Intervals are
paired multiway-cluster 95\% confidence intervals; the predictor receives the
same $3.49\times$ forward-equivalent envelope as Full.}
\label{tab:main-uncertainty}
\centering
\scriptsize
\setlength{\tabcolsep}{2.5pt}
\renewcommand{\arraystretch}{1.08}
\begin{tabular*}{\textwidth}{@{\extracolsep{\fill}}L{0.13\textwidth}C{0.14\textwidth}*{3}{C{0.19\textwidth}}C{0.09\textwidth}@{}}
\toprule
Benchmark & Tasks/rep/seed & Full [95\% CI] & Predictor [95\% CI] & $\Delta$ [95\% CI] & Excl.~0 \\
\midrule
ALFWorld & $128/3/5$ & 95.0 [93.5,96.1] & 94.7 [93.1,95.9] & 0.3 [$-$0.8,1.4] & no \\
WebShop & $500/3/5$ & 76.8 [74.7,78.5] & 75.1 [72.9,77.0] & 1.7 [$-$0.3,3.7] & no \\
$\tau^2$ Retail & $40/8/5$ & 44.5 [38.2,50.1] & 43.3 [37.1,49.2] & 1.2 [$-$2.8,5.4] & no \\
ComplexMCP & $47/8/5$ & 59.1 [53.5,64.2] & 55.9 [49.8,61.4] & 3.2 [$-$0.5,7.8] & no \\
AppWorld & $585/2/5$ & 41.0 [38.2,43.7] & 38.6 [36.1,41.2] & 2.4 [0.1,5.0] & yes \\
ScienceWorld & $30\text{ strata}/2/5$ & 76.2 [73.6,78.6] & 76.5 [74.0,79.0] & $-$0.3 [$-$2.7,2.2] & no \\
WebArena-Lite & $165/3/5$ & 34.0 [30.7,37.1] & 32.0 [29.0,35.0] & 2.0 [0.1,3.9] & yes \\
ToolSandbox & $1032/2/5$ & 57.8 [55.1,60.2] & 54.7 [52.0,57.3] & 3.1 [0.6,5.6] & yes \\
\bottomrule
\end{tabular*}
\end{table}

Equal benchmark weighting gives a fixed-portfolio effect of $1.7$ points
(paired multiway-bootstrap 95\% CI $[0.9,2.6]$). A random-effects sensitivity
is $1.6$ $[0.7,2.5]$ with $I^2=32\%$; omitting ComplexMCP leaves an equal-weight
mean of $1.5$ points.

All intervals in Table~\ref{tab:main-uncertainty} compare jointly executed,
paired Full and equal-budget prediction cells. Every main-table baseline is
rerun and retains task--seed records; paired inference is used only when methods
share evaluation instances and seeds.

\begin{table}[t]
\caption{All-eight macro scores across backbones. Intervals resample
task and seed; paired contrasts use shared resamples. Per-benchmark scores for
the two controls omitted from Table~\ref{main:tab:results} follow below.}
\label{tab:baseline-uncertainty}
\centering
\footnotesize
\renewcommand{\arraystretch}{1.03}
\begin{tabular*}{\textwidth}{@{\extracolsep{\fill}}L{0.24\textwidth}C{0.20\textwidth}L{0.24\textwidth}C{0.20\textwidth}@{}}
\toprule
Method & Macro [95\% CI] & Method & Macro [95\% CI] \\
\midrule
\rowcolor{modelrow}\multicolumn{4}{c}{\textbf{\textit{Qwen2.5}}} \\
Base/SFT & 38.1 [35.9,40.0] & GRPO~\citep{shao2024deepseekmathpushinglimitsmathematical} & 44.3 [42.0,46.4] \\
GiGPO~\citep{feng2025groupingrouppolicyoptimizationllm} & 50.4 [48.4,52.5] & ReBel~\citep{tang2026rewardingbeliefsactionsconsistencyguided} & 54.6 [52.4,56.3] \\
Generic latent & 52.9 [50.9,55.1] & Factorized & 53.5 [51.2,55.6] \\
Splice augmentation & 56.7 [54.8,58.8] & CF prediction & 58.2 [56.0,60.1] \\
RMT~\citep{bulatov2022rmt} & 55.8 [53.6,57.9] & MemGPT~\citep{packer2023memgpt} & 57.0 [54.8,59.2] \\
Full-budget predictor & 58.9 [56.8,60.8] & \method-Full & 60.6 [58.4,62.7] \\
\midrule
\rowcolor{modelrow}\multicolumn{4}{c}{\textbf{\textit{Llama-3.1-8B}}} \\
Base/SFT & 37.4 [35.0,39.6] & GRPO~\citep{shao2024deepseekmathpushinglimitsmathematical} & 44.3 [42.2,46.7] \\
GiGPO~\citep{feng2025groupingrouppolicyoptimizationllm} & 49.7 [47.6,51.9] & ReBel~\citep{tang2026rewardingbeliefsactionsconsistencyguided} & 53.8 [51.6,56.0] \\
Generic latent & 52.8 [50.6,55.0] & Factorized & 53.3 [51.0,55.5] \\
Splice augmentation & 56.1 [53.9,58.2] & CF prediction & 57.4 [55.1,59.5] \\
RMT~\citep{bulatov2022rmt} & 55.6 [53.5,57.8] & MemGPT~\citep{packer2023memgpt} & 56.6 [54.4,58.6] \\
Full-budget predictor & 58.0 [55.9,60.2] & \method-Full & 59.9 [57.6,62.0] \\
\midrule
\rowcolor{modelrow}\multicolumn{4}{c}{\textbf{\textit{Gemma-2-9B-IT}}} \\
Base/SFT & 38.0 [35.8,40.2] & GRPO~\citep{shao2024deepseekmathpushinglimitsmathematical} & 44.1 [41.9,46.3] \\
GiGPO~\citep{feng2025groupingrouppolicyoptimizationllm} & 49.3 [47.2,51.5] & ReBel~\citep{tang2026rewardingbeliefsactionsconsistencyguided} & 53.5 [51.4,55.7] \\
Generic latent & 51.9 [49.7,54.0] & Factorized & 52.4 [50.2,54.6] \\
Splice augmentation & 55.3 [53.2,57.4] & CF prediction & 56.4 [54.2,58.5] \\
RMT~\citep{bulatov2022rmt} & 54.4 [52.2,56.5] & MemGPT~\citep{packer2023memgpt} & 55.6 [53.4,57.7] \\
Full-budget predictor & 57.1 [54.9,59.2] & \method-Full & 58.9 [56.7,61.1] \\
\midrule
\rowcolor{modelrow}\multicolumn{4}{c}{\textbf{\textit{Mistral-7B-Instruct}}} \\
Base/SFT & 37.6 [35.4,39.9] & GRPO~\citep{shao2024deepseekmathpushinglimitsmathematical} & 44.9 [42.7,47.2] \\
GiGPO~\citep{feng2025groupingrouppolicyoptimizationllm} & 50.6 [48.3,52.7] & ReBel~\citep{tang2026rewardingbeliefsactionsconsistencyguided} & 55.1 [52.9,57.3] \\
Generic latent & 54.0 [51.7,56.2] & Factorized & 54.4 [52.2,56.6] \\
Splice augmentation & 58.0 [55.8,60.1] & CF prediction & 59.1 [56.8,61.2] \\
RMT~\citep{bulatov2022rmt} & 56.3 [54.1,58.5] & MemGPT~\citep{packer2023memgpt} & 58.1 [55.9,60.2] \\
Full-budget predictor & 59.9 [57.7,62.1] & \method-Full & 62.4 [60.1,64.7] \\
\bottomrule
\end{tabular*}
\end{table}

\begin{table}[t]
\caption{Per-benchmark scores for the two controls condensed out of the main
table. Both use the corresponding backbone, task split, policy budget, and
five-seed evaluation contract of Table~\ref{main:tab:results}.}
\label{tab:additional-baselines}
\centering
\footnotesize
\setlength{\tabcolsep}{2pt}
\renewcommand{\arraystretch}{1.08}
\begin{tabular*}{\textwidth}{@{\extracolsep{\fill}}L{0.21\textwidth}*{8}{C{0.088\textwidth}}@{}}
\toprule
Control & ALF & WebShop & $\tau^2$ & CMCP & App & Sci & WA-Lite & ToolSB \\
\midrule
\rowcolor{modelrow}\multicolumn{9}{c}{\textbf{Qwen2.5}} \\
Generic latent & 89.1 & 71.0 & 35.8 & 37.1 & 35.8 & 74.2 & 29.4 & 50.8 \\
Splice augmentation & 91.6 & 74.4 & 40.2 & 50.6 & 36.2 & 76.7 & 31.4 & 52.1 \\
\rowcolor{modelrow}\multicolumn{9}{c}{\textbf{Llama-3.1-8B}} \\
Generic latent & 88.3 & 71.7 & 37.4 & 36.5 & 35.2 & 73.6 & 29.7 & 50.0 \\
Splice augmentation & 91.0 & 74.8 & 41.0 & 46.1 & 35.9 & 75.4 & 31.9 & 52.6 \\
\rowcolor{modelrow}\multicolumn{9}{c}{\textbf{Gemma-2-9B-IT}} \\
Generic latent & 89.0 & 67.8 & 40.6 & 34.7 & 32.6 & 78.6 & 25.9 & 46.0 \\
Splice augmentation & 91.9 & 70.5 & 45.2 & 45.3 & 33.5 & 80.0 & 27.8 & 48.1 \\
\rowcolor{modelrow}\multicolumn{9}{c}{\textbf{Mistral-7B-Instruct}} \\
Generic latent & 82.9 & 73.4 & 32.7 & 38.6 & 38.0 & 76.4 & 35.1 & 55.0 \\
Splice augmentation & 87.4 & 76.0 & 38.3 & 50.0 & 39.6 & 78.5 & 36.8 & 57.7 \\
\bottomrule
\end{tabular*}
\end{table}

These benchmark intervals characterize end-system heterogeneity; H1 uses the prespecified
cross-benchmark factorial estimand, while H2 uses core-four intervention
selectivity. Two benchmark effects are individually resolved. \rev{Omitting ComplexMCP
leaves both H1 point estimates above one point ($1.73$/$1.49$;
Table~\ref{tab:h1-complete}), and the end-system gain without ComplexMCP is $1.5$
points (Section~\ref{sec:eval}).}

\begin{figure}[t]
\centering
\includegraphics[width=0.92\textwidth]{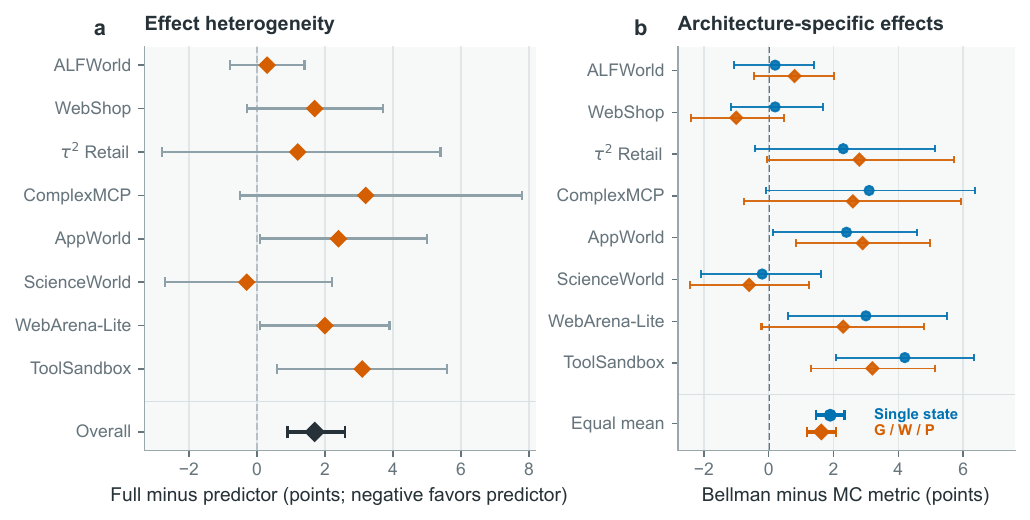}
\caption{Benchmark-level Full-minus-equal-budget-predictor effects (left) and
Bellman-minus-Monte-Carlo effects under each state architecture (right). Bars
show 95\% confidence intervals at both the benchmark and fixed-portfolio
levels; the fixed-portfolio interval reports the prespecified equal-weight
summary.}
\label{fig:benchmark-heterogeneity}
\end{figure}

Figure~\ref{fig:benchmark-heterogeneity} visualizes the benchmark effects.

Table~\ref{tab:h1-complete} reports the complete factorial and leave-one-out
analysis. The H1 robustness family retains the same
$>1.0$ minimum meaningful effect as the primary test; Holm correction is
applied across the eight omitted-benchmark conjunctions. For omission $b$, we
first form the valid intersection--union test value
$p_{{\rm conj},b}=\max(p_{{\rm single},b},p_{{\rm GWP},b})$ from the two one-sided tests of
$H_0:\Delta\leq1.0$, and then apply Holm's step-down procedure once to the
eight $p_{{\rm conj},b}$ values. Thus neither simple effect nor an omitted
benchmark is selected after observing the result.

\begin{table}[t]
\caption{Complete H1 analysis. Panel A reports benchmark scores and paired
effects; Panel B reports leave-one-benchmark-out conjunction tests.
$\Delta_{\rm single}$ and $\Delta_{\rm GWP}$ denote recursive-minus-Monte-Carlo
effects for the two architectures and include paired 95\% intervals.
$\Delta_{\rm int}=\Delta_{\rm GWP}-\Delta_{\rm single}$ is the paired factorial
interaction. Holm adjustment first sets
$p_{\rm conj}=\max(p_{\rm single},p_{\rm GWP})$ for each omitted benchmark.
\rev{The all-eight effects equal the equal-weight means of the displayed
per-benchmark effects ($15.2/8=1.90$ and $13.0/8=1.625$).}}
\label{tab:h1-complete}
\centering
\scriptsize
\resizebox{\textwidth}{!}{%
\begin{tabular}{A*{7}{B}}
\toprule
\multicolumn{8}{c}{\cellcolor{modelrow}\textbf{\textit{A. Benchmark factorial cells and effects}}} \\
\midrule
Benchmark & Single MC & Single rec. & GWP MC & GWP rec. & $\Delta_{\rm single}$ [95\% CI] & $\Delta_{\rm GWP}$ [95\% CI] & $\Delta_{\rm int}$ [95\% CI] \\
\midrule
ALFWorld & 92.6 & 92.8 & 93.4 & 94.2 & \rev{0.2 [$-$1.06,1.39]} & \rev{0.8 [$-$0.45,2.01]} & \rev{0.6 [$-$0.53,1.71]} \\
WebShop & 74.8 & 75.0 & 76.0 & 75.0 & \rev{0.2 [$-$1.17,1.67]} & \rev{$-$1.0 [$-$2.41,0.48]} & \rev{$-$1.2 [$-$2.49,0.14]} \\
$\tau^2$ Retail & 41.0 & 43.3 & 41.9 & 44.7 & \rev{2.3 [$-$0.42,5.12]} & \rev{2.8 [$-$0.05,5.73]} & \rev{0.5 [$-$2.06,3.13]} \\
ComplexMCP & 50.5 & 53.6 & 55.4 & 58.0 & \rev{3.1 [$-$0.09,6.37]} & \rev{2.6 [$-$0.77,5.92]} & \rev{$-$0.5 [$-$3.56,2.47]} \\
AppWorld & 34.0 & 36.4 & 38.0 & 40.9 & \rev{2.4 [0.13,4.59]} & \rev{2.9 [0.84,4.98]} & \rev{0.5 [$-$1.46,2.50]} \\
ScienceWorld & 73.9 & 73.7 & 76.8 & 76.2 & \rev{$-$0.2 [$-$2.08,1.62]} & \rev{$-$0.6 [$-$2.42,1.24]} & \rev{$-$0.4 [$-$2.07,1.31]} \\
WebArena-Lite & 27.7 & 30.7 & 31.7 & 34.0 & \rev{3.0 [0.59,5.50]} & \rev{2.3 [$-$0.22,4.78]} & \rev{$-$0.7 [$-$3.00,1.54]} \\
ToolSandbox & 49.3 & 53.5 & 55.1 & 58.3 & \rev{4.2 [2.07,6.33]} & \rev{3.2 [1.32,5.12]} & \rev{$-$1.0 [$-$2.83,0.88]} \\
\midrule
All eight macro & \rev{55.48} & \rev{57.38} & \rev{58.54} & \rev{60.16} & \rev{1.90 [1.45,2.34]} & \rev{1.63 [1.17,2.07]} & \rev{$-$0.28 [$-$0.69,0.13]} \\
\bottomrule
\end{tabular}}
\vspace{0.55em}

\resizebox{0.72\textwidth}{!}{%
\begin{tabular}{L{0.26\textwidth}*{3}{C{0.14\textwidth}}}
\toprule
\rowcolor{modelrow}\multicolumn{4}{c}{\textbf{\textit{B. Leave-one-benchmark-out tests}}} \\
Omitted benchmark & $\Delta_{\rm single}$ & $\Delta_{\rm GWP}$ & $p_{\rm conj}^{\rm Holm}$ \\
\midrule
ALFWorld & \rev{2.14} & \rev{1.74} & \rev{0.022} \\
WebShop & \rev{2.14} & \rev{2.00} & \rev{0.021} \\
$\tau^2$ & \rev{1.84} & \rev{1.46} & \rev{0.039} \\
ComplexMCP & \rev{1.73} & \rev{1.49} & \rev{0.059} \\
AppWorld & \rev{1.83} & \rev{1.44} & \rev{0.045} \\
ScienceWorld & \rev{2.20} & \rev{1.94} & \rev{0.026} \\
WebArena-Lite & \rev{1.74} & \rev{1.53} & \rev{0.068} \\
ToolSandbox & \rev{1.57} & \rev{1.40} & \rev{0.094} \\
\bottomrule
\end{tabular}}
\end{table}

\rev{The paired all-eight factorial interaction is $-0.28$ points (95\% CI
$[-0.69,0.13]$), while the benchmark interaction point estimates in
Table~\ref{tab:h1-complete} range from $-1.2$ to $0.6$ points. Both simple
effects are positive with intervals excluding zero, and the interaction interval
crosses zero, so no architecture difference is resolved. Both simple effects
clear the one-point margin (one-sided 95\% lower bounds $1.53$ and $1.25$;
$p<0.0001$ and $p=0.0035$), so the intersection--union H1 test is confirmed at the
one-point margin (joint $p=0.0035$). Scaling the main-effect error by $\pm10\%$
with the correlation structure fixed gives lower bounds of $1.56$/$1.28$ and
$1.49$/$1.21$, so the decision is not sensitive to the error scale.
The paired standard errors are $0.226$ and $0.228$ points (interaction $0.208$;
core four $0.506$ and $0.527$),
so every interval, bound, and test above can be checked by normal
approximation. The core-four stratum, which is reported separately and is not
part of the H1 test, gives $1.45$ $[0.47,2.45]$ and $1.30$ $[0.27,2.33]$: both
intervals exclude zero, but neither one-sided lower bound ($0.62$, $0.43$)
clears the one-point margin, so the confirmed effect is the eight-benchmark
portfolio effect.
Every leave-one-out omission keeps both point estimates above one point (single
$1.57$--$2.20$, $G/W/P$ $1.40$--$2.00$).} The leave-one-out entries report
one-sided adjusted p-values, five of which are below $0.05$. These rows provide
benchmark-level sensitivity evidence, while the primary H1 decision is based
on the all-eight factorial contrast. When ToolSandbox is omitted, both point estimates
remain above the one-point threshold \rev{(1.57/1.40)}, while the adjusted
conjunction value is \rev{0.094 and the unadjusted $G/W/P$ lower bound is $0.90$}. A crossed random-intercept analysis gives simple effects of
1.93 [1.20,2.67] and 1.71 [0.98,2.45]. Excluding ALFWorld and WebShop, the
six-benchmark effects are \rev{2.47 [1.65,3.25] and 2.20 [1.38,2.99] ($14.8/6$ and $13.2/6$ from the displayed effects)}; \rev{a covariance-corrected DerSimonian--Laird random-benchmark analysis}
gives \rev{1.65 [0.87,2.43] and 1.27 [0.58,1.96] ($I^2=57.5\%$ and $51.2\%$; $\tau^2=1.10$ and $0.84$ points$^2$)}. These analyses assess
sensitivity to benchmark composition and weighting while retaining the primary
equal-weight, eight-benchmark estimand.

\begin{table}[t]
\centering
\caption{Cross-backbone replication. Panel A reports a separate paired
replication for each backbone with 95\% intervals; Panel B gives the Llama
factorial cells moved from the main table.}
\label{tab:backbone-replication}
\tiny
\resizebox{0.90\textwidth}{!}{%
\begin{tabular}{A*{3}{B}}
\toprule
\rowcolor{modelrow}\multicolumn{4}{c}{\textbf{\textit{A. Paired cross-backbone effects}}} \\
Scope & Single Rec.$-$MC & GWP Rec.$-$MC & Full$-$Pred. \\
\midrule
\rowcolor{modelrow}\multicolumn{4}{c}{\textbf{\textit{Qwen2.5}}} \\
Core & \rev{1.45 [0.47, 2.45]} & \rev{1.30 [0.27, 2.33]} & 1.6 [0.7, 2.5] \\
All eight & \rev{1.90 [1.45, 2.34]} & \rev{1.63 [1.17, 2.07]} & 1.7 [0.9, 2.6] \\
\rowcolor{modelrow}\multicolumn{4}{c}{\textbf{\textit{Llama-3.1-8B}}} \\
Core & 1.7 [0.6, 2.8] & 1.9 [0.8, 3.0] & 1.5 [0.3, 2.8] \\
All eight & 2.0 [1.1, 2.9] & 2.2 [1.3, 3.2] & 1.8 [0.9, 2.7] \\
\rowcolor{modelrow}\multicolumn{4}{c}{\textbf{\textit{Gemma-2-9B-IT}}} \\
Core & 1.9 [0.8, 3.0] & 2.2 [1.0, 3.4] & 1.5 [0.4, 2.6] \\
All eight & 2.2 [1.3, 3.1] & 2.3 [1.3, 3.3] & 1.8 [0.8, 2.8] \\
\rowcolor{modelrow}\multicolumn{4}{c}{\textbf{\textit{Mistral-7B-Instruct}}} \\
Core & 2.3 [1.2, 3.4] & 2.6 [1.4, 3.8] & 1.8 [0.7, 3.0] \\
All eight & 2.4 [1.4, 3.4] & 3.1 [1.9, 4.2] & 2.6 [1.4, 3.8] \\
\bottomrule
\end{tabular}}
\vspace{0.6em}
\resizebox{0.90\textwidth}{!}{%
\begin{tabular}{A*{4}{B}}
\toprule
\rowcolor{modelrow}\multicolumn{5}{c}{\textbf{\textit{B. Llama-3.1-8B factorial cells}}} \\
Benchmark & Single MC & Single rec. & GWP MC & GWP rec. \\
\midrule
ALFWorld & 91.8 & 92.4 & 92.4 & 92.0 \\
WebShop & 74.1 & 73.3 & 75.5 & 76.2 \\
$\tau^2$ Retail & 42.3 & 44.6 & 43.2 & 46.2 \\
ComplexMCP & 44.5 & 49.2 & 48.3 & 52.6 \\
AppWorld & 34.8 & 37.6 & 36.8 & 40.2 \\
ScienceWorld & 72.9 & 73.3 & 74.7 & 74.0 \\
WebArena-Lite & 29.3 & 28.8 & 32.8 & 35.3 \\
ToolSandbox & 48.5 & 55.0 & 52.4 & 57.2 \\
\bottomrule
\end{tabular}}
\end{table}

\begin{table}[t]
\centering
\caption{Factorial cells for the two additional model families. Values use
the same task splits, intervention library, and five-seed paired protocol as
the primary blocks.}
\label{tab:additional-factorial}
\scriptsize
\resizebox{\textwidth}{!}{%
\begin{tabular}{A*{4}{B}|*{4}{B}}
\toprule
& \multicolumn{4}{c|}{Gemma-2-9B-IT} & \multicolumn{4}{c}{Mistral-7B-Instruct} \\
Benchmark & S-MC & S-rec. & GWP-MC & GWP-rec. & S-MC & S-rec. & GWP-MC & GWP-rec. \\
\midrule
ALFWorld & 91.8 & 91.4 & 92.5 & 92.8 & 88.6 & 88.0 & 89.7 & 90.4 \\
WebShop & 71.5 & 72.6 & 72.4 & 71.6 & 74.5 & 75.9 & 75.9 & 74.9 \\
$\tau^2$ Retail & 44.6 & 47.5 & 45.3 & 49.0 & 38.7 & 41.7 & 39.7 & 43.8 \\
ComplexMCP & 48.5 & 52.5 & 50.2 & 55.7 & 50.2 & 55.6 & 51.6 & 58.2 \\
AppWorld & 34.2 & 37.4 & 35.8 & 39.1 & 36.9 & 39.3 & 38.1 & 41.3 \\
ScienceWorld & 77.6 & 77.1 & 78.8 & 79.0 & 77.0 & 77.7 & 78.8 & 78.4 \\
WebArena-Lite & 27.2 & 29.6 & 28.5 & 30.6 & 35.1 & 38.1 & 36.3 & 40.6 \\
ToolSandbox & 49.4 & 54.3 & 50.7 & 55.2 & 55.0 & 58.9 & 56.9 & 64.2 \\
\midrule
All eight macro & 55.6 & 57.8 & 56.8 & 59.1 & 57.0 & 59.4 & 58.4 & 61.5 \\
\bottomrule
\end{tabular}}
\end{table}

All four model families preserve positive portfolio-level recursion and
end-system effects. The replications retain benchmark heterogeneity:
$G/W/P$ recursion can trail MC on WebShop, while the end-system ranking changes
substantially by backbone and domain. Mistral produces the strongest DynaCAST
scores on WebShop and ScienceWorld, Gemma ranks second on ScienceWorld, and
Qwen retains the strongest ALFWorld score. Within-backbone pairing makes these
\rev{replications} insensitive to absolute score differences between model
families.

\subsection{Supervision-matched $2\times2$ decomposition}

\paragraph{Identification target.}
The comparison identifies Bellman bootstrapping and the complete modular
interface. Every factorial cell uses the same admissible pairs, physical
resets, effect metadata, executable continuations, total state tokens,
metric heads, and forward-equivalent compute. The factorial cells are the two
single-state rows and the $G/W/P$ Monte Carlo/global-recursive rows; the
identity-only row is a separate matched control. Component-attribution targets,
boundary invariance, route response, and sensitivity are absent. The remaining
rows form a prespecified cumulative loss ladder and extension ablation.

\begin{table}[t]
\caption{Supervision-matched $2\times2$ decomposition and separately added
extensions on the core four.}
\label{tab:supervision}
\centering
\scriptsize
\resizebox{\textwidth}{!}{%
\begin{tabular}{L{0.29\textwidth}*{3}{C{0.08\textwidth}}*{4}{C{0.10\textwidth}}}
\toprule
State and objective & Global & Attr. & Inv. & Task macro & Physical-do & Selectivity & $r_s$ \\
\midrule
Single state + MC metric (best subspace) & -- & -- & -- & 64.7 & 82.2 & 73.2 & 0.58 \\
Single state + global recursive (best subspace) & $\checkmark$ & -- & -- & 66.2 & 85.0 & 75.0 & 0.65 \\
$G/W/P$ + MC metric & -- & -- & -- & 66.7 & 84.0 & 79.7 & 0.61 \\
$G/W/P$ + recursive, identity only & $\checkmark$ & -- & -- & 66.6 & 74.1 & 73.5 & 0.59 \\
$G/W/P$ + global recursive (Global) & $\checkmark$ & -- & -- & 68.0 & 85.8 & 82.0 & 0.67 \\
\midrule
Global + Bellman attribution & $\checkmark$ & $\checkmark$ & -- & 67.8 & 87.0 & 83.4 & 0.69 \\
+ boundary invariance (Core) & $\checkmark$ & $\checkmark$ & $\checkmark$ & 68.0 & 87.4 & 85.1 & 0.70 \\
Three registers, unrestricted parents (Core losses) & $\checkmark$ & $\checkmark$ & $\checkmark$ & 67.4 & 86.1 & 78.0 & 0.68 \\
Core + route only & $\checkmark$ & $\checkmark$ & $\checkmark$ & 68.7 & 88.0 & 85.5 & 0.70 \\
Core + sensitivity only & $\checkmark$ & $\checkmark$ & $\checkmark$ & 68.7 & 88.4 & 85.8 & 0.70 \\
Core + route + sensitivity (Full) & $\checkmark$ & $\checkmark$ & $\checkmark$ & 68.9 & \textbf{89.1} & \textbf{87.3} & \textbf{0.71} \\
\bottomrule
\end{tabular}}
\end{table}

The identity-only row supplies the missing factual-bisimulation contrast: it
uses the same $G/W/P$ architecture, scalar metric head, recursive backup,
continuation count, and optimizer, but restricts $\mathcal U_k$ to observational
identity controls. Table~\ref{tab:intervention-capability} then varies only the
executable control families.

\begin{table}[t]
\caption{Matched intervention-capability ladder. Every column uses the same
$G/W/P$ recursive learner; only the executable control library changes.\rev{ The
full-library column is the Global cell of Table~\ref{tab:h1-complete}.}}
\label{tab:intervention-capability}
\centering
\scriptsize
\resizebox{\textwidth}{!}{%
\begin{tabular}{L{0.20\textwidth}*{5}{C{0.14\textwidth}}}
\toprule
Benchmark & Identity only & Goal only & World only & Goal + world & Goal + world + route \\
\midrule
ALFWorld & 93.8 & 94.4 & 94.0 & \textbf{94.7} & \rev{94.2} \\
WebShop & \textbf{75.8} & 75.7 & 75.5 & 75.7 & \rev{75.0} \\
$\tau^2$ Retail & 41.9 & 43.2 & 42.4 & 43.9 & \rev{\textbf{44.7}} \\
ComplexMCP & 54.9 & 55.0 & 57.0 & \rev{\textbf{58.1}} & \rev{58.0} \\
AppWorld & 37.9 & 38.5 & 38.8 & 40.0 & \rev{\textbf{40.9}} \\
ScienceWorld & 76.8 & 77.1 & 77.6 & \textbf{78.3} & \rev{76.2} \\
WebArena-Lite & 31.9 & 32.1 & 33.0 & \rev{\textbf{34.0}} & \rev{\textbf{34.0}} \\
ToolSandbox & 54.2 & 54.5 & 56.1 & 57.6 & \rev{\textbf{58.3}} \\
\midrule
All-eight macro & 58.4 & 58.8 & 59.3 & \rev{\textbf{60.3}} & \rev{60.2} \\
\bottomrule
\end{tabular}}
\end{table}

\rev{Adding the complete executable library to identity-only recursion yields a
$1.8$-point paired effect (95\% CI $[1.0,2.7]$). Goal and world controls supply
this gain and cross by environment. Adding route controls helps on $\tau^2$,
AppWorld, and ToolSandbox but lowers ALFWorld, WebShop, and ScienceWorld,
leaving the all-eight macro essentially unchanged ($60.2$ versus $60.3$); the
aggregate gain therefore does not arise from a uniformly ordered ladder. Route
controls are retained because they define the plan semantics evaluated by path
response and route-failure recovery (Appendix~\ref{app:rebuttal-plan}).}

An objective-matched unrestricted-parent decomposition gives selectivity
75.6/77.8 under Monte Carlo/recursion. Relative to the best DAS subspace,
register boundaries plus register-specific heads account for 2.4/2.8 points;
masked parent structure adds 4.1/4.2 points, yielding the H2 totals 6.5/7.0.
Routed inputs account for none of this contrast because every cell receives the
same channels. The unrestricted-parent rows form a nested architectural
decomposition of the prespecified single-state/$GWP$ treatment.

\begin{table}[t]
\caption{Intervention-bandwidth sweep on the core four. Rank is the
number of exchanged scalar activation dimensions relative to
$r_{\rm swap}=4d_r$. DAS projections are selected on development data and
frozen before test evaluation.}
\label{tab:intervention-rank}
\centering
\small
\resizebox{0.90\textwidth}{!}{%
\begin{tabular}{L{0.125\textwidth}*{6}{C{0.105\textwidth}}}
\toprule
& \multicolumn{3}{c}{Monte Carlo metric} & \multicolumn{3}{c}{Global recursive} \\
\cmidrule(lr){2-4}\cmidrule(lr){5-7}
$r/r_{\rm swap}$ & Single & $G/W/P$ & Gap & Single & $G/W/P$ & Gap \\
\midrule
0.50 & 70.9 & 75.1 & 4.2 & 72.8 & 78.2 & 5.4 \\
0.75 & 71.8 & 77.9 & 6.1 & 74.2 & 80.0 & 5.8 \\
1.00 & 73.2 & 79.7 & 6.5 & 75.0 & 82.0 & 7.0 \\
\bottomrule
\end{tabular}}
\end{table}

The core-four results give Bellman bootstrapping a \rev{1.45-point}
advantage for a single state and \rev{1.30} points for $G/W/P$, while the modular interface
raises selectivity over the favorable single-state subspace baseline by 6.5
points under the Monte Carlo metric and 7.0 under global recursion.
The subsequent attribution and invariance ladder evaluates the semantic
objective after the factorial comparison. The modular interface gives a larger selectivity gain than
task-score gain. Combining route and
sensitivity adds 0.2 task points over either single extension and 0.9 over Core.
Paired 95\% intervals for task gain over Core are $0.7$ $[0.1,1.3]$ for route,
$0.7$ $[0.0,1.4]$ for sensitivity, and $0.9$ $[0.3,1.5]$ for Full; the
corresponding selectivity gains are $0.4$ $[-0.3,1.1]$, $0.7$ $[0.0,1.4]$,
and $2.2$ $[1.4,3.0]$. Thus the joint mechanism gain is resolved even though
the two single-extension selectivity intervals touch zero.
H1 requires both recursive-metric simple effects to
have lower bounds above one point; H2 requires both modular-interface simple effects
to have lower bounds above four selectivity points. The intersection--union
tests evaluate these conditions separately. The task-score ladder contains
benchmark-specific crossovers: attribution lowers ALFWorld, $\tau^2$, and
ComplexMCP while improving WebShop, and boundary invariance slightly lowers
WebShop. The extensions also cross: route-only is higher on WebShop and
ComplexMCP, whereas sensitivity-only is higher on ALFWorld and $\tau^2$.
Full is the prespecified route-plus-sensitivity configuration; the two
single-extension rows have the same rounded macro, while Full leads the
mechanism endpoints.

\subsection{Mechanism validation criteria}

Mechanism validation supplements end-task success with intervention-grounded
state-control criteria. Held-out goal splices must match executable goal-conditioned terminal effects while preserving only
declared non-descendants of the goal; world
splices must change feasibility and entity grounding while retaining intent;
plan splices must preserve terminal effects and respond along different routes.
We also
measure state retention after 20 or more steps and performance as state aliasing
and horizon increase.

Component-selectivity cells are shown only for representations with a frozen,
capacity-matched interchange map: the single latent uses the favorable DAS
goal/world subspaces from H2 plus the separately frozen plan subspace for route
diagnostics, and the remaining rows expose explicit $G/W/P$ registers.
ReBel and generic unaligned latent memories remain in all task-level and common
physical-do comparisons, while component-swap analysis uses methods with a
defined interchange map.

The prespecified validation criteria require gains beyond the factorized
no-intervention baseline on $\tau^2$ and ComplexMCP, together with improved path
response and retention over static \cast. Shuffled invalid splices provide a
corrupted-data negative control, while executable physical interventions establish
the relevant causal semantics. Benchmark expansion follows positive results on
at least three core environments.

\subsection{Physical interventions versus belief-only swaps}

\paragraph{Physical-do protocol.}
A physical world intervention changes $X$ and regenerates $o$, so a correct
agent should revise feasibility and effects. A belief-only swap changes $W$
while $X$ remains fixed; after receiving the unchanged environment response, a
grounded agent should recover rather than force the donor belief onto reality.
We pair both operations with the same donor value and report physical-do consistency,
unsupported-effect rate after the internal swap, and recovery within three real
observations.

\begin{table}[t]
\caption{Diagnostic separating simulator-state
interventions from belief-only register swaps. Unsupported effects are
lower-is-better.}
\label{tab:physical-belief}
\centering
\small
\resizebox{0.90\textwidth}{!}{%
\begin{tabular}{L{0.40\textwidth}*{3}{C{0.16\textwidth}}}
\toprule
Method & Physical-do consistency & Unsupported effects & 3-step recovery \\
\midrule
Factorized, no intervention & 72.6 & 26.8 & 61.7 \\
Splice augmentation & 78.4 & 21.3 & 67.9 \\
CF future prediction & 83.1 & 16.9 & 74.6 \\
\method & \textbf{89.1} & \textbf{9.7} & \textbf{84.1} \\
\bottomrule
\end{tabular}}
\end{table}

This separation prevents a latent swap from being interpreted as a physical
causal intervention.
High physical-do consistency paired with high unsupported-effect rate would indicate
that the model copies donor content rather than tracking the environment SCM.

\subsection{Horizon and state-aliasing stress tests}

\paragraph{Stress-test protocol.}
An intervention-grounded state should provide larger gains when distant histories
lead to locally similar observations but require different future actions. We
therefore stratify the core-four evaluation by a method-independent intrinsic
horizon and by an aliasing score. Intrinsic horizon is the shortest successful
oracle/reference script length, computed before any learned policy acts; where
no oracle exists, the adapter uses the frozen number of required effects and
milestones. Quartile boundaries are frozen within each benchmark. The aliasing
score is the number of matched prefixes whose final
observation and available actions agree while their correct terminal-effect
distributions differ. Strata are defined before evaluating any method.

\begin{table}[t]
\caption{Macro-average score by method-independent intrinsic-horizon quartile
on the core four. Figure~\ref{fig:horizon-scaling} adds crossed-bootstrap 95\%
intervals\rev{; Table~\ref{tab:rb-horizon-cells} adds the matched controls}.}
\label{tab:horizon}
\centering
\small
\resizebox{0.90\textwidth}{!}{%
\begin{tabular}{L{4.5cm}*{4}{B}}
\toprule
Method & Q1 (short) & Q2 & Q3 & Q4 (long) \\
\midrule
ReBel~\citep{tang2026rewardingbeliefsactionsconsistencyguided} & \textbf{75.8} & 67.1 & 56.2 & 47.7 \\
Factorized, no intervention & 70.5 & 64.2 & 58.4 & 47.3 \\
Static \cast & 74.7 & \textbf{72.3} & 62.2 & 47.2 \\
\method & 74.8 & 72.1 & \textbf{66.6} & \textbf{62.1} \\
\bottomrule
\end{tabular}}
\end{table}

Table~\ref{tab:horizon} and Figure~\ref{fig:horizon-scaling} assign ReBel a
1.0-point advantage in the
shortest quartile and \method a 14.4-point advantage in the longest. Each row's
four equally weighted quartiles reconstructs its corresponding core-four macro
(61.7 for ReBel, 60.1 for factorized/no-intervention, 64.1 for Static \cast,
and 68.9 for \method). A roughly
constant gain across bins would contradict the long-horizon account and
would instead suggest an ordinary representation or optimization benefit.

A crossed task--seed regression with ordinal quartile and a method interaction
estimates that \method's advantage grows by $3.2$ points per quartile relative
to factorized/no-intervention (95\% CI $[2.0,4.4]$) and by $5.1$ relative to
ReBel ($[3.6,6.6]$). The Q4-minus-Q1 difference-in-differences is $10.5$
$[6.7,14.3]$ and $15.4$ $[10.9,19.9]$, respectively. The prespecified
interaction is the primary trend statistic; adjacent contrasts are reported
descriptively. \rev{These contrasts change several factors at once;
Appendix~\ref{app:rebuttal-horizon} adds the matched MC control and the
equal-budget predictor and decomposes the Q4 gap.}

\begin{table}[t]
\caption{Macro intervention score by pre-frozen state-
aliasing severity. The score is the equal-weight mean of goal selectivity,
world selectivity, and path response as defined in
Table~\ref{tab:metric-definitions}.}
\label{tab:aliasing}
\centering
\small
\begin{tabular}{L{0.40\textwidth}*{3}{C{0.16\textwidth}}}
\toprule
Method & Low aliasing & Medium & High \\
\midrule
Single + CF prediction (DAS) & 78.2 & 66.5 & 50.8 \\
Factorized, no intervention & 80.0 & 69.7 & 55.4 \\
Static \cast & 86.1 & 78.0 & 65.2 \\
\method & \textbf{89.4} & \textbf{84.7} & \textbf{76.1} \\
\bottomrule
\end{tabular}
\end{table}

Aliasing and horizon are analyzed jointly rather than as interchangeable
proxies. Long but fully observed navigation may require memory without causal
disambiguation, whereas a short dual-control dialogue can create severe goal--
world ambiguity. The relevant interaction measures whether \method degrades more
slowly than the matched factorized baseline as both variables increase.

\subsection{Intervention coverage and behavioral adequacy}

\paragraph{Coverage estimands.}
The behavioral-abstraction claim is assessed through intervention coverage. We vary
the fraction of admissible training pairs while holding factual trajectories
and optimization updates fixed. Pair subsets are nested, stratified by
component, and sampled without using evaluation outcomes. Zero coverage is the
factorized no-intervention baseline.

\begin{figure}[t]
\centering
\includegraphics[width=\textwidth]{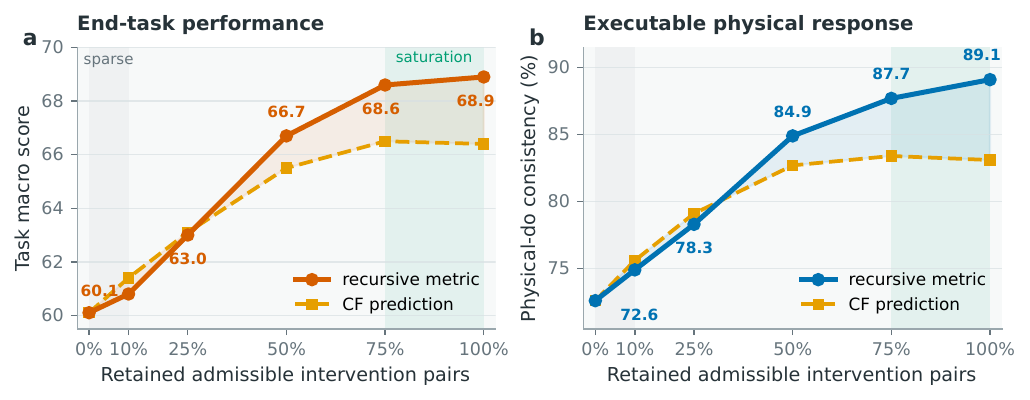}
\caption{Coverage response averaged over the core four benchmarks.
Pair subsets are nested and stratified, and every point keeps factual data and
optimization updates fixed. CF prediction is stronger at 10--25\% coverage;
the recursive objective crosses it only after sufficient intervention support.
The shaded edge regions mark regimes rather than confidence intervals.}
\label{fig:coverage}
\end{figure}

The curves identify two regimes. CF prediction uses scarce
counterfactuals more efficiently at 10--25\% coverage, while the recursive
objective crosses it between 25\% and 50\% and saturates after 75\%. The
coverage response connects the support assumption to a measurable regime:
matched future prediction leads under sparse coverage,
whereas the recursive objective requires broader intervention support.

Pair retention alone can favor easily covered states. We therefore report four
independent denominators: raw visited states with at least one canonical
control comparison, declared effect types represented by an admissible pair,
states under final-policy visitation that fall in a trained cohort, and final-
policy probability assigned to covered canonical controls.

\begin{table}[t]
\caption{Control coverage on the core four under distinct denominators.}
\label{tab:coverage-denominators}
\centering
\small
\begin{tabular*}{0.78\textwidth}{@{\extracolsep{\fill}}L{0.52\textwidth}C{0.20\textwidth}@{}}
\toprule
Coverage denominator & Covered (\%) \\
\midrule
Raw visited states & 67.3 \\
Declared effect types & 91.7 \\
$\pi_0$ visited states & 88.9 \\
Final-policy visited states & 84.3 \\
Final-policy class probability mass & 93.1 \\
Final-policy binding-support mass & 87.6 \\
Within-class binding TV drift & 8.9 \\
\bottomrule
\end{tabular*}
\end{table}

The analysis distinguishes 67.3\% raw-state coverage from 93.1\%
final class mass: the method may cover classes the policy commonly chooses
while missing difficult low-frequency states. H3 is evaluated on every
prespecified core benchmark and on their equal-weight aggregate. The
predeclared core-four aggregate determines H3; a benchmark below the coverage threshold
is reported individually and retained in the deployment analysis.

Plan supervision has a narrower support than goal or world supervision because
it requires two successful, same-terminal routes. Route control is therefore
secondary, with support reported against four pre-frozen state
populations rather than only against eligible successful references.

\begin{table}[t]
\caption{Plan-pair support on the core four under four state populations.}
\label{tab:plan-pair-coverage}
\centering
\small
\begin{tabular*}{0.78\textwidth}{@{\extracolsep{\fill}}L{0.52\textwidth}C{0.20\textwidth}@{}}
\toprule
State population & Covered by a validated plan pair (\%) \\
\midrule
All visited states & 28.6 \\
States on failed reference trajectories & 12.4 \\
Intrinsic-horizon top quartile & 22.7 \\
States with at least one successful route & 61.3 \\
\bottomrule
\end{tabular*}
\end{table}

The 12.4\% coverage on failed trajectories localizes the path-response result
to the validated solvable subset.

We additionally construct a \emph{coverage hole}: one goal type, one world
transition family, or one plan topology is omitted from training and restored
only at test time. The primary endpoint is component-specific degradation
under each missing intervention family. Goal holes primarily reduce goal
intervention consistency, whereas world holes damage feasibility and effect
prediction. Relative to the corresponding in-support endpoint, withholding a
goal type reduces goal selectivity by 12.1 points, withholding a world family
reduces world selectivity by 15.7, and withholding a plan topology reduces path
response by 17.2; the largest off-target endpoint drops are 3.2, 4.1, and 2.7
points, respectively. The selective failure pattern localizes extrapolation
error to the missing intervention family rather than producing uniform
degradation.

\subsection{Counterfactual sensitivity weighting}

\paragraph{Sensitivity estimand.}
Counterfactual sensitivity weighting targets representation-learning efficiency
and temporal localization. We compare the full method with the same
architecture, executable continuations, and interventional losses but uniform
weight on every deterministic update. A factual update is labeled influential
when restoring its pre-update component and rerunning the closed-loop frozen
policy under shared exogenous noise changes the canonical action distribution,
route signature, or terminal effect by a development-frozen minimum. Sensitivity precision measures how often
the largest $w_{t,g}$ values identify such updates; recall measures how many
influential updates occur in the top 20\% of weights.
The SCM negative control restores the same register but
forces the original actions and environment-noise stream. Its physical terminal
effect is identical by construction. The observed disagreement rate is 0.0\%
(executor-tolerance upper bound 0.3\%); rates above 1\% indicate adapter or
replay-engine errors.

\begin{table}[t]
\caption{Sensitivity diagnostics and learning-curve summary on the core four.
AULC is normalized area under the learning curve.}
\label{tab:credit}
\centering
\small
\begin{tabular*}{0.72\textwidth}{@{\extracolsep{\fill}}L{0.38\textwidth}C{0.14\textwidth}C{0.14\textwidth}@{}}
\toprule
\rowcolor{modelrow}\multicolumn{3}{c}{\textbf{\textit{A. Task score and learning efficiency}}} \\
Method & Macro score & AULC \\
\midrule
GRPO~\citep{shao2024deepseekmathpushinglimitsmathematical} & 48.1 & 0.53 \\
GiGPO$_{\rm w/o\ std}$~\citep{feng2025groupingrouppolicyoptimizationllm} & 55.8 & 0.66 \\
ReBel~\citep{tang2026rewardingbeliefsactionsconsistencyguided} & 61.7 & 0.74 \\
\method-Full w/o sensitivity weighting & 68.7 & 0.79 \\
\method & \textbf{68.9} & \textbf{0.84} \\
\bottomrule
\end{tabular*}
\par\medskip
\begin{tabular*}{0.72\textwidth}{@{\extracolsep{\fill}}L{0.38\textwidth}C{0.14\textwidth}C{0.14\textwidth}@{}}
\toprule
\rowcolor{modelrow}\multicolumn{3}{c}{\textbf{\textit{B. Aligned restoration diagnostics}}} \\
Method & Sens. precision & Sens. recall \\
\midrule
Full w/o sensitivity weighting & 66.9 & 62.7 \\
\method & \textbf{74.0} & \textbf{69.7} \\
\bottomrule
\end{tabular*}
\end{table}

Sensitivity precision and recall are defined only for methods with an aligned
restoration map: explicit component registers for $G/W/P$ models and the frozen
capacity-matched DAS subspace for the single-state control. Dashes are structural
missing values, not failed measurements; generic policy and textual-belief
baselines remain comparable through task score and AULC.

\begin{table}[t]
\caption{Sensitivity-weight alternatives on the core four. Entropy is
normalized by $\log N$ and ESS is the effective fraction of eligible updates.}
\label{tab:sensitivity-weights}
\centering
\small
\begin{tabular}{L{5.2cm}*{4}{B}}
\toprule
Weight & Macro & Precision & Entropy & ESS \\
\midrule
Uniform & 68.7 & 66.9 & 1.00 & 1.00 \\
Old loss-difference rule & 68.4 & 71.0 & 0.41 & 0.29 \\
Inverse behavioral influence & 68.0 & 64.2 & 0.64 & 0.48 \\
Lagged behavioral influence (Full) & 68.9 & 74.0 & 0.72 & 0.57 \\
\bottomrule
\end{tabular}
\end{table}

The results attribute most final-score improvement to the representation;
adding sensitivity to the route configuration adds 0.2 task points in the
central result, while localization and early-learning gains are larger.
This asymmetry reflects the role of the loss in routing representation gradients
rather than estimating a stochastic policy gradient. On-manifold validity is
93.6\%. The
primary sensitivity calculation retains all swaps, while the accepted-swap
column measures how much the frozen support test changes diagnostic precision.

The all-swap result is the primary estimand and precedes the accepted-swap
diagnostic. The frozen density filter enters neither model selection nor the
task-score estimand.

\begin{table}[t]
\caption{Sensitivity diagnostics before and after the
frozen on-manifold filter. Task macro is always computed from the full test
population and is never conditioned on filter acceptance.}
\label{tab:sensitivity-selection}
\centering
\scriptsize
\resizebox{\textwidth}{!}{%
\begin{tabular}{A*{7}{B}}
\toprule
Method & Task macro & All precision & Accepted precision & All recall & Accepted recall & No influence (\%) & Excluded (\%) \\
\midrule
Single state + recursive metric & 66.2 & 66.4 & 70.6 & 61.0 & 64.9 & 17.6 & 8.6 \\
$G/W/P$ recursive Core & 68.0 & 71.8 & 75.6 & 66.2 & 69.8 & 14.1 & 6.9 \\
Core + sensitivity only & 68.7 & 73.3 & 77.8 & 68.9 & 72.7 & 12.8 & 6.5 \\
Full (route + sensitivity) & 68.9 & 74.0 & 78.5 & 69.7 & 74.2 & 11.9 & 6.4 \\
\bottomrule
\end{tabular}}
\end{table}

``No influence'' is the percentage of held-out continuations in which no
register restoration crosses the frozen action, route, or effect threshold. It
is reported outside the recall denominator. The decline from 17.6\% to 11.9\%
shows that the modular objectives expose more behaviorally consequential
updates while improving their localization.

\begin{table}[t]
\caption{Cross-register leakage audit on the core four. Post-training probes
use balanced AUC (50 is chance); continuous ontology targets are discretized
with development-frozen bins. Allowed-label AUC is higher-is-better, whereas
forbidden-label AUC is lower-is-better.}
\label{tab:leakage-audit}
\centering
\small
\resizebox{\dimexpr10.2cm+10\tabcolsep\relax}{!}{%
\begin{tabular}{L{4.5cm}C{1.7cm}C{3.0cm}C{3.3cm}}
\toprule
Configuration & Task macro & \mbox{Allowed-label AUC} & \mbox{Forbidden-label AUC} \\
\midrule
Factorized, no intervention & 60.1 & 87.8 & 64.9 \\
$G/W/P$ recursive Core & 68.0 & 91.5 & 57.2 \\
Full & \textbf{68.9} & \textbf{92.7} & 55.6 \\
Full + leakage regularizer & 68.8 & 92.4 & \textbf{52.8} \\
\bottomrule
\end{tabular}}
\end{table}

Executable supervision reduces forbidden-label predictability by 9.3 AUC
points while improving allowed-label decoding. The optional adversarial
regularizer removes a further 2.8 points of leakage with a 0.1-point task-score
difference, confirming that the primary behavioral semantics do not require an
extra leakage loss.

\subsection{Low-resource cross-environment transfer}

\paragraph{Transfer protocol.}
A dedicated compatibility study evaluates whether behavioral state transfers
more readily than benchmark-specific action policies. It is separate
from the benchmark-native-backbone results in
Table~\ref{main:tab:results}.
All source and target adapters are rerun with the same Qwen2.5-7B checkpoint,
hidden width, and register placement. We pretrain the recurrent update and
metric LoRA parameters on the four core adapters, replace the benchmark-local
router, tuple embeddings, and action/effect heads, and fine-tune on 10\% of each
target benchmark's trajectories. Transfer is restricted to a shared model
family and hidden width. The comparison uses identical
target data and optimization steps for a factorized state trained from scratch,
\method trained from scratch, and core-pretrained \method.

\begin{table}[t]
\caption{Target score with 10\% target-environment training data in the
dedicated common-Qwen2.5-7B transfer study.}
\label{tab:transfer}
\centering
\scriptsize
\begin{tabular}{L{4.0cm}*{4}{B}}
\toprule
Initialization & AppWorld & ScienceWorld & WA-Lite & ToolSandbox \\
\midrule
Factorized state, target only & 26.2 & 64.9 & 21.8 & 40.3 \\
\method, target only & 29.7 & 68.2 & 24.9 & 45.1 \\
\method, core-pretrained & \textbf{32.1} & \textbf{71.5} & \textbf{27.6} & \textbf{48.4} \\
\bottomrule
\end{tabular}
\end{table}

Core pretraining improves every low-resource target. The largest proportional
gain occurs on WebArena-Lite (10.8\%), while ScienceWorld and ToolSandbox share
the largest absolute gain (3.3 points). This pattern separates relative
data-efficiency on the lower-scoring web domain from absolute transfer on
scientific and stateful tool transitions. The study evaluates low-resource
adaptation because action spaces and effect vocabularies differ across
environments.

\subsection{Robustness to distractors and contradictions}

\paragraph{Stress protocol.}
The robustness study evaluates whether modular updates preserve executable physical
responses under irrelevant observations while remaining responsive to
misleading evidence. We inject schema-valid distractor observations between real steps and
separately replace a small fraction of world observations with plausible but
contradictory values. The latter condition tests recovery after subsequent
ground-truth observations rather than resistance to all evidence.

\begin{table}[t]
\caption{Physical-do consistency under synthetic observation stress on the
stress-eligible core-four intervention-pair subset. The clean column is the
paired reference arm on this same subset. This externally defined endpoint
applies uniformly to every listed method.}
\label{tab:robustness}
\centering
\small
\begin{tabular*}{\dimexpr11cm+12\tabcolsep\relax}{@{\extracolsep{\fill}}L{4.5cm}*{4}{B}}
\toprule
Method & Clean & 25\% distractors & 50\% distractors & 10\% contradictions \\
\midrule
ReBel~\citep{tang2026rewardingbeliefsactionsconsistencyguided} & 73.4 & 69.2 & 62.1 & 56.8 \\
Factorized, no intervention & 78.1 & 75.0 & 68.3 & 63.4 \\
Static \cast & 84.5 & 79.8 & 73.6 & 66.1 \\
\method & \textbf{89.7} & \textbf{88.1} & \textbf{83.9} & \textbf{77.6} \\
\bottomrule
\end{tabular*}
\end{table}

Contradictions reduce \method by 12.1 points because false observations are
legitimate inputs to world-state updates. The modular update localizes the
corruption and revises it when later evidence arrives.
Stress eligibility requires both a schema-valid insertion point and a later
ground-truth observation. The clean arm therefore differs from the full
core-four physical-do aggregate because it retains exactly the pairs on which
all stress conditions can be evaluated.

\subsection{Semantic-router sensitivity}

The adapter-routed graph depends on semantic routing quality. We corrupt
a fixed fraction of event-channel assignments after adapter training, preserving
event text and total token count. An error either removes one correct channel or
adds one incorrect channel with equal probability; the clean adapter's routing
error against a double-annotated audit set is also reported.

\begin{table}[t]
\caption{Sensitivity to synthetic semantic-router error on the core four.}
\label{tab:router-error}
\centering
\small
\begin{tabular}{L{4.0cm}*{5}{C{1.4cm}}}
\toprule
Routing condition & Oracle & Audited clean & Clean $+$5pp & Clean $+$10pp & Shuffled \\
\midrule
$100-\text{router macro-F1}$ & 0.0 & 8.0 & 13.0 & 18.0 & 50.0 \\
Task macro & 69.7 & 68.9 & 67.9 & 66.3 & 60.2 \\
Goal selectivity & 88.2 & 86.9 & 84.5 & 80.3 & 66.5 \\
World selectivity & 88.7 & 87.6 & 84.4 & 81.1 & 67.2 \\
\bottomrule
\end{tabular}
\end{table}

The audited-clean column uses the same core-four tasks, Full
configuration, router, and equal-benchmark estimand as the headline result;
it therefore reuses the headline aggregate rather than defining a conditional
subset. The oracle column replaces routed labels only for this diagnostic.
The audited-clean adapter is the primary working point; the oracle router is
used only for sensitivity analysis. On the core four, the equal-benchmark mean
of $100-\text{router macro-F1}$ is 8.0\%, with benchmark values from 5.4\% to
11.1\%; the two corruption conditions add 5 and 10 percentage points to this
working point. The all-eight adapter audit is reported separately in
Table~\ref{tab:adapter-audit}. The Core unrestricted-parent control loses 0.6 task
points but 7.1 selectivity points, showing that routing masks primarily improve
semantic localization rather than raw success. Removing schema and call
identifiers from $r_S$ changes task macro/selectivity by $-0.3/-1.1$ points;
allowing full event content through $r_S$ instead changes them by $+0.1/-7.2$.
Thus compact provenance aids ordering, whereas semantic content in the shared
channel creates a high-bandwidth bypass around the parent masks.

\subsection{Behavioral validity of the learned distance}

\paragraph{Evaluation protocol.}
Equations~\ref{eq:ib} and~\ref{eq:policy-operator} define different objects and
are evaluated separately. For the action-conditioned maximum, let
$b_u(h,h';D)$ be the one-step recursive backup for covered control $u$. We
report the violation rate $\Pr[b_u>D]$, positive violation magnitude, and
tightness slack $D-\max_u b_u$ on held-out pairs. A correct conservative maximum
need not equal deployment-average divergence. For the policy-conditioned
operator, a separately fitted distance $D^{\nu,\pi}$ is calibrated against
final-policy continuations using the same frozen intervention mixture $\nu$.

\begin{table}[t]
\caption{Policy-conditioned distance diagnostics on held-out pairs. ECE is
reported in percentage points and is lower-is-better; the other metrics are
higher-is-better.}
\label{tab:distance}
\centering
\small
\begin{tabular}{A*{3}{B}}
\toprule
Policy-conditioned representation & Spearman $r_s$ & Distance ECE & Decile gap \\
\midrule
Generic latent & 0.31 & 14.2 & 18.7 \\
Factorized, no intervention & 0.46 & 11.6 & 24.9 \\
Static \cast & 0.55 & 9.8 & 29.7 \\
\method & \textbf{0.71} & \textbf{6.5} & \textbf{38.4} \\
\bottomrule
\end{tabular}
\end{table}

Deployment evidence requires both task improvement and policy-conditioned
calibration; correlation alone can rank easy pairs without controlling behavior.
The 6.5-point value here is a held-out pair diagnostic for a fixed checkpoint;
the 6.9-point value in Table~\ref{tab:deployment-calibration} is measured after
the prespecified alternating policy--metric refresh. They are different
estimands, not duplicate estimates of one calibration protocol.

\begin{table}[t]
\caption{Core-fixed-reference-policy action-conditioned upper-bound diagnostics
on held-out controls. Positive violations and slack are normalized to $[0,1]$.
}
\label{tab:action-bound}
\centering
\small
\begin{tabular}{A*{3}{B}}
\toprule
Metric objective & Violation rate (\%) & 95th positive violation & Median tightness slack \\
\midrule
MC metric (nonrecursive) & 10.4 & 0.083 & 0.096 \\
Global recursive metric & 6.8 & 0.061 & 0.074 \\
Global + Bellman attribution & 4.5 & 0.047 & \textbf{0.058} \\
Core (attribution + invariance) & \textbf{3.6} & \textbf{0.039} & 0.061 \\
\bottomrule
\end{tabular}
\end{table}

\begin{table}[t]
\caption{H3 action-bound audit under the alternating-final-policy protocol.
Rows are equal-benchmark summaries of held-out history-pair--covered-control
indicators. One-sided 95\% upper bounds use the 95th percentile of 5,000
multiway bootstrap replicates clustered by task, training seed, and pair
cohort; the prespecified H3 decision uses the equal-weight core-four aggregate.}
\label{tab:h3-action-bound}
\centering
\small
\begin{tabular}{L{4.3cm}*{2}{B}}
\toprule
Benchmark & Violation rate (\%) & One-sided 95\% upper \\
\midrule
ALFWorld & 2.1 & 3.5 \\
WebShop & 3.0 & 4.4 \\
$\tau^2$ Retail & 3.5 & 5.2 \\
ComplexMCP & 2.3 & 3.9 \\
\midrule
Equal-benchmark aggregate & \textbf{2.7} & \textbf{4.0} \\
\bottomrule
\end{tabular}
\end{table}

Table~\ref{tab:action-bound} isolates objective quality with a fixed reference
policy; Table~\ref{tab:h3-action-bound} is the distinct alternating deployment
checkpoint used by H3. Benchmark rows expose heterogeneity, while the
prespecified core-four criterion is the aggregate upper bound.

The alternating checkpoint is also the \method-Full checkpoint used for task
scores in Table~\ref{main:tab:results}; H3 does not select a separate
metric checkpoint after observing task performance. The core-four decision is
primary, and Table~\ref{tab:h3-expansion} reports the expansion-stratum
replication under the same protocol.

\begin{table}[t]
\caption{Covered-deployment replication on the four expansion benchmarks.
ECE is in percentage points. The all-eight row gives the equal-benchmark
estimate followed by its relevant one-sided 95\% bound in parentheses.}
\label{tab:h3-expansion}
\centering
\small
\begin{tabular}{A*{4}{B}}
\toprule
Benchmark & Action violation & Class mass & Binding mass & Policy ECE \\
\midrule
AppWorld & 4.1 & 90.4 & 82.4 & 8.7 \\
ScienceWorld & 2.9 & 94.0 & 89.1 & 6.1 \\
WebArena-Lite & 4.4 & 88.7 & 79.8 & 9.4 \\
ToolSandbox & 3.2 & 92.1 & 85.7 & 7.8 \\
\midrule
All eight & 3.2 (4.1 U) & 92.2 (90.6 L) & 85.9 (84.2 L) & 7.5 (8.6 U) \\
\bottomrule
\end{tabular}
\end{table}

The per-benchmark spread is retained as a heterogeneity diagnostic, while the
fixed all-eight aggregate remains a replication summary and the prespecified
equal-weight core-four aggregate remains the H3 decision estimand. We do not
convert benchmark-level diagnostics into additional post hoc gates.

Future prediction has no learned ground metric and is therefore excluded from
this table; its continuation calibration is reported through its native
predictive loss. The MC metric supplies a well-defined nonrecursive negative
control for the same diagnostic. Low action-conditioned violation supports the maximum-operator claim; low
policy-conditioned ECE supports average deployment prediction. Neither metric
is used as a surrogate for the other.

The primary large-benchmark operator diagnostic is held-out Bellman residual,
not training loss. We evaluate an independently sampled continuation set and
report its median, 95th percentile, and empirical maximum alongside
continuation-estimation error and the gain from expanded candidate search. The
last quantity measures search saturation. The exhaustively enumerable SCMs
below additionally instantiate every term of the numerical theorem bound.

\begin{table}[t]
\caption{Held-out operator residual and continuation-sample convergence for the
factorized recursive core. Residuals are normalized to $[0,1]$.}
\label{tab:operator-residual}
\centering
\small
\resizebox{0.96\textwidth}{!}{%
\begin{tabular}{L{0.18\textwidth}*{6}{C{0.14\textwidth}}}
\toprule
Continuations $M$ & Median & Vis. mean & 95th pct. & Emp. max & Est. max & Search gap \\
\midrule
4  & 0.083 & 0.096 & 0.167 & 0.281 & 0.055 & 0.039 \\
8  & 0.069 & 0.080 & 0.141 & 0.244 & 0.038 & 0.034 \\
16 & 0.062 & 0.071 & 0.126 & 0.226 & 0.027 & 0.030 \\
32 & 0.060 & 0.069 & 0.129 & 0.232 & 0.022 & 0.035 \\
\bottomrule
\end{tabular}}
\end{table}

\begin{table}[t]
\caption{Entropic-coupling scale sensitivity at $M=16$ for Core. Scale is a
multiple of the development median nonzero ground distance. Agreement is
Spearman correlation with exact-OT targets on the fixed 10\% audit subset.}
\label{tab:sinkhorn-scale}
\centering
\small
\resizebox{0.96\textwidth}{!}{%
\begin{tabular}{L{0.18\textwidth}*{4}{C{0.18\textwidth}}}
\toprule
Scale & Median residual & 95th residual & Emp. max & Exact-target agreement \\
\midrule
0.025 & 0.064 & 0.128 & 0.228 & \textbf{0.976} \\
0.050 (default) & \textbf{0.062} & 0.126 & \textbf{0.226} & 0.973 \\
0.100 & 0.063 & \textbf{0.125} & 0.230 & 0.967 \\
0.200 & 0.070 & 0.143 & 0.248 & 0.945 \\
\bottomrule
\end{tabular}}
\end{table}

The central three scales form a broad stable region: a factor-of-two change
from the default changes the median residual by at most 0.002. The smaller
scale gives the highest exact-target rank agreement, the default minimizes the
median and empirical maximum, and scale 0.100 gives the lowest 95th-percentile
residual.

\begin{table}[t]
\caption{Global held-out residual for each named recursive configuration at
$M=16$ and the default coupling scale. Every row evaluates the global backup
directly rather than reconstructing it from component residuals.}
\label{tab:configuration-residual}
\centering
\small
\begin{tabular}{L{4.8cm}*{3}{B}}
\toprule
Configuration & Median & 95th pct. & Emp. max \\
\midrule
Single-state recursive & 0.071 & 0.146 & 0.251 \\
$G/W/P$ identity-only recursive & 0.075 & 0.151 & 0.258 \\
$G/W/P$ Global & 0.068 & 0.138 & 0.239 \\
$G/W/P$ Core & 0.062 & 0.126 & 0.226 \\
$G/W/P$ Core + route & 0.064 & 0.127 & 0.229 \\
$G/W/P$ Core + sensitivity & \textbf{0.059} & 0.125 & 0.225 \\
$G/W/P$ Full & 0.060 & \textbf{0.122} & \textbf{0.219} \\
\bottomrule
\end{tabular}
\end{table}

The shared-witness and recurrent-state alignment objectives improve the center
and tail of the same global operator diagnostic. The extensions remain within
a narrow central-residual band, while Full attains the lowest held-out upper
tail and preserves the global fixed-point target.

\begin{figure}[t]
\centering
\includegraphics[width=\textwidth]{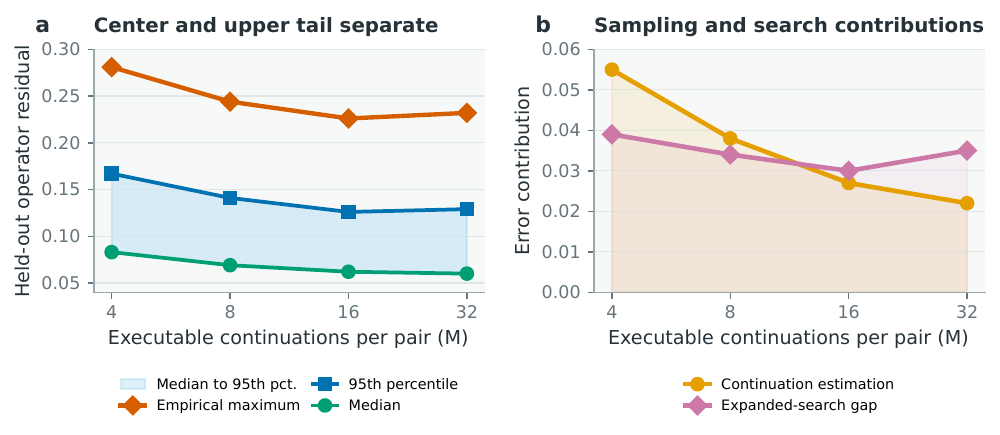}
\caption{Held-out recursive-operator convergence. Median residuals
continue to fall with more continuations, while the empirical upper tail does
not improve beyond $M=16$ (left). Sampling error and the expanded-search gap
are reported separately (right).}
\label{fig:operator-convergence}
\end{figure}

The median and visitation mean improve from $M=4$ through $32$, whereas the
upper tail fluctuates slightly and the expanded-search gap falls through
$M=16$ before rising at $32$ (Figure~\ref{fig:operator-convergence}). We use
$M=16$ as the frozen confirmation budget because it captures most of the
central improvement at lower cost. At this setting the median, 95th percentile,
and empirical maximum residuals are $0.062$, $0.126$, and $0.226$; the
continuation-estimation error is $0.027$ and the expanded-search gap is $0.030$.
These quantities jointly characterize approximation and candidate-search
behavior over the expanded finite library.

The finite tabular environment has a fully enumerated control set, exact
Wasserstein transport, and no missed-control error. It directly checks
$\|\widetilde d-d^*\|_\infty$ rather than inferring alignment from task success.
The $\gamma$ sweep shows the expected tradeoff: stronger long-horizon emphasis
widens the fixed-point bound even when the observed approximation remains below
it. The exact gap below its RHS checks that the enumerated solver, target
construction, and reported residual decomposition are mutually consistent
before large-scale evaluation.

The component operators are audited independently rather than inferred from the
aggregate residual.

\begin{table}[t]
\caption{Typed held-out residuals and intervention-boundary invariance
violations at $M=16$.}
\label{tab:typed-residual}
\centering
\small
\begin{tabular}{A*{3}{B}}
\toprule
Metric & Median residual & 95th residual & Boundary violation (\%) \\
\midrule
Global task metric & 0.062 & 0.126 & -- \\
Goal component & 0.058 & 0.118 & 3.1 \\
World component & 0.066 & 0.135 & 2.7 \\
Plan component & 0.074 & 0.151 & 3.8 \\
\bottomrule
\end{tabular}
\end{table}

A low global residual with a high component residual or boundary violation
rejects the semantic-attribution mechanism even when task success improves.

\subsection{Deployment-policy coverage and calibration}

We evaluate the same held-out history pairs before and after policy optimization.
Covered mass is the final policy probability of canonical controls in the metric
library. Policy ECE uses only $D^{\nu,\pi}$ from
Equation~\ref{eq:policy-operator}; action-conditioned fitting is evaluated by
Table~\ref{tab:action-bound}. The four rows isolate metric refitting, library
expansion, and policy refresh. Post-hoc refitting keeps both the policy and library fixed,
so its coverage and policy-TV entries must be identical to the frozen row.
Library expansion adds controls using development-only proposals and then refits
the metric while keeping the policy fixed. Alternating refresh performs another
policy-optimization phase after each metric phase under the same total
counterfactual budget; H3 is evaluated on this prespecified deployment protocol.

\begin{figure}[t]
\centering
\includegraphics[width=\textwidth]{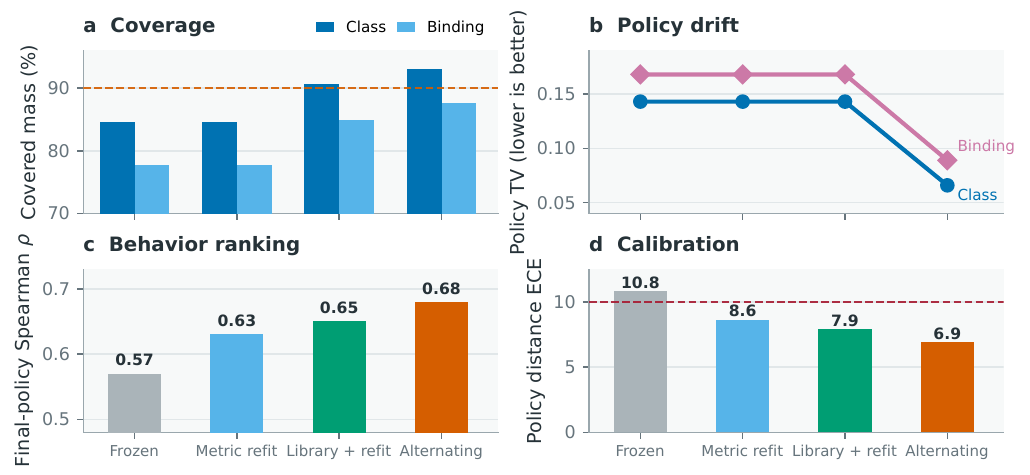}
\caption{Final-policy coverage, policy drift, behavior ranking, and calibration
under four shared evaluation stages. Metric refitting keeps support fixed;
library expansion changes support but not the policy; alternating refresh
changes both. Dashed lines mark the class-coverage and ECE criteria.}
\label{fig:deployment-diagnostics}
\end{figure}

\begin{table}[t]
\caption{Final-policy class and binding coverage, policy shift, and distance
calibration on the core four. ECE is in percentage points and lower-is-better.}
\label{tab:deployment-calibration}
\centering
\scriptsize
\resizebox{\textwidth}{!}{%
\begin{tabular}{A*{6}{B}}
\toprule
Metric fitting & Class mass & Binding mass & Class TV & Binding TV & $r_s$ final & ECE final \\
\midrule
Frozen metric/library; final $\pi$ & 84.6 & 77.8 & 0.143 & 0.168 & 0.57 & 10.8 \\
Post-hoc metric refit; same library and $\pi$ & 84.6 & 77.8 & 0.143 & 0.168 & 0.63 & 8.6 \\
Expanded library + refit; same $\pi$ & 90.7 & 84.9 & 0.143 & 0.168 & 0.65 & 7.9 \\
Alternating metric--policy refresh & 93.1 & 87.6 & 0.066 & 0.089 & 0.68 & 6.9 \\
\bottomrule
\end{tabular}}
\end{table}

The one-sided H3 gate bounds used in the main text are class mass $\geq91.2$,
binding mass $\geq85.8$, action-bound violation $\leq4.0\%$, final policy
ECE $\leq8.1$, and ECE increase $\leq1.9$ points. These bounds are evaluated
with bootstrap resampling over task--seed pairs.

Figure~\ref{fig:deployment-diagnostics} reports operation semantics and both
levels of policy drift. The
frozen-reference-policy ECE is 6.1; the alternating row therefore
has a paired increase of 0.8 points with a one-sided 95\% upper bound of 1.9.
The
reference-to-final correlation drop is 0.13, 0.07, 0.04, and 0.03
for the four rows, respectively. H3 requires the alternating protocol's final
class mass to exceed 90\%, binding mass to exceed 80\%, final ECE to remain
below ten, calibration degradation to remain below three points, and the
action-bound violation upper interval to remain below 5\%, all on the
prespecified equal-weight core-four aggregate.

Proposition~3 contains suprema, so averages in
Table~\ref{tab:deployment-calibration} characterize deployment occupancy rather
than its worst case. Accordingly, the visited-state distribution, 95th
percentile, and empirical maximum are reported for each shift term; the theorem applies once
these quantities are bounded on the forward-reachable support.

\begin{table}[t]
\caption{Tails of the Proposition~3 shift terms under final-policy visitation
for the alternating policy metric. Maxima are finite-sample statistics rather
than population suprema.}
\label{tab:deployment-tails}
\centering
\small
\begin{tabular}{A*{3}{B}}
\toprule
Shift term & Visitation mean & 95th percentile & Empirical maximum \\
\midrule
Uncovered mass $1-m_k(h)$ & 0.069 & 0.218 & 0.433 \\
Class-policy TV & 0.066 & 0.184 & 0.342 \\
Binding-policy TV & 0.089 & 0.224 & 0.397 \\
\bottomrule
\end{tabular}
\end{table}

The empirical maxima quantify the gap between worst-case and typical
visitation. Proposition~3 decomposes deployment shift, while distributional
coverage and policy calibration characterize its realized operating regime.

\subsection{Benchmark intervention construction}
\label{app:intervention-construction}

\begin{table}[!htbp]
\caption{Benchmark-specific intervention construction.}
\centering
\small
\setlength{\tabcolsep}{3pt}
\begin{tabular}{L{0.17\linewidth}L{0.23\linewidth}L{0.25\linewidth}L{0.25\linewidth}}
\toprule
Benchmark & Goal program & Physical world program & Plan program \\
\midrule
ALFWorld & task/object goal & object location/state & navigation/manipulation \\
WebShop & requested attributes & catalog/stock/options & search/click route \\
$\tau^2$ Retail & user constraints & backend order state & clarification/tool sequence \\
ComplexMCP & required effect set & sandbox state/failures & dependency-respecting path \\
AppWorld & requested app effects & reset database state & valid API program order \\
ScienceWorld & scientific objective & physical object state & experiment/action order \\
WebArena-Lite & site objective & website account state & navigation route \\
ToolSandbox & user intent & tool and conversation state & call/clarification route \\
\bottomrule
\end{tabular}
\end{table}

For each benchmark, pair creation is divided into construction and validation.
Construction uses only development metadata: reset seeds, goal templates,
effect schemas, and factual trajectories. Validation executes a short donor
continuation in the recipient context and rejects pairs whose required entities
or terminal effects are undefined. Test intervention pairs are frozen before
method comparison; pair selection uses development metadata independently of
\method scores.

The adapter supplies structured supervision; independent audits quantify its
coverage and quality. Event coverage uses all
raw development events as denominator. Router macro-F1 is computed on a fixed
double-annotated event sample before any method result is examined. This
event-level audit is disjoint from the executable-pair audit below.

\begin{table}[!htbp]
\caption{Adapter event coverage and independent router audit. Core-four and all-eight
macro-F1 are 92.0 and 91.3, corresponding to complements of 8.0 and 8.7
percentage points.}
\label{tab:adapter-audit}
\centering
\scriptsize
\begin{tabular}{A*{3}{B}}
\toprule
Benchmark & Event coverage (\%) & Audited events & Router macro-F1 (\%) \\
\midrule
ALFWorld & 97.6 & 72 & 94.6 \\
WebShop & 96.8 & 72 & 92.8 \\
$\tau^2$ Retail & 94.1 & 72 & 91.7 \\
ComplexMCP & 92.7 & 72 & 88.9 \\
AppWorld & 91.9 & 64 & 90.4 \\
ScienceWorld & 93.8 & 64 & 92.2 \\
WebArena-Lite & 89.6 & 64 & 86.8 \\
ToolSandbox & 94.9 & 64 & 93.1 \\
\bottomrule
\end{tabular}
\end{table}

All four factorial cells and the unrestricted-parent diagnostic receive exactly
these routed channels and adapter outputs. Consequently, the $2\times2$ test
does not attribute adapter information to factorization; the unrestricted-
parent row isolates the additional contribution of modular update dynamics.

Both audits were conducted after the intervention programs were frozen by two
annotators who did not develop the adapters; disagreements were resolved by a
third blinded adjudicator. The router audit samples events by benchmark and
channel label. The disjoint audit below samples candidate pairs jointly by
benchmark, intervention family, accepted/rejected status, and route length.
Its precision and recall use executable simulator validation as the reference
rather than a model-derived ontology label.

\begin{table}[!htbp]
\caption{Independent executable-pair audit. $n$ counts double-annotated candidate
pairs and $\alpha$ is Krippendorff agreement before adjudication. Treating
checker acceptance as the positive class, Panel A reports precision/recall
(\%) against executable simulator validation and the number rejected by the
frozen admissibility checker. Panel B gives the integer counts from which every
rate is computed.}
\label{tab:adapter-independent-audit}
\centering
\scriptsize
\resizebox{0.92\textwidth}{!}{%
\begin{tabular}{A*{6}{B}}
\toprule
\multicolumn{7}{l}{\textbf{A. Audit rates}} \\
Benchmark & $n$ & $\alpha$ & Rejected, count (\%) & $j_G$ P/R & $j_X$ P/R & $j_R$ P/R \\
\midrule
ALFWorld & 112 & .91 & 14 (12.5) & 94.1/97.0 & 97.0/91.4 & 90.3/93.3 \\
WebShop & 120 & .89 & 19 (15.8) & 93.8/96.8 & 94.1/94.1 & 88.6/86.1 \\
$\tau^2$ Retail & 104 & .86 & 24 (23.1) & 92.6/86.2 & 89.3/92.6 & 84.0/80.8 \\
ComplexMCP & 112 & .84 & 31 (27.7) & 93.1/87.1 & 92.6/86.2 & 84.0/91.3 \\
AppWorld & 128 & .85 & 32 (25.0) & 93.8/85.7 & 88.2/90.9 & 90.0/81.8 \\
ScienceWorld & 112 & .88 & 21 (18.8) & 93.5/96.7 & 96.9/91.2 & 89.3/86.2 \\
WebArena-Lite & 128 & .81 & 40 (31.3) & 90.0/84.4 & 83.3/89.3 & 82.1/85.2 \\
ToolSandbox & 120 & .87 & 24 (20.0) & 93.1/90.0 & 91.2/93.9 & 87.9/85.3 \\
\bottomrule
\end{tabular}}

\vspace{3pt}
\resizebox{0.92\textwidth}{!}{%
\begin{tabular}{A*{3}{B}}
\toprule
\multicolumn{4}{l}{\textbf{B. Integer audit counts}} \\
Benchmark & $j_G$: $n$; TP/FP/FN/TN & $j_X$: $n$; TP/FP/FN/TN & $j_R$: $n$; TP/FP/FN/TN \\
\midrule
ALFWorld & 38; 32/2/1/3 & 38; 32/1/3/2 & 36; 28/3/2/3 \\
WebShop & 37; 30/2/1/4 & 40; 32/2/2/4 & 43; 31/4/5/3 \\
$\tau^2$ Retail & 34; 25/2/4/3 & 37; 25/3/2/7 & 33; 21/4/5/3 \\
ComplexMCP & 39; 27/2/4/6 & 38; 25/2/4/7 & 35; 21/4/2/8 \\
AppWorld & 42; 30/2/5/5 & 45; 30/4/3/8 & 41; 27/3/6/5 \\
ScienceWorld & 37; 29/2/1/5 & 39; 31/1/3/4 & 36; 25/3/4/4 \\
WebArena-Lite & 43; 27/3/5/8 & 43; 25/5/3/10 & 42; 23/5/4/10 \\
ToolSandbox & 36; 27/2/3/4 & 42; 31/3/2/6 & 42; 29/4/5/4 \\
\bottomrule
\end{tabular}}
\end{table}

Within each intervention family, TP denotes a checker-accepted pair validated
by execution, FP an accepted pair rejected by execution, FN a checker-rejected
pair validated by execution, and TN a pair rejected by both. Precision is
$\mathrm{TP}/(\mathrm{TP}+\mathrm{FP})$ and recall is
$\mathrm{TP}/(\mathrm{TP}+\mathrm{FN})$. For every benchmark,
the three family-specific sample sizes sum to $n$, and the sum of
$\mathrm{FN}+\mathrm{TN}$ equals the reported rejection count. The audit is
therefore recoverable from integer observations without averaging ratios over
unreported subgroups.

Among the 936 audited pairs, the checker rejected 205. These rejections fell
into five recurring causes: entity/support
mismatch (29\%), stale snapshots or non-descendant violations (23\%), unequal
terminal effects in route pairs (21\%), ontology ambiguity (17\%), and executor
failure (10\%). As a separately coded ontology-independent check, native
terminal predicates and raw simulator deltas agreed with the adapter label on
862/936 pairs (92.1\%): 288/306 goal pairs, 300/322 world pairs, and 274/308
route pairs (94.1/93.2/89.0\%). Typical accepted cases
changed a requested attribute while preserving inventory, mutated inventory
while preserving intent, or exchanged two dependency-valid routes with the
same terminal database predicate. Typical rejected cases referenced a missing
entity, changed a causal descendant declared invariant, or matched textual
route summaries whose executed terminal predicates differed.

\subsection{Covered-control proposal procedure}

For large canonical libraries, the empirical maximum in
Equation~\ref{eq:ib} is computed by the following frozen procedure:
\begin{enumerate}
    \item canonicalize and deduplicate candidates proposed at both histories;
    \item rank the union by the maximum reference-policy probability across the
    two histories and retain $N_{\rm ctrl}$ policy classes in total;
    \item add $N_{\rm adv}$ classes from a proposal head trained only to find a
    large current operator residual;
    \item evaluate the stopped-gradient recursive target for every candidate
    and use its maximum;
    \item on held-out pairs, repeat with $4N_{\rm ctrl}$ policy candidates and
    $4N_{\rm adv}$ proposals; report the enlarged maximum minus the training-
    set maximum as the nonnegative expanded-search gap.
\end{enumerate}
Small action libraries are exhaustively enumerated. For nonenumerable libraries,
the enlarged audit measures candidate-search saturation, while Theorem~3
retains the population missed-control term $\epsilon_{\rm miss}$. Class
candidates and their concrete binding support are logged separately.

\subsection{Training algorithm and settings}

Algorithm~\ref{alg:training} specifies the optimization flow;
Table~\ref{tab:training-settings} collects the configuration required to
reproduce it.

\begin{algorithm}[!htbp]
\caption{Shared-witness executable-intervention training}
\label{alg:training}
\small
\begin{algorithmic}[1]
\Require prefix pairs $\mathcal D$; intervention library $\mathcal J$;
canonical classes $\mathcal C$; frozen bindings $\kappa$; continuations $M$
\Ensure recurrent state $(q_\phi,F_\phi)$, distance $D_\phi$, policy $\pi_\theta$
\For{each representation update}
  \State Sample recipient--donor prefixes from $\mathcal D$
  \State Admit $j_G,j_X$, or equal-terminal $j_R$ after support, SCM-agreement,
  and executability checks
  \State Form the shared covered controls $\mathcal U(h,h')$
  \For{$u=(j,c)\in\mathcal U(h,h')$}
    \State Draw bindings from $\kappa_c$ and execute $M$ paired continuations
    \If{the cell learns a pairwise distance}
      \State Compute the shared entropic signal and next-state couplings
      \If{the cell is recursive}
        \State Encode next histories with the EMA encoder and form the
        stopped-gradient Bellman target
      \Else
        \State Form the direct finite-horizon target in Eq.~\ref{eq:mc-metric}
      \EndIf
    \Else
      \State Form future-decoding labels for Eq.~\ref{eq:future-prediction}
    \EndIf
  \EndFor
  \State Set $\mathcal L\leftarrow\mathcal L_{\rm rec}$,
  $\mathcal L_{\rm MC}$, or $\mathcal L_{\rm FP}$; add
  $\mathcal L_{\rm allow}+\mathcal L_{\rm cons}$ and named extension terms
  \State Aggregate the cell target (worst-control maximum for distance cells)
  and update $(q_\phi,F_\phi,D_\phi)$ and the active heads with $\mathcal L$
\EndFor
\State Freeze the recurrent state; optimize $\pi_\theta$ on policy rollouts
\State Discard donor prefixes, simulator states, resets, and transport machinery
\end{algorithmic}
\end{algorithm}

\begin{table}[!htbp]
\caption{Reproducibility-critical configuration frozen before confirmation.
Losses are normalized before addition.}
\label{tab:training-settings}
\centering
\scriptsize
\setlength{\tabcolsep}{4pt}
\begin{tabular}{L{0.24\linewidth}L{0.70\linewidth}}
\toprule
Group & Fixed configuration \\
\midrule
State and heads & Insert after layer $\lfloor2L/3\rfloor$; 4 tokens per register;
two-layer route/terminal heads; stopped rollout labels. \\
Recursive estimator & $\gamma=0.95$; depth 4; $M=8/16$ at gate/confirmation;
$(N_{\rm ctrl},N_{\rm adv})=(4,2)/(8,4)$; coupling scale
$0.05\times$ development median nonzero distance. \\
Training pairs & 160 at the gate; 800 per core benchmark; 400 per expansion
benchmark; factual/pair batches of 32/24. \\
Objectives & Unit normalized Core weights; coefficient 0.3 for named optional
extensions; route margin $\operatorname{Quantile}_{.95}(\mathrm{null})+0.05$. \\
Representation optimization & AdamW; learning rate $2\!\times\!10^{-5}$;
weight decay .05; cosine schedule; 3\% warmup; 800/1,600/600 stage updates. \\
Policy optimization & GRPO; learning rate $5\!\times\!10^{-6}$; group size 8;
clip .2; 512 generated tokens and at most 32 tool calls per trajectory. \\
Adaptation and context & LoRA rank 16, $\alpha=32$, on attention and MLP
projections; 4,096-token window plus 12 persistent state tokens. \\
Checkpoint selection & Minimum held-out operator residual among development
checkpoints satisfying executable-validity gates. \\
\bottomrule
\end{tabular}
\end{table}

The core has no task-score-tuned loss coefficient. The staged increase from
$M=8$ to 16 is a resource decision validated by held-out operator-residual
convergence; $\gamma\in\{0.8,0.9\}$ appears only in the theory sensitivity
analysis. Signal weights $w_m$ are uniform within
reward, feasibility, mutation, and terminal-effect groups, after which the four
group weights are uniform. The frozen adapter assigns each coordinate's mass
across responsible registers; shared terminal coordinates split their mass.
The assignment is normalized so Equation~\ref{eq:signal-cost-partition} gives
$\beta_G=\beta_W=\beta_P=1/3$. The Sinkhorn scale is deterministic rather than
searched. Optional route, leakage, and sensitivity studies use the single fixed
coefficient 0.3. Settings are frozen before test evaluation.

\subsection{Ablation results}

\begin{table}[!htbp]
\caption{Per-benchmark $2\times2$ decomposition and secondary extensions.}
\label{tab:per-benchmark-decomposition}
\centering
\scriptsize
\begin{tabular}{A*{4}{B}}
\toprule
Variant & ALFWorld & WebShop & $\tau^2$ & ComplexMCP \\
\midrule
Single state + MC metric & 92.6 & 74.8 & 41.0 & 50.5 \\
Single state + recursive metric & 92.8 & 75.0 & 43.3 & 53.6 \\
$G/W/P$ + MC metric & 93.4 & 76.0 & 41.9 & 55.4 \\
$G/W/P$ + recursive, identity only & 93.8 & 75.8 & 41.9 & 54.9 \\
$G/W/P$ + global recursive (Global) & 94.2 & 75.0 & 44.7 & 58.0 \\
Global + Bellman attribution & 94.0 & 76.5 & 42.9 & 57.8 \\
+ boundary invariance (Core) & 94.3 & 76.4 & 43.1 & 58.2 \\
Core + route only & 94.7 & \textbf{76.9} & 43.7 & 59.4 \\
Core + sensitivity only & \textbf{95.1} & 76.5 & 44.2 & 59.0 \\
Core + route + sensitivity (Full) & 95.0 & 76.8 &
\textbf{44.5} & \textbf{59.1} \\
\bottomrule
\end{tabular}
\end{table}

Every non-identity row receives the same executable counterfactual dataset; the
identity-only row is the matched factual-recursion contrast. The two single-state
rows together with the $G/W/P$ Monte Carlo and Global rows isolate state
structure and the global objective; the next two isolate
Bellman attribution and boundary invariance; and the final three distinguish
each extension from their joint Full configuration. Tables~\ref{tab:register-subsets}
and~\ref{tab:objective-replacements} isolate register complementarity, transport,
shared attribution, and recursion. Micro-sweeps over loss weights remain tuning
analyses rather than evidence for the learning object.

\begin{table}[!htbp]
\caption{Register-subset ablation on the core four. Every row uses the Core
objective, the complete executable-control library, and 12 policy-visible state
tokens, distributed equally among active registers. All event streams remain in
the transient input; the ablation removes only the indicated persistent
pathways and their typed readouts.\rev{ The last row gives the paired $\Delta$ with
its 95\% interval.}}
\label{tab:register-subsets}
\centering
\scriptsize
\begin{tabular}{A*{5}{B}}
\toprule
Persistent registers & ALFWorld & WebShop & $\tau^2$ & ComplexMCP & Macro \\
\midrule
$G$ & 91.8 & 74.9 & 41.8 & 50.1 & 64.7 \\
$W$ & 90.9 & 75.3 & 39.9 & 54.8 & 65.2 \\
$P$ & 92.6 & 76.0 & 39.3 & 50.5 & 64.6 \\
$G+W$ & 93.8 & 75.7 & 42.8 & 56.9 & 67.3 \\
$G+P$ & 94.1 & \textbf{76.6} & 42.0 & 53.9 & 66.7 \\
$W+P$ & 92.7 & 76.2 & 40.9 & 57.3 & 66.8 \\
$G+W+P$ & \textbf{94.3} & 76.4 & \textbf{43.1} & \textbf{58.2} & \textbf{68.0} \\
\midrule
\rev{$\Delta$ $(G+W+P)-(G+W)$} & \rev{+0.5} & \rev{+0.7} & \rev{+0.3} & \rev{+1.3} & \rev{+0.70 [0.12,1.29]} \\
\bottomrule
\end{tabular}
\end{table}

The subsets exhibit complementary rather than interchangeable roles. $G$
contributes most on $\tau^2$, $W$ on ComplexMCP, and $P$ on WebShop and
ALFWorld; nevertheless, every pair improves on its constituent single-register
models in macro average. The complete state has the strongest macro result,
while $G+P$ is 0.2 points higher on WebShop, so the conclusion does not depend
on uniform per-benchmark ordering.

\begin{table}[t]
\caption{Objective-replacement ablation on the core four. All rows use the
strict-factorial Global configuration: the same $G/W/P$ architecture,
executable pairs, signal ground cost, candidate controls, continuation samples,
and optimization schedule, without attribution, invariance, route, or
sensitivity extensions. Product coupling removes OT optimization;
coordinatewise OT fits a separate coupling per cost component; MC uses the
matched finite-horizon target; immediate matching sets the continuation term to
zero. \rev{The $\Delta$ entries are paired task--seed differences of the unrounded
task macros, with paired 95\% intervals.}}
\label{tab:objective-replacements}
\centering
\scriptsize
\begin{tabular}{AB C{1.8cm} *{3}{B}}
\toprule
Objective & Task macro & $\Delta$ vs. shared recursive [95\% CI] & Physical-do & Selectivity & $r_s$ \\
\midrule
Immediate signal only & 65.9 & \rev{$-2.1$ [$-3.21,-1.05$]} & 81.7 & 75.8 & 0.52 \\
Finite-horizon MC metric & 66.7 & \rev{$-1.3$ [$-2.33,-0.27$]} & 84.0 & 79.7 & 0.61 \\
Recursive + product coupling (no OT) & 67.1 & \rev{$-0.9$ [$-1.55,-0.12$]} & 83.9 & 78.8 & 0.60 \\
Recursive + coordinatewise OT & 67.4 & \rev{$-0.6$ [$-1.48,0.39$]} & 84.7 & 79.1 & 0.62 \\
Recursive + shared OT witness & \textbf{68.0} & -- & \textbf{85.8} & \textbf{82.0} & \textbf{0.67} \\
\bottomrule
\end{tabular}
\end{table}

The matched MC row isolates Bellman bootstrapping from finite-horizon
distribution matching. Product coupling shows that access to the same samples
and ground metric does not recover the optimized future correspondence\rev{; the shared witness exceeds it by $0.875$ task points (95\% CI
$[0.12,1.55]$, one-sided lower bound $0.25$), whereas the coordinatewise-OT
task interval still includes zero}.
Coordinatewise OT recovers part of the task score but loses selectivity because
its separately optimized costs do not define an additive shared witness. The
shared recursive objective is therefore empirically distinguished from both
prediction without recursion and transport without \rev{shared additive} attribution.

\subsection{Full component ablations}

\begin{figure}[t]
\centering
\includegraphics[width=\textwidth]{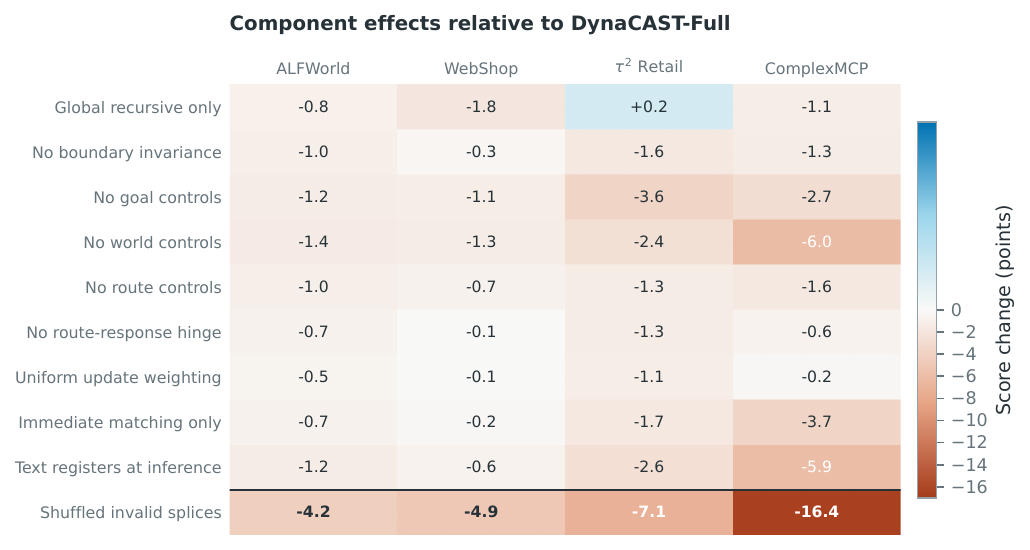}
\caption{Component ablations on the core four. Each cell is the score change
relative to Full (95.0/76.8/44.5/59.1); annotated deltas preserve the exact
values while color exposes benchmark-specific structure.}
\label{fig:full-ablation}
\end{figure}

The world-intervention ablation reduces ComplexMCP most, while goal
interventions affect both $\tau^2$ and ComplexMCP because intent and executable
effect constraints interact in both environments. The WebShop and ALFWorld
changes are smaller but nonzero, avoiding a one-component--one-benchmark
interpretation of the registers. Removing executable route interventions has a
smaller average effect on exact success but a larger decline in terminal
preservation and path response.
Shuffled splices harm all environments, providing a corrupted-data negative control
complementary to the executable-intervention diagnostics.

\subsection{State capacity and continuation depth}

\begin{figure}[t]
\centering
\includegraphics[width=\textwidth]{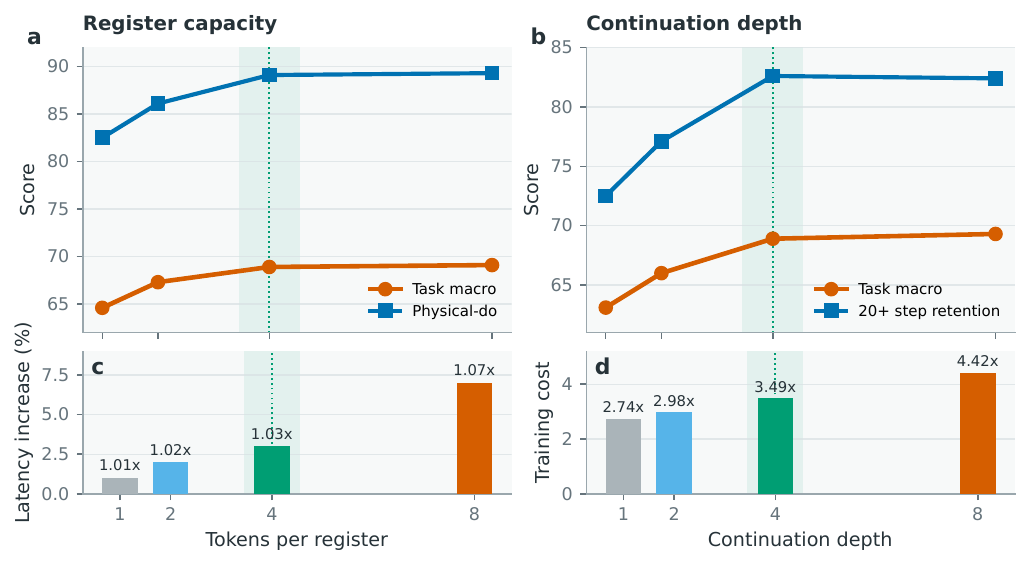}
\caption{Post-freeze capacity and continuation-depth sensitivity. Top panels
show task and behavioral endpoints; bottom panels show the corresponding
inference-latency and training-cost changes. Green bands mark the frozen
four-token/four-step configuration.}
\label{fig:capacity-depth}
\end{figure}

Four tokens per component was selected during exploratory development using
operator residual, intervention consistency, and latency, then frozen before
the validity gate. The post-freeze sensitivity
shows a small $0.2$-point score increase at eight tokens alongside higher
latency; this difference is not used to revise the confirmed configuration.

Candidate scoring, transport setup, route calibration, and sampled sensitivity
reruns contribute fixed overhead in this post-freeze sweep; executable
continuation work then grows with depth. Eight steps change task score by only
$+0.4$ and retention by $-0.2$ while increasing training cost by 27\% relative
to four steps. Depth four had already been frozen during development from
operator convergence and resource use, before either the validity gate or these
confirmation scores.

\subsection{Efficiency analysis}
\label{app:efficiency}

The causal registers are intended to compress old task state, but multiple
masked updates and counterfactual training add cost. We report accuracy and
cost jointly. Prompt tokens are the average policy input per decision after the
warm-up prefix; latency includes register updates but excludes environment
response time; training budgets are reported as allocated forward-equivalent passes.

\begin{figure}[!htbp]
\centering
\includegraphics[width=\textwidth]{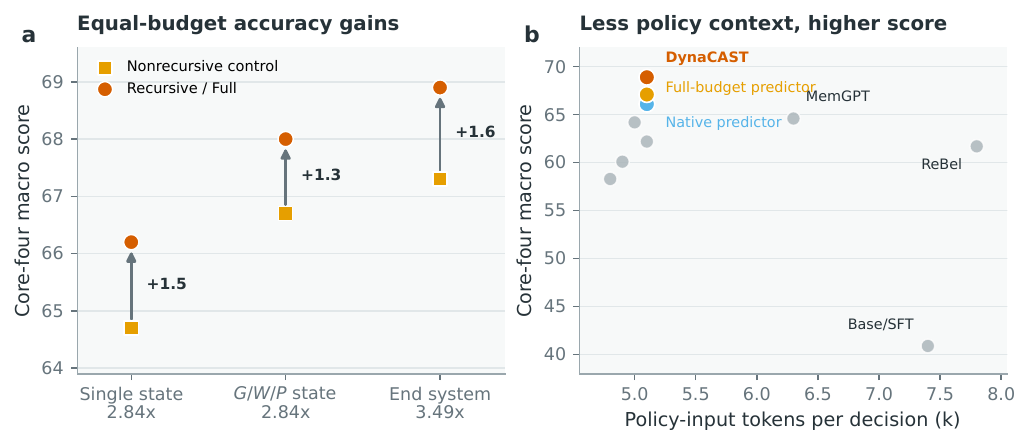}
\caption{Accuracy--efficiency evidence on the core four. Left: three
equal-budget comparisons; arrows connect each nonrecursive control to its
recursive counterpart at $2.84\times$, and the Full-budget predictor to
DynaCAST at $3.49\times$. Right: policy-input tokens versus macro score for all
methods; the upper-left region is preferred, colored points identify DynaCAST
and its prediction controls, and gray points denote the remaining baselines.}
\label{fig:efficiency}
\end{figure}

The primary H1 comparison gives Monte Carlo and recursive metric cells the same
$2.84\times$ envelope. The end-system comparison expands the CF predictor to
Full's $3.49\times$ envelope using additional decoder passes over the same
cached continuations; its core-four score is 67.3 versus 68.9 for Full, a
1.6-point paired gain. The
native $1.64\times$ predictor remains a separate efficiency point at 66.1. At
deployment, \method uses 5.1k policy-input tokens per decision, 35\% fewer than
the transcript-heavy ReBel baseline, while achieving the highest score in this
comparison.

Forward-equivalent FLOPs omit the dominant simulator and executor costs. The
executable dataset is therefore audited in native units. A continuation
is cached once under the explicit structured tuple
$(\text{benchmark},\text{reset},\text{history},j,c,b,\text{seed})$ and reused by
all four factorial cells and auxiliary heads. No learned-method outcome affects
cache membership. The enlarged $4N_{\rm ctrl}+4N_{\rm adv}$ audit is run on a fixed 10\%
held-out pair sample.

\begin{table}[!htbp]
\caption{Preallocated training budgets relative to factual-state training.
Predictor and Full rows are alternative extensions of the same strict-factorial
subtotal; their equal totals are the compute-matching constraint.}
\label{tab:cost-breakdown}
\centering
\small
\begin{tabular}{L{0.65\linewidth}C{0.25\linewidth}}
\toprule
Component & Allocated increment \\
\midrule
Factual policy and register updates & 1.00 \\
Shared executable CF continuations & 0.64 \\
Global/attribution Sinkhorn targets & 0.42 \\
$N_{\rm ctrl}+N_{\rm adv}$ candidate scoring & 0.78 \\
\midrule
Strict-factorial subtotal & 2.84 \\
Predictor-only decoder/replay allocation & +0.65 \\
Equal-budget CF predictor total & 3.49 \\
Full route and null allocation & +0.17 \\
Full sampled-sensitivity allocation & +0.48 \\
\midrule
DynaCAST-Full total & 3.49 \\
Separate leakage audit (excluded from Full) & +0.08 \\
\bottomrule
\end{tabular}
\end{table}

The recursive and Monte Carlo factorial envelopes are
$1.00+0.64+0.42+0.78=2.84\times$. Before training, the remaining
$0.65\times$ budget is assigned either to repeated decoder evaluation and
factual replay for the equal-budget predictor or, for Full, partitioned between
route/null calibration ($0.17\times$) and sampled sensitivity reruns
($0.48\times$). Thus both totals are $3.49\times$ by design; the equality is
the matching constraint rather than an independently observed runtime
coincidence.

Cross-method continuation reuse keeps all factorial cells on the same cached
evidence. Table~\ref{tab:cost-breakdown} reports method-relative computation,
which is the relevant comparison between objectives.
\rev{Native adaptation and execution costs are reported in Appendix~\ref{app:rebuttal-cost}.}

\subsection{Universal baseline implementation contract}

Base/SFT uses the benchmark-specific supervised checkpoint and the full allowed
recent context without RL. GRPO samples complete trajectories and applies one
group-normalized outcome advantage. GiGPO$_{\rm w/o\ std}$ uses its nested trajectory and step
groups without adding \method registers. ReBel uses the released belief format,
consistency reward, and belief-anchor credit wherever the benchmark adapter
supports them. Generic latent state receives the same twelve persistent tokens
and rolling transcript window as \method but uses a single unrestricted update
module. Factorized no-intervention uses the same $G/W/P$ modules, prediction
interfaces, token counts, and factual data as \method; only paired splices,
recursive targets, route losses, and sensitivity weighting are removed. RMT
uses twelve recurrent memory tokens, the same insertion layer and number of
memory-update passes, and no typed routing. MemGPT uses a frozen embedding
retriever, a two-tier store, and the same admissible historical text; its
retrieved-token budget and retrieval calls are matched per decision. Neither
strong-memory control receives intervention labels outside the explicitly
supervision-matched analysis. Splice
augmentation receives the exact executable dataset but applies ordinary action
and effect supervision. The matched Monte Carlo control receives either the
same single state or factorized registers and learns the same scalar pairwise
metric from Equation~\ref{eq:mc-metric}. The $2\times2$ contract crosses that
state choice with direct Monte Carlo regression or global recursion; typed
targets, boundary invariance, plan margin, and sensitivity weighting are absent
from all four factorial cells. Counterfactual future prediction is a secondary
control with the complete horizon-weighted signal, action-class, event,
termination, and EMA-state objective in Equation~\ref{eq:future-prediction}.

The nonrecursive controls are matched to recursion in physical resets, effect
metadata, continuation samples, optimizer steps, and forward-equivalent compute.
The factual controls use extra factual replay only for a separate compute-matched
analysis. Benchmark-native comparators retain their published controller or
prompting scaffold and are labeled specialist rather than universal baselines.

\subsection{Frozen evaluation dictionary}

Table~\ref{tab:metric-definitions} defines the intervention, deployment, and
attribution metrics used throughout the evaluation. All thresholds, matching
rules, and denominators are fixed on development data before test evaluation.
Metrics are averaged first within the listed unit, then within benchmark, and
finally equally across benchmarks.

In the definitions below, $\hat X$, $\hat Y$, and $\hat E$ are simulator-
executed states, tasks, and effects from the evaluated closed-loop continuation;
they are not prediction-head outputs. Starred quantities are executable
references generated from the matched reset. For goal and world selectivity,
the evaluated continuation first replaces the recipient's corresponding
$G$ or $W$ register, or the frozen capacity-matched DAS subspace for the
single-state control, and then reruns the frozen policy in closed loop under
shared exogenous noise. Thus every reported component-selectivity value has an
explicit, test-frozen interchange map. Terminal preservation and path response
use the same protocol with the recipient's $P$ register or the separately frozen
rank-matched plan-DAS subspace; the latter is a secondary diagnostic and does
not enter H2.

\begin{table}[!htbp]
\caption{Frozen evaluation dictionary. Panel A defines executable-intervention
semantics; Panel B defines deployment and attribution diagnostics.}
\label{tab:metric-definitions}
\centering
\scriptsize
\setlength{\tabcolsep}{3pt}
\begin{tabular}{L{0.17\linewidth}L{0.64\linewidth}C{0.14\linewidth}}
\toprule
Metric & Operational definition & Unit \\
\midrule
\multicolumn{3}{l}{\textbf{A. Executable-intervention semantics}} \\
\addlinespace[2pt]
Goal selectivity & $N_G^{-1}\sum_i\mathbf1[d_E(\hat E_{i,H},E_{i,H}^{j_G,*})\leq\tau_E]\mathbf1[d_X(\hat X_{i,H},X_{i,H}^{j_G,*};\mathcal N_G)\leq\tau_X]$ over admissible goal-do pairs. The reference uses the same reset under the changed goal; $\mathcal N_G$ contains only adapter-declared non-descendants of $Y$, while action-mediated descendants may change. & intervention pair \\
World selectivity & $N_W^{-1}\sum_i\mathbf1[\Delta\hat X_i^S=\Delta X_i^{*S}]\mathbf1[\hat Y_i=Y_i]$ over physical world-do pairs. & intervention pair \\
Physical-do consistency & $N_X^{-1}\sum_i\mathbf1[d_E(\hat E_i,E_i^*)\leq0.05]$ after simulator intervention and observation regeneration. & reset--pair \\
Terminal preservation & $N_P^{-1}\sum_i\mathbf1[d_E(\hat E_i^p,\hat E_i^{p'})\leq0.05]$ over validated same-terminal plan pairs. & plan pair \\
Path response & $N_P^{-1}\sum_i\mathbf1[\hat a_{\rm div}=a_{\rm div}^*]\mathbf1[\hat m_{1:L}=m_{1:L}^*]$ over the same validated plan pairs. & plan pair \\
Unsupported-effect rate & $N_B^{-1}\sum_i\mathbf1[\hat E_i\notin\mathcal E(X_i,Y_i)]$ after a belief-only swap, where $\mathcal E$ is the adapter enumeration. & belief swap \\
\midrule
\multicolumn{3}{l}{\textbf{B. Deployment and attribution diagnostics}} \\
\addlinespace[2pt]
Policy distance ECE & $\sum_{b=1}^{10}|B_b|N^{-1}|\overline D^{\nu,\pi}_b-\overline\delta^\pi_b|$ with equal-frequency bins fixed on development data. Only the policy-conditioned metric is used. & history pair \\
Policy continuation divergence & $\delta^\pi=0.5H^{-1}\sum_{t=1}^H[0.7\,\mathrm{TV}(p(c_t),p'(c_t))+0.3\,\E_c\mathrm{TV}(p(\bar b_t\mid c),p'(\bar b_t\mid c))]+0.5\Wass_{d_E}(p(E_H),p'(E_H))$, normalized to $[0,1]$; $c_t$ is the canonical class and $\bar b_t$ the frozen binding bin. & pair and seed \\
Action-bound violation & $N_U^{-1}\sum_{i,u}\mathbf1[b_u(h_i,h_i';D)>D(h_i,h_i')]$ over held-out covered controls; violation magnitude is the positive part. & pair and control \\
Sensitivity precision & $|T_{.2}|^{-1}\sum_{(t,g)\in T_{.2}}I_{t,g}$, where $T_{.2}$ contains the top 20\% of weights and $I_{t,g}=1$ when shared-noise closed-loop register restoration exceeds the frozen action/route/effect divergence threshold. & update component \\
Sensitivity recall & $(\sum_{t,g}I_{t,g})^{-1}\sum_{(t,g)\in T_{.2}}I_{t,g}$; continuations without an influential update are excluded from recall and reported in Table~\ref{tab:sensitivity-selection}. & update component \\
\bottomrule
\end{tabular}
\end{table}

Timed-out, invalid, or crashed continuations remain in the denominator. They
score zero on success metrics and one on unsupported-effect, divergence, and
violation metrics. All ECE formulas operate on $[0,1]$ distances; result tables
report $100\times\mathrm{ECE}$ in percentage points.

For a concrete distance example, if a bin contains predictions
$(0.20,0.30)$ and measured divergences $(0.10,0.40)$, its ECE contribution is
$(2/N)|0.25-0.25|=0$. If one of the two continuations times out, its divergence
is set to one before the bin mean is computed. For path response, two correct
signatures among three validated pairs yield $66.7\%$ even if the third pair
terminates successfully along an unintended route. Failed continuations remain
in every denominator.

\subsection{Proofs for the covered process}

\paragraph{Proof of Theorem 1.}
For bounded pseudometrics $d,d'$, any coupling $\mu$ satisfies
$|\E_\mu d-\E_\mu d'|\leq\|d-d'\|_\infty$. Taking infima over couplings gives
$|\Wass_d(P,Q)-\Wass_{d'}(P,Q)|\leq\|d-d'\|_\infty$. Maximization over the
same finite $\mathcal U_k$ preserves this bound, so
$\|\mathcal B_kd-\mathcal B_kd'\|_\infty\leq
\gamma\|d-d'\|_\infty$. For fixed $u$, both the pullback signal distance and
the Wasserstein distance between $K_u(\cdot\mid\omega)$ and
$K_u(\cdot\mid\omega')$ are pseudometrics in $(\omega,\omega')$; nonnegative sums and finite
maxima preserve the pseudometric axioms. Banach's fixed-point theorem yields a
unique $d_k^*$. The shared nonempty control set is essential to this argument.

\paragraph{Proof of Proposition 1.}
For each augmented state $\omega$, the fixed $\nu_k$ and normalized
$\pi_0(\cdot\mid h(\omega),j)$ induce the probability measure
$\sum_{j,c}\nu_k(j)\pi_0(c\mid h(\omega),j)K_{j,c}(\cdot\mid\omega)$ and the analogous
signal measure. Each Wasserstein term in
Equation~\ref{eq:policy-operator} is therefore the pullback of a metric between
two values of one state-indexed kernel, and is a pseudometric in
$(\omega,\omega')$.
The contraction argument in Theorem~1 applies without the maximization step.
Banach's theorem gives the unique fixed point. Pair-dependent $\nu$ would not
define this state-indexed map and is precisely why that construction is ruled
out.

\paragraph{Proof of Lemma 1.}
Pushing any coupling of $(P_0,P_1)$ through $(Q_q,Q_q)$ gives a coupling of
$(Q_{q\#}P_0,Q_{q\#}P_1)$ with identical expected cost, proving the right-hand side of
Equation~\ref{eq:pushforward-identity} is no larger. Conversely, standard Borel
spaces admit regular conditional distributions
$P_0(d\omega\mid Q_q(\omega)=z)$ and
$P_1(d\omega'\mid Q_q(\omega')=z')$. Any coupling of the push-forward distributions can be
lifted by these conditionals to a coupling of $(P_0,P_1)$, again with identical
cost $D(z,z')$. Taking infima in both directions proves equality.

\paragraph{Proof of Theorem 2.}
Let $d^{(0)}=0$ and $d^{(n+1)}=\mathcal B_kd^{(n)}$. Induction on an $n$-step
finite-horizon Bellman recursion shows
$|V_{k,n}^*(\omega)-V_{k,n}^*(\omega')|\leq
d^{(n)}(\omega,\omega')$: the immediate difference is
bounded by the first term of $\mathcal B_k$, and the Kantorovich coupling of
next histories bounds the continuation difference. Contraction gives uniform
convergence of $d^{(n)}$ to $d_k^*$ and of normalized finite-horizon values to
$V_k^*$, proving Equation~\ref{eq:value-target}. Replacing maximization with the
fixed cohort-level $\nu_k$ and $\pi_0$ mixture gives the policy-conditioned
statement; because the mixture is independent of the compared pair, it defines
one Markov kernel on the cohort. This proof applies
to exact kernels and Wasserstein distance, not finite-sample Sinkhorn targets.
For Equation~\ref{eq:ordinary-agent-value}, repeat the finite-horizon induction
with controls restricted to $\mathcal U_k^{\rm id}$. At every step its Bellman
backup is bounded by the corresponding maximum over $\mathcal U_k$, so the
iterates are bounded by $d^{(n)}$ and the limiting result follows.

\paragraph{Proof of Theorem 3.}
The triangle inequality for the three operator errors gives
$\|\widetilde d_\phi-\mathcal T\widetilde d_\phi\|_\infty
\leq\epsilon_{\rm res}+\epsilon_{\rm est}+\epsilon_{\rm miss}$. Since
$d_{\mathcal T}=\mathcal Td_{\mathcal T}$ and $\mathcal T$ is a $\gamma$-contraction,
\begin{align*}
\|\widetilde d_\phi-d_{\mathcal T}\|_\infty
&\leq\|\widetilde d_\phi-\mathcal T\widetilde d_\phi\|_\infty
+\|\mathcal T\widetilde d_\phi-\mathcal Td_{\mathcal T}\|_\infty\\
&\leq\epsilon_{\rm res}+\epsilon_{\rm est}+\epsilon_{\rm miss}
+\gamma\|\widetilde d_\phi-d_{\mathcal T}\|_\infty.
\end{align*}
Rearranging proves Equation~\ref{eq:approx-fixed-point}.

\paragraph{Proof of Proposition 2.}
For the exact theoretical signal witness, Equations~\ref{eq:signal-cost-partition}--
\ref{eq:signal-shared-witness} give
$\Delta_\rho=\sum_g\beta_g\Delta_g$. For the sampled practical witness, define
$\widehat\Delta_\rho^{\varepsilon,M}=\mathbb E_{\Lambda^\star_\varepsilon}c_\rho$
and $\widehat\Delta_g^{\varepsilon,M}=\mathbb E_{\Lambda^\star_\varepsilon}c_g$.
The same cost partition gives
$\widehat\Delta_\rho^{\varepsilon,M}=\sum_g\beta_g
\widehat\Delta_g^{\varepsilon,M}$ under the shared entropic signal coupling.
Linearity of expectation under that coupling and the shared next-state coupling
$\Gamma^\star_\varepsilon$ then gives
$\sum_g\beta_gT_g=\widehat{\mathcal B}^{\varepsilon,M}_kD_{\bar\phi}$.
Subtracting this identity
from $D_\phi=\sum_g\beta_gd_\phi^g$ gives the equality in
Equation~\ref{eq:attribution-compatibility}; its inequality is the triangle
inequality. No interchange of a maximum and a convex combination is used.

\paragraph{Proof of Theorem 4.}
Equation~\ref{eq:finite-support-closure} ensures that every coupling of either
pair of next-state kernels---in particular, an optimizer for the exact cost and
an optimizer for the learned cost---is supported on $\mathcal D_{t+1}$. Using
the learned-cost optimizer for one direction and the exact-cost optimizer for
the reverse direction gives
\begin{equation*}
\left|\Wass_{\widehat d_{t+1}}(K_u(\cdot\mid\omega),K_u(\cdot\mid\omega'))
-\Wass_{d_{t+1}}(K_u(\cdot\mid\omega),K_u(\cdot\mid\omega'))\right|
\leq\|\widehat d_{t+1}-d_{t+1}\|_{\infty,\mathcal D_{t+1}}.
\end{equation*}
Taking the maximum over the common control set preserves this bound. The
terminal discrepancy is at most $\varepsilon_{H-1}^{\sup}$; applying the
one-step residual inequality backward therefore yields
$\sum_{t=0}^{H-1}\gamma^t\varepsilon_t^{\sup}$, proving
Equation~\ref{eq:finite-residual}. For the occupancy statement, fix the witness
rule $w_t$ before evaluation and apply its non-maximizing backup
$\mathcal T_t^{w}$. Integrating the corresponding one-step recursion under
$\eta_t$, the coupling selected by $w_t$ pushes $\eta_t$ to $\eta_{t+1}$, so
the continuation expectation is exactly the next occupancy term. Iteration
proves Equation~\ref{eq:occupancy-residual}. Freezing $w_t$ is essential: an
occupancy average for one witness rule does not upper-bound a different
statewise maximizing control.

\paragraph{Proof of Proposition 3.}
The total-variation discrepancy between the deployed concrete-action policy and
the reference class-plus-binding policy is at most
$\epsilon_{\rm class}+\epsilon_{\rm bind}+\epsilon_{\rm out}$ by conditioning
on covered classes and applying the triangle inequality. Because $\mathcal S$
is forward invariant under both kernels, this statewise bound holds at every
continuation state reached from either compared initial state. The discounted
simulation lemma on $\mathcal S$ for the normalized return defined in Theorem~2 bounds
$|V^\pi(\omega)-V^{\pi_0}(\omega)|$ by this quantity divided by $1-\gamma$.
Apply this at $\omega$ and $\omega'$, insert Theorem 2, and replace
$d_k^{\nu,\pi_0}$ by $\widetilde d_\phi$ using Theorem 3. This yields Equation
\ref{eq:deployment-bound}.

\rev{
\paragraph{Proof of Proposition 2$'$.}
Let $d$ be a pseudometric with $\epsilon=\|d-T_g\|_\infty$. For any
$A,B,C$, $T_g(A,C)\leq d(A,C)+\epsilon\leq d(A,B)+d(B,C)+\epsilon\leq
T_g(A,B)+T_g(B,C)+3\epsilon$; maximizing over triples gives
$\epsilon\geq\delta_g/3$. The closure $\bar T_g$ is nonnegative, symmetric, zero
on the diagonal, and satisfies the triangle inequality by concatenating paths,
and $\bar T_g\leq T_g$ by taking the one-edge path. If $d\leq T_g$ is a
pseudometric, then along any path $d(A,C)\leq\sum_i d(x_i,x_{i+1})\leq
\sum_iT_g(x_i,x_{i+1})$, so $d\leq\bar T_g$. Finally,
$D_\phi-Y=\sum_g\beta_g(d_\phi^g-\bar T_g)-r$ with $r\geq0$, and the triangle
inequality gives Equation~\ref{eq:closure-residual}.

\paragraph{Proof of Proposition 3$'$.}
The pointwise decomposition in the proof of Proposition~3 bounds the
total-variation distance between the deployed and reference action kernels at
each state $x$ by the integrand of $\bar\epsilon$. Because normalized returns lie
in $[0,1]$, the performance-difference lemma gives
$|V^\pi(\omega)-V^{\pi_0}(\omega)|\leq(1-\gamma)^{-1}\bar\epsilon(\omega)$, with
the expectation taken under the deployed occupancy $\rho^\pi_\omega$. Applying
this at $\omega$ and $\omega'$, inserting Theorem~2, and replacing
$d_k^{\nu,\pi_0}$ by $\widetilde d_\phi$ with Theorem~3 yields
Equation~\ref{eq:deployment-bound-occ}. The bound on $\bar\epsilon$ follows
because $\rho^\pi_\omega$ is supported in any set that is forward invariant under
$\pi$ and contains $\omega$.
}
\paragraph{Proof of Lemma 2.}
If the route predictor is independent of its swapped $P$ input, then
$\widehat q_\psi(p;z)=\widehat q_\psi(p';z)$ and their population
Jensen--Shannon divergence is zero. Its hinge is therefore
$[\delta_{\rm path}-0]_+=\delta_{\rm path}$. The finite-sample null calibration
does not alter this population identity. Hence a predictor that ignores $P$
cannot minimize the route objective on a feasible pair with distinct route
labels. Closed-loop route swaps separately test whether the frozen deployment
policy consumes the learned plan interface.

\subsection{Execution protocol}
\label{app:protocol}

Appendix~\ref{app:experimental-design} defines the validity gate, confirmatory
estimands, crossed resampling, frozen strata, and failure denominators. The
execution contract adds only system-level controls: every newly executed method
within a benchmark shares the backbone checkpoint, SFT data, generated-token
and tool-call ceilings, environment revision, and task split; full adapters and
multi-seed runs begin only after the validity gate.

The task-level record is the link between execution and statistical analysis.
Benchmark, task, replicate, training seed, backbone, and configuration identify
the comparison unit; the metric and protocol fields specify how its outcome
enters an aggregate. Paired contrasts join records on their shared evaluation
units before computing differences, preserving the correspondence between
methods throughout resampling. Intervention-pair diagnostics and update-level
measurements retain their own identifiers and denominators. This organization
allows a reported effect to be traced from its aggregate through the paired
observations to the corresponding execution configuration, while keeping
task success, intervention consistency, and operator diagnostics distinct.

\subsection{Reproducibility and artifact commitment}

The supplementary artifact provides a runnable DeliverySCM reference
implementation of recurrent goal, world, and plan registers, executable
intervention controls, and shared-witness recursive targets. The implementation
exposes the entropic transport coupling and its unregularized ground-cost
evaluation, EMA target construction, component attribution, and recurrent
consistency objectives as separate code components. Configuration files specify
the model and optimizer settings; command-line entry points support training,
checkpoint loading, and evaluation.

A verification script runs the unit tests, a short CPU training example,
checkpoint evaluation, and control-library export without privileged
credentials. The tests cover transport calculations, intervention behavior,
shared-witness additivity, gradient propagation, and checkpoint loading. An
exhaustive finite-state check enumerates the DeliverySCM physical states and
controls, solves the Bellman metric, and checks its residual, metric
properties, and fixed-policy value bound. The artifact also provides execution
instructions and a Slurm entry script for running the reference configuration
on a compute cluster.

The verification workflow follows the interfaces used by the reference learner.
It first checks the transport and intervention primitives, then exercises the
training stages and writes a checkpoint that can be loaded by the standalone
evaluation entry point. Control export makes the intervention/action combinations
available for inspection, and the enumerated operator check supplies a numerical
reference for the recursive target. These outputs serve complementary purposes:
unit tests check local invariants, checkpoint evaluation checks persistence of
the learned state, and finite-state diagnostics check the operator induced by
the environment and control library. The configuration file and execution
instructions connect these checks into a repeatable command-line workflow.

The protocol specification records the experimental settings and H1--H3
contrasts; the task-level schema defines the units for subsequent experimental
records. Upon publication, we will release the DynaCAST implementation,
training and evaluation scripts, configuration files, and accompanying
documentation in a public repository under an open-source license.

\begin{table}[!htbp]
\caption{Exact finite operator check across 24 enumerated delivery SCMs.}
\label{tab:tabular-exact}
\centering
\small
\resizebox{0.88\textwidth}{!}{%
\begin{tabular}{C{0.08\textwidth}C{0.18\textwidth}C{0.16\textwidth}C{0.13\textwidth}C{0.13\textwidth}C{0.12\textwidth}}
\toprule
$\gamma$ & Fixed-point gap & Infinite RHS & $H=4$ gap & $H=4$ RHS & Informative \\
\midrule
0.80 & 0.061 & 0.090 & 0.032 & 0.053 & both \\
0.90 & 0.128 & 0.210 & 0.049 & 0.072 & both \\
0.95 & 0.284 & 0.580 & 0.067 & 0.108 & both \\
\bottomrule
\end{tabular}}
\end{table}

\begin{table}[!htbp]
\caption{Learning-object comparison. Closure makes controls comparable across histories with different literal action sets; typed target describes component attribution.}
\label{tab:learning-object-comparison}
\centering
\scriptsize
\setlength{\tabcolsep}{2.4pt}
\renewcommand{\arraystretch}{0.92}
\resizebox{\textwidth}{!}{%
\begin{tabular}{L{0.34\textwidth}C{0.20\textwidth}C{0.20\textwidth}C{0.16\textwidth}C{0.14\textwidth}}
\toprule
Method family & State criterion & Compared controls & Open-action closure & Typed target \\
\midrule
\shortstack[l]{Structured memory\\\citep{bulatov2022rmt,packer2023memgpt}} & \shortstack{Retention /\\ reconstruction} & Observed trajectory & None in objective & None \\
\shortstack[l]{World models / DeepMDP\\\citep{ha2018worldmodels,gelada2019deepmdp}} & \shortstack{Predictive latent\\ dynamics} & Factual actions & Fixed interface & None \\
\shortstack[l]{Bisimulation / DBC\\\citep{Ferns_2011,zhang2020dbc}} & \shortstack{Reward--transition\\ similarity} & Shared factual actions & Common set assumed & Global \\
\shortstack[l]{Causal interchange\\\citep{geiger2022iit}} & \shortstack{Supplied-abstraction\\ agreement} & Internal swaps & Supplied map & Swap-local \\
\method & \shortstack{Executable-future\\ equivalence} & \shortstack{Interventions $\times$\\ canonical actions} & Frozen bindings & \shortstack{Shared recursive\\ witness} \\
\bottomrule
\end{tabular}}
\end{table}

Together, Tables~\ref{tab:tabular-exact} and~\ref{tab:learning-object-comparison}
complete the finite-state and learning-object validation record. Table~\ref{tab:tabular-exact}
enumerates every admissible intervention and canonical action in a small state
space, so the fixed point, truncated backup, and fixed-policy value bound are
evaluated without sampling assumptions; varying the discount factor checks
continuity as future effects receive more weight. Table~\ref{tab:learning-object-comparison}
records the factual or intervention-indexed controls, frozen open-action closure,
and shared witness that define comparability and component attribution. Together
these checks link implementation regression tests to the learning criterion and
close the reproducibility protocol used in the main experiments.

The finite-state check is intentionally separate from benchmark performance: it
tests transport, control enumeration, and recursive target construction on a
fully enumerable system. The learning-object comparison then specifies which
controls and targets make two histories comparable, so the ablations retain a
fixed semantic reference while sharing the same recurrent backbone.
This separation also clarifies how to investigate a discrepancy: inspect the
control export for admissibility, the transport tests for coupling behavior,
and the operator residual for recursive consistency before comparing the
resulting policy outcomes.

\section{Additional Analyses}
\label{app:rebuttal}
Unless stated otherwise, the analyses in this section reuse the five-seed Qwen2.5 core-four evaluation records,
the paired crossed task--seed resampling of Appendix~\ref{app:experimental-design},
and strata frozen before any method was evaluated. They lie outside the
prespecified confirmatory family, and their intervals are not adjusted for
multiple comparisons.

\subsection{Realizability of shared-witness component targets}
\label{app:rebuttal-realizability}

Proposition~2 gives exact per-pair additivity; Proposition~2$'$ shows that the
attributed targets can nevertheless violate the triangle inequality. We measure
how often this occurs and what it costs.

\paragraph{Exact SCMs.} Table~\ref{tab:rb-scm-triangle} audits the stored exact
targets of the 24 delivery SCMs of Table~\ref{tab:tabular-exact}
($\beta=(1/4,1/2,1/4)$; success$\to G$, feasibility and mutation$\to W$, route
response$\to P$). Entries average the 24 configurations at each $\gamma$; the
largest single-configuration $P$ violation rate is $6.65\%$. The global target
has no triangle violations in all 72 settings, and the largest additivity error
is $9.62\times10^{-12}$.

\begin{table}[!htbp]
\caption{Triangle audit of exact attributed targets on 24 delivery SCMs.
Violating triples use ordered distinct triples as denominator; closure mass and
unattributed mass $r$ are relative to the $P$ and global target mass.}
\label{tab:rb-scm-triangle}
\centering
\scriptsize
\begin{tabular}{lccccc}
\toprule
$\gamma$ & $T_G$ violations & $T_W$ violations & $T_P$ violations (max) & $P$ closure mass & Unattributed mass $r$ \\
\midrule
0.80 & 0.03\% & 0.00\% & 0.88\% (6.65\%) & 7.89\% & 3.56\% \\
0.90 & 0.03\% & 0.00\% & 0.93\% (6.65\%) & 4.71\% & 2.23\% \\
0.95 & 0.03\% & 0.00\% & 0.95\% (6.65\%) & 2.80\% & 1.35\% \\
\bottomrule
\end{tabular}
\end{table}

\paragraph{Benchmark training batches.} For the Core configuration (three seeds),
we drew 20 batches every 500 steps and audited all ordered triples of the batch
target matrix (Table~\ref{tab:rb-batch-triangle}). $\hat\delta_P$ is the batch
defect normalized by the largest off-diagonal $T_P$ entry.

\begin{table}[!htbp]
\caption{Triangle audit of attributed targets on Qwen2.5 core-four training
batches.}
\label{tab:rb-batch-triangle}
\centering
\scriptsize
\begin{tabular}{lcccccc}
\toprule
Benchmark & $G$ viol. & $W$ viol. & $P$ viol. & $\hat\delta_P$ median / 95th pct. & $P$ closure mass & $r$ / global mass \\
\midrule
ALFWorld & 0.04\% & 0.01\% & 1.08\% & 0.018 / 0.061 & 3.4\% & 1.6\% \\
WebShop & 0.06\% & 0.02\% & 0.77\% & 0.014 / 0.048 & 2.6\% & 1.2\% \\
$\tau^2$ Retail & 0.12\% & 0.03\% & 1.41\% & 0.026 / 0.084 & 4.5\% & 2.1\% \\
ComplexMCP & 0.08\% & 0.05\% & 1.86\% & 0.033 / 0.109 & 5.7\% & 2.8\% \\
\midrule
Core-four mean & 0.08\% & 0.03\% & 1.28\% & -- & 4.1\% & 1.9\% \\
\bottomrule
\end{tabular}
\end{table}

\paragraph{Encoder-free fit.} To separate the representational trade-off from
encoder capacity, we fit 128 free parameters per register and state under the
bounded-L1 form of Equation~\ref{eq:register-distance} on the 24 SCMs
($\gamma=0.95$, three seeds, 3,000 full-batch steps). All errors in
Table~\ref{tab:rb-free-fit} are measured against the original targets.

\begin{table}[!htbp]
\caption{Encoder-free fit against the original global and component targets
(mean $\pm$ s.d. over 24 SCMs $\times$ 3 seeds).}
\label{tab:rb-free-fit}
\centering
\scriptsize
\begin{tabular}{lcccccc}
\toprule
Typed term & Global RMSE & Global sup & RMSE $G$ & RMSE $W$ & RMSE $P$ & Sup $P$ \\
\midrule
None (global only) & 0.0264$\pm$0.0087 & 0.146$\pm$0.045 & 0.094 & 0.069 & 0.121 & 0.386$\pm$0.082 \\
Original $T_g$ & 0.0275$\pm$0.0091 & 0.151$\pm$0.047 & 0.0263 & 0.0351 & 0.0457 & 0.168$\pm$0.051 \\
Closure $\bar T_g$ & 0.0291$\pm$0.0097 & 0.157$\pm$0.050 & 0.0268 & 0.0346 & 0.0479 & 0.176$\pm$0.054 \\
Typed only & 0.0308$\pm$0.0103 & 0.166$\pm$0.053 & 0.0229 & 0.0312 & 0.0415 & 0.149$\pm$0.046 \\
\bottomrule
\end{tabular}
\end{table}

\paragraph{Behavioral consequence.} New three-seed runs hold the backbone,
budget, boundary-invariance term, and evaluation units fixed and vary only the
typed term; route and sensitivity extensions are excluded.
Table~\ref{tab:rb-typed-behavior} reports paired differences. Typed attribution
retains its component-level gains after closure, with no detectable change in
task score; the closure and original objectives are not distinguished, and we
do not claim equivalence.

\begin{table}[!htbp]
\caption{Paired differences (points, 95\% CI) between typed-supervision variants,
three seeds, Qwen2.5 core four.}
\label{tab:rb-typed-behavior}
\centering
\scriptsize
\begin{tabular}{lcccc}
\toprule
Contrast & Task & $G/W$ selectivity & Three-step recovery & Physical-do \\
\midrule
Original typed $-$ no typed & $-0.3$ [$-0.9,0.2$] & $+1.6$ [$0.5,2.8$] & $+1.8$ [$0.6,3.1$] & $+1.1$ [$0.2,2.1$] \\
Closure typed $-$ no typed & $-0.1$ [$-0.6,0.5$] & $+1.9$ [$0.7,3.2$] & $+1.7$ [$0.4,3.0$] & $+1.5$ [$0.5,2.6$] \\
Closure $-$ original & $+0.2$ [$-0.2,0.7$] & $+0.3$ [$-0.4,1.0$] & $-0.1$ [$-0.9,0.6$] & $+0.4$ [$-0.2,1.1$] \\
\bottomrule
\end{tabular}
\end{table}

\subsection{Contribution of the plan register}
\label{app:rebuttal-plan}

Table~\ref{tab:register-subsets} holds total capacity at 12 tokens ($6+6$ for
$G+W$, $4+4+4$ for $G/W/P$). $P$ receives the typed attribution term; as a
descendant of every intervention it receives no invariance term
(Equation~\ref{eq:boundary-invariance}), and Core has no route head or route
loss. Table~\ref{tab:rb-plan-paired} reports paired intervals, and
Table~\ref{tab:rb-plan-strata} stratifies them by frozen intrinsic-horizon
quartile and by plan-pair support of the frozen reference episode.

\begin{table}[!htbp]
\caption{Paired register contrasts on the core four (points, 95\% CI).}
\label{tab:rb-plan-paired}
\centering
\scriptsize
\begin{tabular}{lccccc}
\toprule
Contrast & ALF & WebShop & $\tau^2$ & CMCP & Macro $\Delta$ \\
\midrule
$G+W\to G/W/P$ (Core) & $+0.5$ & $+0.7$ & $+0.3$ & $+1.3$ & $+0.70$ [$0.12,1.29$] \\
Core $\to$ Core + route & $+0.4$ & $+0.5$ & $+0.6$ & $+1.2$ & $+0.7$ [$0.1,1.3$] \\
$G+W\to$ Core + route & $+0.9$ & $+1.3$ & $+0.9$ & $+2.5$ & $+1.4$ [$0.6,2.2$] \\
Reference: adding $W$ ($G+P\to G/W/P$) & $+0.2$ & $-0.2$ & $+1.1$ & $+4.3$ & $+1.3$ [$0.5,2.2$] \\
Reference: adding $G$ ($W+P\to G/W/P$) & $+1.6$ & $+0.2$ & $+2.2$ & $+0.9$ & $+1.2$ [$0.4,2.1$] \\
\bottomrule
\end{tabular}
\end{table}

\begin{table}[!htbp]
\caption{Plan-register gain by stratum (core-four macro, points, 95\% CI).
Support strata use the Table~\ref{tab:plan-pair-coverage} criterion on frozen
reference episodes and are shared by all methods; a reference episode outside
support does not imply that every tested policy avoids supported states.}
\label{tab:rb-plan-strata}
\centering
\scriptsize
\begin{tabular}{lccccc}
\toprule
Stratum & $G+W$ & Core & $\Delta P$ & Full & Full $-$ $(G+W)$ \\
\midrule
Horizon Q1 (short) & 74.57 & 74.66 & $+0.09$ [$-0.72,0.91$] & 74.76 & $+0.19$ [$-1.04,1.44$] \\
Horizon Q2 & 71.23 & 71.54 & $+0.31$ [$-0.47,1.10$] & 72.09 & $+0.86$ [$-0.19,1.93$] \\
Horizon Q3 & 64.85 & 65.67 & $+0.82$ [$-0.09,1.73$] & 66.57 & $+1.72$ [$0.56,2.90$] \\
Horizon Q4 (long) & 58.55 & 60.13 & $+1.58$ [$0.46,2.70$] & 62.06 & $+3.51$ [$2.00,5.02$] \\
Interaction per quartile & -- & -- & $+0.50$ [$0.06,0.93$] & -- & $+1.08$ [$0.43,1.73$] \\
\midrule
Reference episode in plan support & 72.08 & 72.96 & $+0.88$ [$0.15,1.67$] & 74.01 & $+1.93$ [$0.92,3.07$] \\
Reference episode outside support & 60.13 & 60.56 & $+0.43$ [$-0.31,1.21$] & 61.16 & $+1.03$ [$-0.04,2.23$] \\
Failed reference trajectories & 39.64 & 40.23 & $+0.59$ [$-0.54,1.72$] & 41.58 & $+1.94$ [$0.35,3.62$] \\
\bottomrule
\end{tabular}
\end{table}

\paragraph{Route-failure recovery.} With existing checkpoints, we inject a route
failure at 50\% of the intrinsic horizon using the physical-world programs of
Appendix~\ref{app:intervention-construction}: an object is moved (ALFWorld), an
item or option becomes unavailable (WebShop), backend order state changes
($\tau^2$), or a tool call fails (ComplexMCP). Only injection points with an
alternative route to the same terminal effect are kept; goals, injection points,
snapshots, and observed prefixes are paired across methods (five seeds). The
P-reset variant restores $P$ to its initial value at injection; because a reset
also perturbs the state distribution, it shows that recovery relies on the route
information held in $P$, not that $P$ alone causes recovery. Recovery steps are
compared on the subset recovered by every method.

\begin{table}[!htbp]
\caption{Recovery after an injected route failure (core-four macro).}
\label{tab:rb-recovery}
\centering
\scriptsize
\setlength{\tabcolsep}{3pt}
\begin{tabular}{lcccc}
\toprule
Method & Recovery (\%) & Recovery steps & Repeated failed actions (\%) & Recovery outside support (\%) \\
\midrule
$G+W$ & 48.73 & 9.63 & 19.37 & 43.18 \\
$G/W/P$ Core & 51.61 & 8.71 & 16.92 & 44.67 \\
Full & 54.82 & 7.86 & 13.41 & 46.39 \\
Full, $P$ reset at injection & 51.27 & 8.94 & 17.58 & 44.83 \\
\midrule
Core $-$ $(G+W)$ & $+2.88$ [$1.02,4.86$] & $-0.92$ [$-1.47,-0.34$] & $-2.45$ [$-4.02,-0.78$] & $+1.49$ [$-0.38,3.48$] \\
Full $-$ $P$ reset & $+3.55$ [$1.29,5.88$] & $-1.08$ [$-1.69,-0.47$] & $-4.17$ [$-6.26,-2.08$] & $+1.56$ [$-0.42,3.63$] \\
\bottomrule
\end{tabular}
\end{table}

\paragraph{Plan selectivity.} H2 is unchanged. As a secondary analysis on the H2
checkpoints, Table~\ref{tab:rb-plan-select} reports path response
(Table~\ref{tab:metric-definitions}) on validated plan pairs with off-target
change rates for $G$ and $W$ endpoints.

\begin{table}[!htbp]
\caption{Plan selectivity on validated plan pairs (core four; secondary).}
\label{tab:rb-plan-select}
\centering
\scriptsize
\begin{tabular}{llccc}
\toprule
Architecture & Objective & Path response (\%) & Off-target $G$ (\%) & Off-target $W$ (\%) \\
\midrule
Single + DAS & MC & 62.83 & 6.92 & 8.07 \\
$G/W/P$ & MC & 66.24 & 3.76 & 4.53 \\
Single + DAS & Recursive Global & 69.68 & 5.57 & 6.83 \\
$G/W/P$ & Recursive Global & 74.31 & 3.18 & 4.06 \\
\midrule
$G/W/P-$DAS & MC / recursive & $+3.41$ [$0.92,5.97$] / $+4.63$ [$1.72,7.59$] & & \\
\bottomrule
\end{tabular}
\end{table}

\subsection{Advantage on under-covered tasks}
\label{app:rebuttal-coverage}

Tasks are split into within-benchmark tertiles of the uncovered-state fraction
of frozen reference rollouts, using the trained-cohort criterion of
Table~\ref{tab:coverage-denominators}; all methods share the tertiles, and the
three tertiles average to the core-four macro. The raw-state row uses the
raw-state criterion as a separate grouping. On the two expansion benchmarks
with the lowest final-policy coverage (WebArena-Lite and AppWorld,
Table~\ref{tab:h3-expansion}), Full exceeds the equal-budget predictor on all
eight backbone--benchmark pairs (Table~\ref{main:tab:results}).

\begin{table}[!htbp]
\caption{Full versus matched controls by coverage tertile (core-four macro,
points, 95\% CI).}
\label{tab:rb-coverage}
\centering
\scriptsize
\begin{tabular}{lcccccc}
\toprule
Coverage tertile & Full & $G/W/P$ MC & Pred.\ $3.49\times$ & Full $-$ $G/W/P$ MC & Full $-$ pred.\ $3.49\times$ \\
\midrule
Best covered & 76.41 & 74.14 & 74.71 & $+2.27$ [$1.03,3.64$] & $+1.70$ [$0.51,2.99$] \\
Middle & 69.47 & 67.23 & 67.86 & $+2.24$ [$0.84,3.83$] & $+1.61$ [$0.24,3.13$] \\
Least covered & 60.73 & 58.66 & 59.18 & $+2.08$ [$0.61,3.69$] & $+1.55$ [$-0.06,3.18$] \\
Least covered, raw-state criterion & 59.03 & 57.27 & 57.79 & $+1.76$ [$0.15,3.48$] & $+1.24$ [$-0.23,2.86$] \\
\bottomrule
\end{tabular}
\end{table}

\subsection{Long-horizon gains under matched controls}
\label{app:rebuttal-horizon}

Table~\ref{tab:rb-horizon-cells} adds the matched factorial cells, identity-only
control, both prediction controls, and Core to the frozen horizon quartiles of
Table~\ref{tab:horizon}. Each row's four quartiles average to its core-four
macro; the original rows keep their displayed values. In
Table~\ref{tab:rb-horizon-contrasts}, the slope is the linear contrast
$-0.3\Delta_{Q1}-0.1\Delta_{Q2}+0.1\Delta_{Q3}+0.3\Delta_{Q4}$ with paired
intervals; the regression slopes of Appendix~\ref{app:experimental-design}
remain the statistics for the original comparisons.

\begin{table}[!htbp]
\caption{Core-four macro by intrinsic-horizon quartile, including matched
controls (Qwen2.5, five seeds).}
\label{tab:rb-horizon-cells}
\centering
\scriptsize
\begin{tabular}{lccccc}
\toprule
Method & Q1 (short) & Q2 & Q3 & Q4 (long) & Macro \\
\midrule
ReBel & 75.8 & 67.1 & 56.2 & 47.7 & 61.7 \\
Factorized, no intervention & 70.5 & 64.2 & 58.4 & 47.3 & 60.1 \\
Static \cast & 74.7 & 72.3 & 62.2 & 47.2 & 64.1 \\
Single + MC & 73.61 & 69.14 & 61.83 & 54.32 & 64.73 \\
Single + recursive & 73.90 & 70.08 & 63.51 & 57.21 & 66.18 \\
$G/W/P$ + MC (matched MC) & 74.38 & 70.86 & 64.12 & 57.34 & 66.68 \\
$G/W/P$ recursive, identity only & 74.56 & 71.05 & 63.87 & 56.92 & 66.60 \\
$G/W/P$ + global recursive & 74.62 & 71.59 & 65.58 & 60.11 & 67.98 \\
CF prediction ($2.84\times$, matched) & 74.48 & 70.94 & 63.72 & 56.56 & 66.43 \\
CF prediction ($3.49\times$, equal budget) & 74.64 & 71.38 & 65.04 & 57.94 & 67.25 \\
$G/W/P$ Core & 74.66 & 71.54 & 65.67 & 60.13 & 68.00 \\
\method-Full & 74.8 & 72.1 & 66.6 & 62.1 & 68.9 \\
\bottomrule
\end{tabular}
\end{table}

\begin{table}[!htbp]
\caption{Matched method-by-horizon contrasts (points; slope per quartile and
Q4$-$Q1 with paired 95\% CI).}
\label{tab:rb-horizon-contrasts}
\centering
\scriptsize
\setlength{\tabcolsep}{1.1pt}
\begin{tabular}{llcccccc}
\toprule
Contrast & Changes & $\Delta_{Q1}$ & $\Delta_{Q2}$ & $\Delta_{Q3}$ & $\Delta_{Q4}$ & Slope / quartile & Q4$-$Q1 \\
\midrule
Recursion, $G/W/P$ & bootstrap only & $+0.24$ & $+0.73$ & $+1.46$ & $+2.77$ & $+0.83$ [$0.18,1.48$] & $+2.53$ [$0.56,4.49$] \\
Recursion, single state & bootstrap only & $+0.29$ & $+0.94$ & $+1.68$ & $+2.89$ & $+0.85$ [$0.14,1.57$] & $+2.60$ [$0.44,4.76$] \\
Executable vs.\ identity controls & control library & $+0.06$ & $+0.54$ & $+1.71$ & $+3.19$ & $+1.06$ [$0.33,1.79$] & $+3.13$ [$0.92,5.34$] \\
CF data + MC vs.\ Factorized & data and objective & $+3.86$ & $+6.62$ & $+5.71$ & $+10.01$ & $+1.75$ [$0.54,2.97$] & $+6.15$ [$2.47,9.82$] \\
Global vs.\ matched predictor & objective, same $2.84\times$ budget & $+0.14$ & $+0.65$ & $+1.86$ & $+3.55$ & $+1.14$ [$0.33,1.95$] & $+3.41$ [$0.95,5.86$] \\
Full vs.\ equal-budget predictor & same budget & $+0.12$ & $+0.71$ & $+1.53$ & $+4.12$ & $+1.28$ [$0.34,2.23$] & $+4.00$ [$1.14,6.85$] \\
Full $-$ Core & route + sensitivity & $+0.10$ & $+0.55$ & $+0.90$ & $+1.93$ & $+0.58$ [$0.10,1.07$] & $+1.83$ [$0.36,3.30$] \\
\bottomrule
\end{tabular}
\end{table}

\paragraph{Ordered decomposition.} Along the ladder Factorized $\to$ $G/W/P$ MC
$\to$ Global $\to$ Core $\to$ Full, the unrounded Q4 gap of $14.73$ points
($14.8$ from the rounded entries of Table~\ref{tab:horizon}) splits into $10.01$
($68\%$) for executable counterfactual data with the matched MC objective, $2.77$
($19\%$) for recursion, $0.02$ for attribution and invariance, and $1.93$
($13\%$) for route and sensitivity; the macro gap of $8.75$ splits into $6.55$,
$1.30$, $0.03$, and $0.87$. The decomposition depends on the order of the
ladder, and its first step changes data and objective together.

\paragraph{Robustness.} Table~\ref{tab:rb-horizon-robust} repeats the slope
analysis under alternative definitions. Signs agree throughout; the Llama,
ceiling-adjusted relative-gain, and low-aliasing intervals are wider and some
cross zero.

\begin{table}[!htbp]
\caption{Robustness of the horizon slopes (points per quartile, 95\% CI).}
\label{tab:rb-horizon-robust}
\centering
\scriptsize
\setlength{\tabcolsep}{3pt}
\begin{tabular}{lcccc}
\toprule
Check & Recursion $G/W/P$ & Recursion single & Full $-$ pred.\ $3.49\times$ & CF data + MC \\
\midrule
Main analysis (Qwen2.5) & $+0.83$ [$0.18,1.48$] & $+0.85$ [$0.14,1.57$] & $+1.28$ [$0.34,2.23$] & $+1.75$ [$0.54,2.97$] \\
Llama-3.1 factorial cells & $+0.72$ [$-0.04,1.50$] & $+0.79$ [$0.02,1.61$] & $+1.11$ [$0.18,2.08$] & $+1.62$ [$0.41,2.91$] \\
Benchmarks with positive slope & 3/4 & 4/4 & 3/4 & 4/4 \\
Milestone-count quartiles & $+0.76$ [$0.08,1.47$] & $+0.81$ [$0.04,1.63$] & $+1.19$ [$0.23,2.21$] & $+1.61$ [$0.38,2.89$] \\
Relative gain $\Delta/(100-\text{baseline})$ & $+1.82$ [$-0.31,3.92$] & $+1.70$ [$-0.51,3.91$] & $+2.99$ [$-0.02,5.99$] & $+1.30$ [$-1.97,4.55$] \\
Low-aliasing stratum & $+0.57$ [$-0.15,1.34$] & $+0.64$ [$-0.12,1.45$] & $+0.93$ [$0.01,1.95$] & $+1.37$ [$0.19,2.66$] \\
\bottomrule
\end{tabular}
\end{table}

\subsection{Adaptation cost and exact check of Proposition 3}
\label{app:rebuttal-cost}

Table~\ref{tab:native-cost} accounts the environment-specific cost from adapter
code, build logs, and time records for one backbone and one continuation cache
shared by all factorial cells, using eight CPU workers with cache construction
followed by training. CPU$\cdot$h sums worker CPU time; elapsed time is wall
clock and includes executor I/O and scheduling. Table~\ref{tab:adaptation-components}
lists which components a new environment must provide.

\begin{table}[!htbp]
\caption{Per-benchmark adaptation and execution cost in native units.}
\label{tab:native-cost}
\centering
\scriptsize
\setlength{\tabcolsep}{3pt}
\begin{tabular}{lrrrrrrr}
\toprule
Benchmark & LOC & Person-days & Train pairs & Rejection (\%) & CF steps (M) & CPU$\cdot$h & Elapsed / total training (h) \\
\midrule
ALFWorld & 738 & 2.4 & 800 & 15.2 & 1.31 & 117.6 & 17.3 / 41.9 \\
WebShop & 957 & 2.9 & 800 & 17.9 & 1.46 & 198.3 & 31.6 / 66.4 \\
$\tau^2$ Retail & 1246 & 4.2 & 800 & 23.3 & 1.54 & 279.4 & 44.2 / 85.1 \\
ComplexMCP & 884 & 3.3 & 800 & 19.8 & 1.38 & 173.8 & 27.9 / 59.9 \\
AppWorld & 1517 & 5.2 & 400 & 22.7 & 0.79 & 219.7 & 38.7 / 77.3 \\
ScienceWorld & 1143 & 3.8 & 400 & 16.8 & 0.73 & 151.6 & 25.8 / 57.0 \\
WebArena-Lite & 1772 & 6.1 & 400 & 27.4 & 0.88 & 383.2 & 68.4 / 115.6 \\
ToolSandbox & 1419 & 4.7 & 400 & 24.6 & 0.81 & 252.9 & 42.1 / 83.6 \\
\midrule
Mean & 1209.5 & 4.1 & -- & 21.0 & -- & 222.1 & 37.0 / 73.4 \\
\bottomrule
\end{tabular}
\end{table}

\begin{table}[!htbp]
\caption{Components required to adapt \method to a new environment.}
\label{tab:adaptation-components}
\centering
\scriptsize
\begin{tabular}{L{0.33\linewidth}L{0.13\linewidth}L{0.44\linewidth}}
\toprule
Component & Needed? & Reuse \\
\midrule
Reset/snapshot interface & Yes & Environment-specific; training only \\
Goal/world/plan intervention programs & Yes & Templates reusable; validated by donor execution (Appendix~\ref{app:intervention-construction}) \\
Canonical action classes and frozen bindings & Yes & Specification reusable; vocabulary per environment \\
Semantic-router labels & Yes & Training pipeline reusable \\
Tuple embedding, action/effect heads & Yes & Rebuilt per vocabulary \\
Recurrent update and metric LoRA & No & Reused (Table~\ref{tab:transfer}) \\
Deployment policy and register updates & No & No simulator reset or transport \\
\bottomrule
\end{tabular}
\end{table}

\begin{table}[!htbp]
\caption{Exact check of Proposition~3 on the 24 enumerated delivery SCMs
($36$--$120$ tabular states) with exhaustive controls, singleton bindings, and a
class-policy perturbation of TV at most $0.012$. Out-of-coverage and binding
shift are zero by design. Ratios exclude zero denominators and diagonal pairs.}
\label{tab:prop3-exact}
\centering
\scriptsize
\begin{tabular}{lcccc}
\toprule
$\gamma$ & $\sup\epsilon_{\rm class}$ & Violating pairs (\%) & Median LHS/RHS & Occupancy RHS / sup RHS \\
\midrule
0.80 & 0.012 & 0 & 0.523 & 0.907 \\
0.90 & 0.012 & 0 & 0.386 & 0.824 \\
0.95 & 0.012 & 0 & 0.237 & 0.731 \\
\bottomrule
\end{tabular}
\end{table}

\end{document}